%% file: root.tex
\documentclass{ieeetj}
\usepackage[weather]{ifsym}

\newcommand{\frogemoji}{%
  \raisebox{-0.3ex}{%
    \includegraphics[height=1.05em]{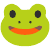}%
  }%
}

\input{macros}

\def\OJlogo{\vspace{-4pt}}
\def\seclogo{\vspace{10pt}FROG: Field Report on Odometer \& Gyroscope Odometry}

\def\authorrefmark#1{\ensuremath{^{\textbf{#1}}}}

\begin{document}
\receiveddate{XX Month, XXXX}
\reviseddate{XX Month, XXXX}
\accepteddate{XX Month, XXXX}
\publisheddate{XX Month, XXXX}
\currentdate{XX Month, XXXX}
\doiinfo{XXXX.2022.1234567}

\markboth{}{Le Gentil {et al.}}

%\title{FROG \emoji{frog}: A Field Report on Odometer \& Gyroscope Odometry\\for Automotive Applications}
\title{FROG \frogemoji: A Field Report on Odometer \& Gyroscope Odometry\\for Automotive Applications}

\author{Cedric Le Gentil\authorrefmark{1,2}, Katya M. Papais\authorrefmark{1}, Daniil Lisus\authorrefmark{1},\\Stefan Leutenegger\authorrefmark{2}, and Timothy D. Barfoot\authorrefmark{1}}
\affil{Autonomous Space Robotics Lab, Robotics Institute at the University of Toronto's Institute for Aerospace Studies, Canada}
\affil{Mobile Robotics Lab, ETH Zurich, Switzerland}
\corresp{Corresponding author: Cedric Le Gentil (email: clegentil@ethz.ch), LEE-J201, Leonhardstrasse 21, 8092 Zurich, Switzerland.}

%\author{Anonymous authors}
%\affil{Anonymous affiliation}
%\corresp{Anonymous corresponding author}

\begin{abstract}
Wheel odometry has long been described as inaccurate and unreliable.
In this field report, we factually analyze the performance of one of the simplest wheel-based state estimation approaches for autonomous driving: Odometer-Gyroscope (OG) odometry.
It integrates the forward displacement measured by a single encoder on a fixed-orientation wheel and the angular velocities of a three-axis gyroscope to estimate SE(3) trajectories.
Using more than \SI{1000}{\km} of automotive data collected over multiple years in diverse environments and weather conditions, we show that, given a simple calibration, the OG odometry reaches an average relative translation error of \SI{0.39}{\percent}, outperforming several state-of-the-art lidar(-inertial) odometry frameworks for a negligible computational cost.
The calibration remains valid across environments and years, and low-cost MEMS gyroscopes only slightly degrade the accuracy compared to the results obtained with a high-end gyroscope, provided that the biases are estimated whenever the vehicle stops.
While odometry is an important building block of any autonomous navigation stack, it is not the end goal: most applications require the vehicle to be localized within a map known a priori.
Accordingly, we integrate OG odometry into two lidar localization pipelines and show that it can replace lidar odometry, both for localization and for map building, while maintaining centimetre-level accuracy.
Finally, we push the limits of OG odometry by purposely violating its no-slip assumption, `drifting' a car on snow-covered roads.
While slippage significantly degrades the odometry, the localization remains accurate as long as the map registration is performed frequently and the odometry is not used as a strong prior.
To mitigate slippage, we also propose Odometer-Gyroscope-Accelerometer (OGA) odometry, a lightweight sliding-window estimator that fuses the encoder with the accelerometer through a robust loss, significantly improving the odometry under slippery conditions.
The self-collected data will be made publicly available upon publication.

\end{abstract}



\maketitle

\section{INTRODUCTION}
\label{sec:intro}
\input{sections/introduction}

\section{RELATED WORK}
\label{sec:related}
\input{sections/related_work}

\section{PROBLEM STATEMENT}
\label{sec:problem}

Let us consider a ground vehicle equipped with a 3D gyroscope and a single angular encoder mounted on a fixed-orientation wheel (such as the back wheel of a car).
The gyroscope measures angular velocities $\angvel{i}$ at time $\time{i}$.
The encoder counts the number of \emph{ticks} (amount of rotation) of the wheel since powering the system, with $\ticks{i}$ the tick count at time $\time{i}$.
%We denote the tick count at time $\time{i}$ with $\ticks{i}$.
The rotational transformation between the encoder's reference frame ($\encoder$) and the gyroscope one ($\imu$) is denoted $\rot{\encoder}{\imu}$ and is assumed rigid.
Figure~\ref{fig:frames} illustrates the reference frames and the inter-sensor transformation.
Without loss of generality, this work assumes that the gyroscope's measurements and the encoder readings are synchronized temporally.

\begin{figure}
    \centering
    \begin{tikzpicture}[
  >={Stealth[length=2.2mm]},
  wheel/.style={fill=black!80, draw=black!80, minimum width=12mm, minimum height=5.5mm, inner sep=0pt},
  axis/.style={very thick, ->},
  every node/.style={font=\small}
]
\def\L{1.6} % common axis length
 
% ---------- Car body (front is on the LEFT) ----------
\draw[line width=2pt, gray, rounded corners=14pt] (0,0) rectangle (8,4.5);
 
% Rear wheels (right side)
\node[wheel] at (7.2,0.0) {};   % rear-left wheel (bottom right in the picture)
\node[wheel] at (7.2,4.5) {};   % rear-right wheel
 
% Front wheels (left side), steered
\node[wheel, rotate=-20] at (1.0,0.0) {};
\node[wheel, rotate=-20] at (1.0,4.5) {};
 
% ---------- Frame E: rear-left wheel encoder (x up, y forward = left) ----------
\coordinate (O1) at (7.2,0.0);
\draw[axis, red!70!black]   (O1) -- ++(0,\L)  node[above] {$x$};
\draw[axis, green!50!black] (O1) -- ++(-\L,0) node[above left] {$y$};
\fill (O1) circle (1.5pt);
\node[right] at (7.3,0.8) {$E$};
\node[below] at (7.2,-0.4) {Wheel encoder};
 
% ---------- Frame I: car center IMU (x forward = left, y down) ----------
\coordinate (O2) at (3.4,2.25);
\draw[axis, red!70!black]   (O2) -- ++(-\L,0) node[above] {$x$};
\draw[axis, green!50!black] (O2) -- ++(0,-\L) node[right] {$y$};
\fill (O2) circle (1.5pt);
\node[below left=1pt] at (O2) {$I$};
\node[anchor=south] at (3.0,2.75) {IMU/Gyroscope};
 
% ---------- Transform from E to I ----------
\draw[->, thick, dashed] (6.75,0.5) to[bend right=30] (3.65,2.05);
\node[font=\footnotesize] at (5.95,2.5) {$\mathbf{T}_E^I=\begin{bmatrix} \mathbf{R}_E^I & \mathbf{p}_E^I \\ \mathbf{0} & 1 \end{bmatrix}$};
 
\end{tikzpicture}
    \caption{Illustration of the reference frames for the wheel encoder ($\encoder$) and the gyroscope ($\imu$) in a top-down view diagram of the vehicle.}
    \label{fig:frames}
\end{figure}

For odometry (Section~\ref{sec:odometry}), we compute $\trans{\time{0}}{\time{i}}$, the pose of the encoder's reference frame at time $\time{i}$ with respect to its pose at starting time $\time{0}$.
For localization (Section~\ref{sec:localization}), we aim to estimate the pose of the encoder $\trans{\map}{\time{i}}$ at time $\time{i}$ with respect to the reference frame of a map $\map$.
Note that this map does not need to be globally consistent, but can be topometric as demonstrated in our experiments.
In the rest of this manuscript, we simplify the notation $\trans{\time{i}}{\time{j}}$ to $\trans{i}{j}$ for the sake of readability when no ambiguity is possible. 

\section{ODOMETRY}

In this section, we first provide the details of \ac{og} odometry, the direct integration of the wheel encoder and gyroscope information.
Then, both the calibration procedure used to estimate the inter-sensor geometric transformation and the gyroscope bias estimation strategy are presented.
Finally, we introduce a slip-resilient extension of~\ac{og}, denoted~\ac{oga}, based on a sliding-window optimization that also leverages accelerometer measurements.
\label{sec:odometry}

\subsection{Odometer-Gyroscope integration (OG)}

\Ac{og} odometry follows the simple incremental integration of the gyroscope-measured angular velocities $\angvel{}$ using the midpoint of the integration window $[\time{i\minus1}, \time{i}]$ and the accumulation of the encoder-measured forward displacement of the wheel:
\begin{equation}
    \trans{0}{i} = \trans{0}{i\minus1}\begin{bmatrix}
        \Exp\left(\rot{\encoder}{\imu}\frac{\angvel{i\minus1}{}+\angvel{i}{}}{2}\Delta\time{i}\right) & d\Delta\ticksvec{i}
        \\
        \mathbf{0} & 1
    \end{bmatrix},
    \label{eq:og_integration}
\end{equation}
with
\begin{equation}
    \Delta\ticksvec{i} = \begin{bmatrix}
        0 \\ \ticks{i} - \ticks{i-1} \\ 0
    \end{bmatrix},
\end{equation}
and where $\Delta \time{i} = \time{i} - \time{i-1}$ and $d$ is a scalar that converts the difference of ticks into forward displacement (proportional to wheel radius). 

\subsection{Wheel-IMU extrinsic calibration}

The calibration of $d$ and the extrinsic transformation $\trans{\encoder}{\imu}$ between the encoder and the gyroscope are estimated by minimizing the difference between the predicted odometry and the ground-truth trajectory.
Using $N$ trajectory chunks of around \SI{200}{\m} from a single calibration sequence, the calibration is
\begin{equation}
    \transest{\encoder}{\imu}, \hat{d} = \underset{\trans{\encoder}{\imu}, d}{\argmin} \sum_{i=0}^{N-1} \Vert\Delta\pos{i}{}\Vert^2,
    \label{eq:calibration}
\end{equation}
with
\begin{equation}
    \begin{bmatrix}
        \Delta\rot{i}{} & \Delta\pos{i}{}\\\mathbf{0}&1
    \end{bmatrix}
     = \trans{\encoder}{\imu}(\trans{\gti}{i})\inv\trans{\gti}{i\plus n_i}(\trans{\encoder}{\imu})\inv(\trans{0}{i\plus n_i})\inv\trans{0}{i},
\end{equation}
where $n_i$ is the number of timestamps contained in the $i^\text{th}$ trajectory chunk, and $\trans{\gti}{i}$ is the ground-truth pose of the gyroscope at time $\time{i}$.
To alleviate the impact of the gyroscope biases on the calibration parameters, they are estimated for each \SI{200}{\m} chunk and subtracted from the raw angular velocity measurements before odometry predictions.
They are assumed to be constant for each window.

For a ground vehicle operating on standard roads, several components of $\trans{\encoder}{\imu}$ are weakly observable or not observable, due to the nearly planar nature of the platform's motion and the inconsistency of the potential vehicle's roll (e.g., suspension).
Thus, the roll and vertical translation between the encoder and the gyroscope are fixed to CAD/hand-measured values.
Accordingly, \eqref{eq:calibration} reduces to a 5-\ac{dof} optimization: four for $\trans{\encoder}{\imu}$, and one for $d$.
Additionally, it is important to note that the translational components of $\trans{\encoder}{\imu}$ are only required to project the wheel-estimated odometry into the same frame as the ground-truth frame on the vehicle's body for calibration and evaluation.
The wheel-frame odometry \eqref{eq:og_integration} only requires the rotational components.

\subsection{Gyroscope bias estimation}
\label{sec:bias_update}

While the ground-truth trajectory is used to estimate the gyroscope biases during the calibration process, this is not possible during deployment.
Given data solely from an encoder and a gyroscope, the biases are not observable without some knowledge about the system's motion.
In this work, we use a very simple yet effective heuristic: assuming no slippage, the vehicle is static if the wheel encoder's tick count does not change between consecutive timestamps.
Under such conditions, the gyroscope reading accounts only for the biases and some random noise.
Thus, averaging the gyroscope measurements while the vehicle is assumed static provides a decent estimate of the biases.
Our approach detects when the vehicle is stopped for more than \SI{5}{\s}.
Using the gyroscope data collected in this time period, and excluding \SI{1.5}{\s} after stopping and \SI{1.5}{\s} before starting again, we use between \SI{2}{} and \SI{10}{\s} of static data to estimate the biases.
The last bias estimate is used until updated when the vehicle stops again.
It is important to note that if the no-slip assumption is not verified and the vehicle rotates while the wheel does not spin for a prolonged duration (e.g., slipping on ice), the bias estimate will be erroneous.
Another caveat of this approach is that the biases are not constant and can slowly vary through time.
Our experiments analyze the impact of this variation on the final odometry and localization accuracy.

\subsection{Slip-resilient estimation (OGA)}
\label{sec:oga}

The \ac{og} integration~\eqref{eq:og_integration} fully trusts the encoder: when the wheel slips, the error enters the trajectory and is never corrected.
The three-axis accelerometer of a typical 6-\ac{dof} \ac{imu} senses the acceleration of the vehicle's body regardless of the wheel-ground contact.
\ac{oga} odometry leverages it in a sliding-window estimator, in which the encoder and accelerometer measurements constrain the same translational states, and a robust loss down-weights the encoder when the two disagree.
\ac{oga} odometry keeps the orientation of \ac{og} odometry, as the gyroscope is not affected by slip.
The inertial constraints from one node to the next are derived from the preintegration of the accelerometer measurements based on the \acp{lpm} of~\cite{legentil2023latent}.

\subsubsection{States}
The window contains one node at each of the timestamps of interest $\frametime{k}$ (e.g., at each lidar scan) over the last $M$ nodes (in our experiments, these nodes span \SI{5}{\s}).
The timestamp of the current node, the latest timestamp of interest in the window, is denoted $\frametime{C}$.
For each node, we estimate the position $\pos{0}{\imu_k}$ and the velocity $\vel{0}{\imu_k}$ of the \ac{imu} frame.
All the nodes share an accelerometer bias $\biasacc{}$ and the gravity vector $\gravity$ expressed in $\imu_0$.
The norm of $\gravity$ is fixed and only its direction is estimated via a 2-sphere manifold.
The orientations $\rot{0}{\imu_k}$ are not estimated: they are given by the gyroscope integration in~\eqref{eq:og_integration}.
Thus, the estimated gravity direction also absorbs the slowly accumulated tilt error of the gyroscope-integrated orientation.
We denote $\mathcal{X} = \{\pos{0}{\imu_{C\minus M}},\cdots,\pos{0}{\imu_{C}}, \vel{0}{\imu_{C\minus M}},\cdots,\vel{0}{\imu_{C}}, \biasacc{}, \gravity\}$ the set of all these state variables.

\subsubsection{Preintegration factors}
To constrain the states with the accelerometer measurements, between consecutive nodes we preintegrate the accelerometer measurements $\properacc{i}$, collected at times $\time{i} \in [\frametime{k\minus1}, \frametime{k}]$ following the piecewise-linear continuous model of the \acp{lpm}~\cite{legentil2023latent}.
Using the relative rotations $\rot{\frametime{k\minus1}}{\time{i}}$ from~\eqref{eq:og_integration}, the preintegrated velocity $\dvel{k\minus1}{k}$ and position $\dpos{k\minus1}{k}$ measurements link consecutive nodes as
\begin{subequations}
    \begin{align}
        \pos{0}{\imu_k} =& \pos{0}{\imu_{k\minus1}} + \vel{0}{\imu_{k\minus1}}\dtframe{k} + \tfrac{1}{2}\gravity\dtframe{k}^2 + \rot{0}{\imu_{k\minus1}}\dpos{k\minus1}{k},
        \label{eq:oga_acc_preint_pos}
        \\
        \vel{0}{\imu_k} =& \vel{0}{\imu_{k\minus1}} + \gravity\dtframe{k} + \rot{0}{\imu_{k\minus1}}\dvel{k\minus1}{k},
        \label{eq:oga_acc_preint_vel}
    \end{align}
\end{subequations}
with $\dtframe{k} = \frametime{k} - \frametime{k\minus1}$.
By subtracting the left-hand side of~\eqref{eq:oga_acc_preint_pos} and~\eqref{eq:oga_acc_preint_vel} from the right-hand side, we form preintegrated residuals $\mathbf{e}_f^{k}$ as
\begin{equation}
    \mathbf{e}_f^k = \begin{bmatrix}
    \pos{0}{\imu_{k\minus1}} - \pos{0}{\imu_k} + \vel{0}{\imu_{k\minus1}}\dtframe{k} + \tfrac{1}{2}\gravity\dtframe{k}^2 + \rot{0}{\imu_{k\minus1}}\dpos{k\minus1}{k}
    \\
    \vel{0}{\imu_{k\minus1}} - \vel{0}{\imu_k} + \gravity\dtframe{k} + \rot{0}{\imu_{k\minus1}}\dvel{k\minus1}{k}
    \end{bmatrix}.
\end{equation}

\subsubsection{Wheel factors}
Integrating~\eqref{eq:og_integration} from $\frametime{k\minus1}$ to $\frametime{k}$ provides the displacement $\Delta{\mathbf{p}}_{k\minus1}^{k}$ of the encoder expressed in the encoder frame at $\frametime{k\minus1}$.
The corresponding residual is
\begin{equation}
    \mathbf{e}_\encoder^{k} = (\rot{0}{\encoder_{k\minus1}})^\top\left(\pos{0}{\encoder_k} - \pos{0}{\encoder_{k\minus1}}\right) - \Delta{\mathbf{p}}_{k\minus1}^{k},
    \label{eq:oga_wheel_residual}
\end{equation}
with $\rot{0}{\encoder_k} = \rot{0}{\imu_k}(\rot{\encoder}{\imu})^\top$ and $\pos{0}{\encoder_k} = \pos{0}{\imu_k} + \rot{0}{\imu_k}\pos{\imu}{\encoder}$, where $\pos{\imu}{\encoder}$ is the position of the encoder in the \ac{imu} frame obtained from the calibration $\trans{\encoder}{\imu}$.

\subsubsection{Optimization and marginalization}
Using the Levenberg-Marquardt algorithm, the state is estimated each time a new node is added by solving
\begin{equation}
    \begin{aligned}
        \hat{\mathcal{X}} = \underset{\mathcal{X}}{\argmin}\ & \Vert\mathbf{e}_m\Vert^2 + \sum_{k=C-M}^{C}\Vert\accresidual{k}\Vert^2_{\Sigma_\acc\inv}
        \\
        & + \sum_{k=C-M}^{C}\ \sum_{\mathbf{q}\in\{\mathbf{n}_x,\mathbf{n}_y,\mathbf{n}_z\}}\rho\left(\big(\mathbf{q}^\top\boldsymbol{\Sigma}_\encoder^{-\frac{1}{2}}\mathbf{e}_\encoder^{k}\big)^2\right),
    \end{aligned}
    \label{eq:oga_optimization}
\end{equation}
where $\mathbf{n}_x^\top = \begin{bmatrix}1&0&0\end{bmatrix}$, $\cdots$, $\mathbf{n}_z^\top = \begin{bmatrix}0&0&1\end{bmatrix}$, and $\rho$ is the Cauchy loss function applied to the individual components of the encoder-based residual $\mathbf{e}_\encoder^k$.
The covariance $\boldsymbol{\Sigma}_\encoder$ of the encoder residual is defined as 
\begin{equation}
\boldsymbol{\Sigma}_\encoder = \text{diag}\big((\sigma_\perp\dtframe{k})^2, (\sigma_0 + \sigma_d\Vert\Delta{\mathbf{p}}_{k\minus1}^{k}\Vert)^2, (\sigma_\perp\dtframe{k})^2\big).
\end{equation}
Along the rolling direction (second component), $\sigma_0 = \SI{5}{\mm}$ and $\sigma_d = \SI{1}{\percent}$ of the travelled distance.
The lateral and vertical components act as soft non-holonomic constraints with $\sigma_\perp = \SI{0.1}{\m\per\s}$.
Each component $a \in \{x, y, z\}$ of the whitened residual forms a separate factor with its own Cauchy loss $\rho(\cdot)$: when the encoder disagrees with the accelerometer along an axis, the weight of that axis decreases, and the accelerometer drives the translation of the vehicle along it.
The scale of the loss is one standard deviation for the lateral and vertical components, and three standard deviations along the rolling direction.
The larger along-track scale prevents the rejection of the encoder for small disagreements.
Separating the axes prevents lateral and vertical disagreements (e.g., vertical motion over bumps) from rejecting the along-track information, while preserving the robustness to the large disagreements of slip.

When the window exceeds a user-defined duration, the oldest node is marginalized with the Schur complement of all the factors connected to it, linearized at the current estimate (with the Cauchy losses replaced by their iteratively-reweighted-least-squares weights).
This results in a Gaussian prior $\mathbf{e}_m$ on the position and velocity of the new oldest node, the accelerometer bias, and the gravity direction.
Random walks are added to the bias and gravity direction at each marginalization ($10^{-3}\,\mathrm{m\,s^{-2}/\sqrt{s}}$ and $10^{-4}\,\mathrm{rad/\sqrt{s}}$) so that they can slowly vary.
At initialization, the position of the first node is fixed, its velocity is given by the encoder, the bias has a zero-mean prior, and the gravity direction is initialized with the average specific force.
The pose at any time $t \geq \frametime{k}$ is a causal prediction from the newest optimized node $k$, using the gyroscope rotation $\rot{k}{t}$ and the preintegrated accelerometer measurements since $\frametime{k}$ as described by~\eqref{eq:oga_acc_preint_pos}

\section{LOCALIZATION}
\label{sec:localization}

While odometry is an important building block of any autonomous navigation stack, most autonomous driving applications require the vehicle to be localized within a map built a priori.
In such a context, odometry is only used locally: to correct the motion distortion of the exteroceptive data, to provide an initial guess (and potentially a prior) for map registration, and to propagate the pose estimate between registrations.
In this section, we present how \ac{og} odometry is integrated in two lidar localization pipelines, 2Fast-2Lamaa~\cite{legentil20262fast} and \ac{ltr}~\cite{burnett2022arewe}, in place of their original lidar-based odometry.
Both pipelines rely on a topometric representation of the environment (a chain or graph of submaps) and only require the submaps to be locally consistent.
They mainly differ in their submap representation (continuous distance field vs. point cloud), the size of their submaps, and the use of an odometry prior in the registration process.

Overall, topometric localization consists of two distinct phases: mapping and localization.
In a teach-and-repeat context, the former is generally performed while controlling the robot manually or using a conservative exploration algorithm (teach), and the latter corresponds to the autonomous navigation along the mapping trajectory (repeat).
In a more general topometric localization context, the mapping and localization runs do not need to be accurately repeating one another; they only need to live on the same topological graph. 
During the mapping phase, the lidar scans are accumulated into submaps based on any odometry estimate of choice.
The definition of a submap in both 2Fast-2Lamaa and \ac{ltr} is based on travelled distance (\SI{300}{\m} and \SI{30}{\m}, respectively, in our experiments). 
Each submap is associated with one (\ac{ltr}) or multiple (2Fast-2Lamaa) vertices in a topological representation of the trajectory.
The vertices are linked based on the temporality of the mapping trajectory and optionally through loop-closure detections.
For the localization phase, each live lidar scan is registered against the submap attached to the nearest vertex.
Thus, the submaps only need to be locally consistent since the vehicle is localized to the nearest vertex rather than in a global frame.

\input{sections/localization_2f2l}

\subsection{LTR}
\label{sec:loc_ltr}
The second localization pipeline is the lidar version~\cite{burnett2022arewe} of \ac{vtr}~\cite{furgale2010vtr}, which has been used for closed-loop deployments on off-road vehicles~\cite{krawciw2026local}.
In~\cite{burnett2022arewe}, both the odometry and the map registration rely on lidar \ac{icp}.
However, the framework is modular, and the source of odometry for both the mapping and localization phases can be swapped to any other source of ego-motion estimation.
Accordingly, we have implemented modules for ground-truth and \ac{og}-based odometry.

During the localization phase, the odometry estimate play two roles.
First, it is used to undistort the live scan. Second, it provides a prior on $\trans{\map_m}{\frametime{i}}$, the pose of the vehicle at time $\frametime{i}$ with respect to the nearest vertex/submap $\map_m$.
The undistortion is performed under the assumption of constant body velocities during the lidar scan.
Using \ac{og} odometry, these velocities are obtained from the scan-to-scan prediction $\Delta\trans{\frametime{i\minus1}}{\frametime{i}}$ in~\eqref{eq:og_increment}.

Denoting $\frametime{j}$ as the time of the last successful localization with respect to the submap $\map_{m'}$ and $\transest{\map_{m'}}{\frametime{j}}$ as the associated estimated localization pose, the prior is obtained by compounding the mapping edges and the odometry since $\frametime{j}$:
\begin{equation}
    \check{\mathbf{T}}_{\map_m}^{\frametime{i}} = \trans{\map_m}{\map_{m'}}\,\transest{\map_{m'}}{\frametime{j}}\,\Delta\trans{\frametime{j}}{\frametime{i}},
\end{equation}
where $\trans{\map_m}{\map_{m'}}$ is the relative pose between the current and previously used submaps (from the mapping phase). 
The localization is then performed with point-to-point \ac{icp} residuals and the prior as
\begin{equation}
\begin{aligned}
    \transest{\map_m}{\frametime{i}} = \underset{\trans{\map_m}{\frametime{i}}}{\argmin}& \sum_{k} \Vert\mathbf{p}_k - \trans{\map_m}{\frametime{i}}\mathbf{q}_k\Vert^2_{\mathbf{R}_k\inv}
    \\
    & + \Vert\Log\left(\check{\mathbf{T}}_{\map_m}^{\frametime{i}}(\trans{\map_m}{\frametime{i}})\inv\right)\Vert^2_{\mathbf{Q}\inv},
    \label{eq:ltr_localization}
\end{aligned}
\end{equation}
where $\mathbf{q}_k$ is a point of the undistorted live scan expressed in the vehicle frame, $\mathbf{p}_k$ is its associated point in the submap, and $\mathbf{R}_k$ and $\mathbf{Q}$ are the covariances of the measurement and prior terms, respectively.
Without the prior factor (second term of \eqref{eq:ltr_localization}), the odometry is only used to initialize the \ac{icp} registration.

\section{EXPERIMENTAL SETUP}
\label{sec:setup}
\input{sections/experimental_setup}

\section{ODOMETRY ANALYSIS}
\label{sec:odom_analysis}
\input{sections/odometry_analysis}
 
\section{LOCALIZATION ANALYSIS}
\label{sec:loc_analysis}
\input{sections/localization_analysis}

\section{DISCUSSION}
\label{sec:discussion}
\input{sections/discussion}

\section{CONCLUSION}
\label{sec:conclusion}
\input{sections/conclusion}

\bibliographystyle{ieeetr}
\bibliography{references,newreferences}

%\begin{IEEEbiographynophoto}
%    Anonymous
%\begin{IEEEbiographynophoto}
%    Anonymous
%\begin{IEEEbiographynophoto}
%    Anonymous
%\begin{IEEEbiographynophoto}
%    Anonymous
%\begin{IEEEbiographynophoto}
%    Anonymous

\vfill\pagebreak

\clearpage
\input{appendix.tex}

\end{document}

%% file: macros.tex
\usepackage[dvipsnames]{xcolor}
\usepackage{moreverb,url}
\usepackage{amsmath,amsfonts,amssymb}
\usepackage{tikz,tkz-euclide}
\usepackage{balance}

\usepackage{cite}
\usepackage{amsmath,amssymb,amsfonts}
\usepackage{algorithmic}
\usepackage{graphicx,color}
\usepackage{textcomp}
\usepackage{xcolor}
\usepackage{hyperref}
\usepackage{tabularx}
\usepackage{multirow}
\usepackage{booktabs}
\usepackage{siunitx}
\newcolumntype{Y}{>{\centering\arraybackslash}X}

\usepackage{algorithm,algorithmic}
\def\BibTeX{{\rm B\kern-.05em{\sc i\kern-.025em b}\kern-.08em
    T\kern-.1667em\lower.7ex\hbox{E}\kern-.125emX}}
\AtBeginDocument{\definecolor{tmlcncolor}{cmyk}{0.93,0.59,0.15,0.02}\definecolor{NavyBlue}{RGB}{0,86,125}}

\usepackage{longtable}
\newcolumntype{L}{>{\raggedright\arraybackslash}p{0.13\textwidth}}
\newcolumntype{C}{>{\raggedright\arraybackslash}p{0.09\textwidth}}
\newcolumntype{M}{>{\centering\arraybackslash}p{0.05\textwidth}}

\usepackage{pifont}% http://ctan.org/pkg/pifont
\newcommand{\xmark}{\ding{55}}%

\usepackage{siunitx}
\usetikzlibrary{decorations,calligraphy}
\usetikzlibrary{calc}
\tikzset{>=latex}

\usepackage[nolist,nohyperlinks]{acronym}

\newcommand\todo[1]{{\color{red}{#1}}}
\usepackage[normalem]{ulem}
\DeclareRobustCommand\added[1]{{\color{blue}{#1}}}

\newcommand{\ticks}[1]{e_{#1}}
\newcommand{\ticksvec}[1]{\mathbf{e}_{#1}}

\def\m{m}
\def\mm{\m\text{-}1}

\def\dist{d}

\def\minus{\text{-}}
\def\plus{\text{+}}
\def\Exp{\text{Exp}}
\def\Log{\text{Log}}
\def\argmin{\text{argmin}}
\def\inv{^{-1}}

\renewcommand\time[1]{{t_{#1}}}
\newcommand\frametime[1]{{\tau_{#1}}}

\def\Tc{{\mathbf{T}_I^L}}

\newcommand\trans[2]{{\mathbf{T}_{#1}^{#2}}}
\newcommand\transest[2]{{\hat{\mathbf{T}}_{#1}^{#2}}}

\newcommand\rot[2]{{\mathbf{R}_{#1}^{#2}}}

\newcommand\pos[2]{{\mathbf{p}_{#1}^{#2}}}

\newcommand\vel[2]{{\mathbf{v}_{#1}^{#2}}}

\def\imu{{I}}
\def\encoder{{E}}
\def\gti{{GT_I}}

\def\lidar{{L}}

\def\gravity{{\mathbf{g}}}

\newcommand\angvel[1]{{\boldsymbol{\omega}_{#1}}}

\def\acc{{f}}
\newcommand\properacc[1]{{\tilde{\mathbf{\acc}}_{#1}}}

\newcommand\biasacc[1]{{\mathbf{b}_{\acc}^{#1}}}

\newcommand\accresidual[1]{{\mathbf{e}_{\acc}^{#1}}}

\newcommand\dpos[2]{{\Delta\tilde{\mathbf{p}}_{#1}^{#2}}}
\newcommand\dvel[2]{{\Delta\tilde{\mathbf{v}}_{#1}^{#2}}}

\def\coordinate{{\mathbf{e}}}

\newcommand\dtframe[1]{{\Delta\frametime{#1}}}

\newcommand{\pointcloud}[2]{{\mathcal{P}_{#1}^{#2}}}

\newcommand\lidarpoint[2]{{\mathbf{x}_{#1}^{#2}}}

\newcommand\pointtime[1]{{\mathtt{t}}_{#1}}
\newcommand\lidarpointundis[2]{{\bar{\mathbf{x}}_{#1}^{#2}}}

\def\map{\mathcal{M}}

\begin{acronym}[AAAAAAAAA]
    \acro{1d}[1D]{One-Dimensional}
    \acro{2d}[2D]{Two-Dimensional}
    \acro{2fast}[2Fast-2Lamaa]{Fast Field-based Agent-Subtracted Tightly-coupled Lidar Localisation And Mapping with Accelerometer and Angular-rate}
    \acro{3d}[3D]{Three-Dimensional}
    \acro{adas}[ADAS]{Advanced Driver-Assistance System}
    \acro{awd}[AWD]{All-Wheel-Drive}
    \acro{cas}[CAS]{Centre for Autonomous Systems}
    \acro{cnn}[CNN]{Convolutional Neural Network}
    \acro{cpu}[CPU]{Central Processing Unit}
    \acro{doals}[DOALS]{Urban Dynamic Objects LiDAR}
    \acro{dof}[DoF]{Degree-of-Freedom}
    \acro{dro}[DRO]{Direct Radar Odometry}
    \acro{dvs}[DVS]{Dynamic Vision Sensor}
    \acrodefplural{dvs}[DVS's]{Dynamic Vision Sensors}
    \acro{ekf}[EKF]{Extended Kalman filter}
    \acro{fifo}[FIFO]{First In, First Out}
    \acro{fmcw}[FMCW]{Frequency-Modulated Continuous-Wave}
    \acro{fov}[FoV]{Field-of-View}
    \acro{fwd}[FWD]{Front-Wheel-Drive}
    \acro{gnss}[GNSS]{Global Navigation Satellite System}
    \acrodefplural{gnss}[GNSS's]{Global Navigation Satellite Systems}
    \acro{gp}[GP]{Gaussian Process}
    \acrodefplural{gp}[GPs]{Gaussian Processes}
    \acro{gpm}[GPM]{Gaussian Preintegrated Measurement}
    \acro{ugpm}[UGPM]{Unified Gaussian Preintegrated Measurement}
    \acro{gps}[GPS]{Global Position System}
    \acrodefplural{gps}[GPS's]{Global Position Systems}
    \acro{gpu}[GPU]{Graphic Processing Unit}
    \acro{hdr}[HDR]{High Dynamic Range}
    \acro{hri}[HRI]{Human-Robot Interactions}
    \acro{icp}[ICP]{Iterative Closest Point}
    \acro{idol}[IDOL]{IMU-DVS Odometry using Lines}
    \acro{iou}[IoU]{Intersection over Union}
    \acro{imu}[IMU]{Inertial Measurement Unit}
    \acro{in2laama}[IN2LAAMA]{INertial Lidar Localisation Autocalibration And MApping}
    \acro{kf}[KF]{Kalman Filter}
    \acro{kl}[KL]{Kullback–Leibler}
    \acro{lidar}[LiDAR]{Light Detection And Ranging Sensor}
    \acro{lio}[LIO]{lidar-inertial odometry}
    \acro{mems}[MEMS]{Micro-Electro-Mechanical System}
    \acro{lpm}[LPM]{Linear Preintegrated Measurement}
    \acro{map}[MAP]{Maximum A Posteriori}
    \acro{mle}[MLE]{Maximum Likelihood Estimation}
    \acro{mmwave}[mmWave]{millimeter wave}
    \acro{ndt}[NDT]{Normal Distribution Transform}
    \acro{og}[OG]{Odometer-Gyroscope}
    \acro{oga}[OGA]{Odometer-Gyroscope-Accelerometer}
    \acro{pca}[PCA]{Principal Component Analysis}
    \acro{pm}[PM]{Preintegrated Measurement}
    \acro{rcnn}[R-CNN]{Region-based Convolutional Neural Network}
    \acro{rgb}[RGB]{color}
    \acro{rgbd}[RGBD]{color-depth}
    \acro{rms}[RMS]{Root Mean Squared}
    \acro{rmse}[RMSE]{Root Mean Squared Error}
    \acro{ros}[ROS]{Robot Operating System}
    \acro{rpe}[RPE]{Relative Position Error}
    \acro{rrbt}[RRBT]{Rapidly Exploring Random Belief Trees}
    \acro{sde}[SDE]{Stochastic Differential Equation}
    \acro{SE3}[SE(3)]{Special Euclidean group in three dimensions}
    \acro{slam}[SLAM]{Simultaneous Localisation And Mapping}
    \acro{so3}[$\mathfrak{so}$(3)]{Lie algebra of special orthonormal group in three dimensions}
    \acro{SO3}[SO(3)]{Special Orthonormal rotation group in three dimensions}
    \acro{sota}[SotA]{state-of-the-art}
    \acro{upm}[UPM]{Upsampled-Preintegrated-Measurement}
    \acro{uts}[UTS]{University of Technology, Sydney}
    \acro{vi}[VI]{Visual-Inertial}
    \acro{vio}[VIO]{Visual-Inertial Odometry}
    \acro{vo}[VO]{Visual Odometry}
    \acro{vtr}[VTR]{Visual Teach and Repeat}
    \acro{ltr}[LTR]{Lidar Teach and Repeat}
\end{acronym}

%% file: sections/introduction.tex
\begin{figure*}
    \centering
    \def\imgheight{3.6cm}
    \def\hdist{0.1cm}
    \def\legenddist{0.05cm}
    \def\legendtextsize{\small}
    \resizebox{\linewidth}{!}{%
    \begin{tikzpicture}
        \node[inner sep=0, outer sep=0] (photo) {\includegraphics[height=\imgheight]{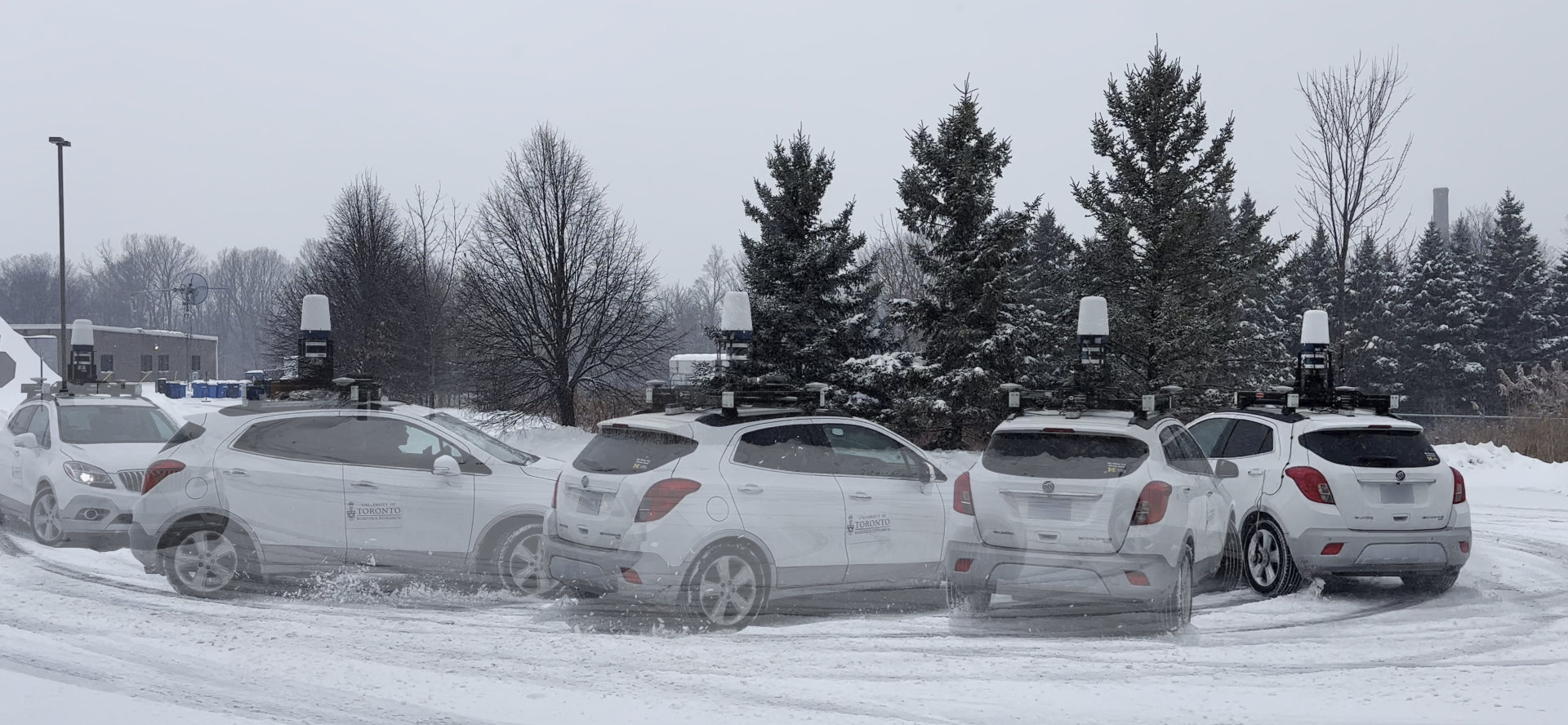}};
        \node[inner sep=0, outer sep=0, right=\hdist of photo] (traj) {\includegraphics[height=\imgheight]{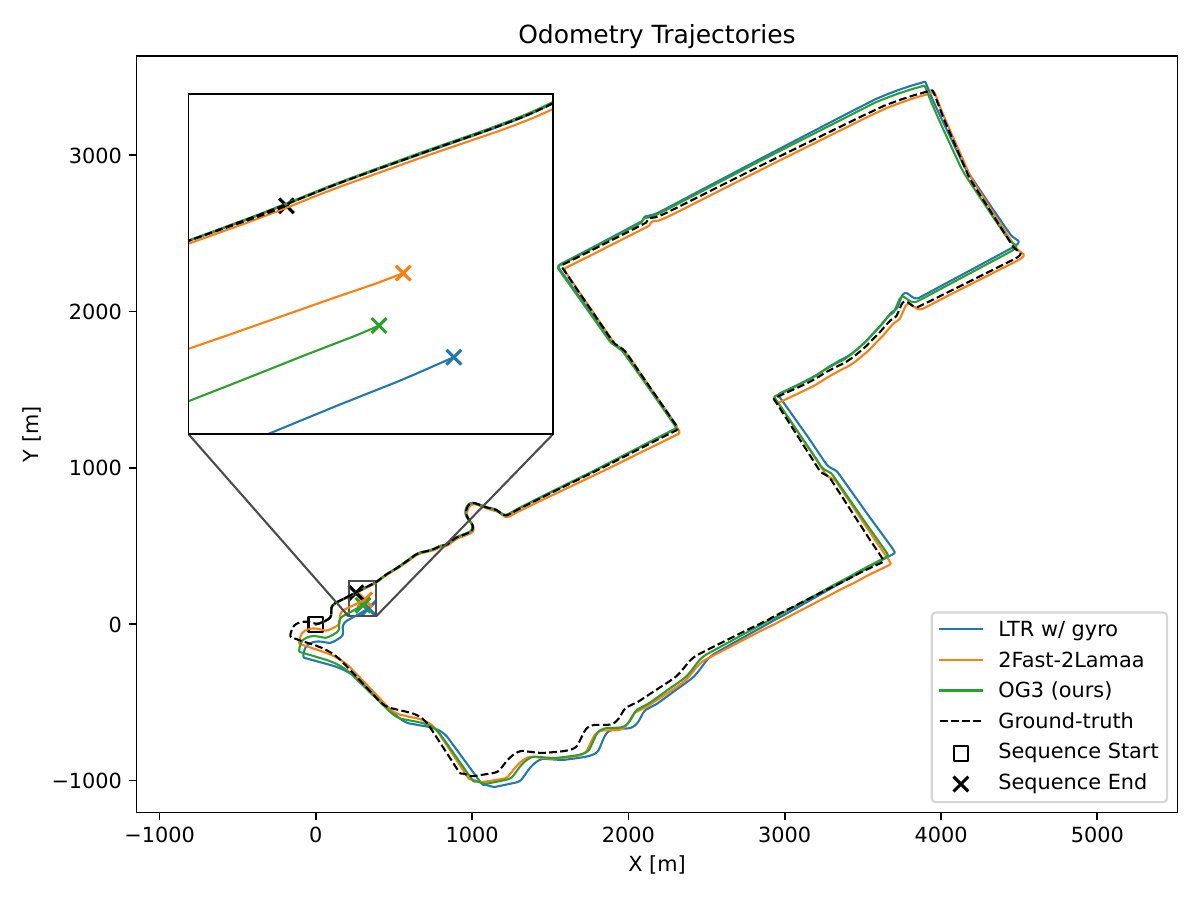}};
        \node[below=\legenddist of photo] {\legendtextsize (a) Induced slippage on snow};
        \node[below=\legenddist of traj] {\legendtextsize (b) Results on a \SI{16.4}{\km} gravel road};
    \end{tikzpicture}}
    \caption{This field report analyzes the performance of a simple Odometer-Gyroscope (OG) odometry for autonomous driving using around \SI{1000}{\km} of data. Most wheel-based odometry approaches only estimate planar motion. In this work, we integrate data from a 3-axis gyroscope to lift wheel-based odometry for SE(3) state estimation. We demonstrate the accuracy of the OG odometry with self-collected data, pushing the limits of wheel-based estimation by purposely violating its no-slip assumption on snow-covered ground (a), and with public datasets with various on-road environments including gravel roads. Even in such conditions, the OG is competitive with state-of-the-art lidar-inertial odometry frameworks.
    %\todo{Blurred for anonymity.}
    }
    \label{fig:teaser}
\end{figure*}

Wheel odometry is one of the oldest ego-motion estimation techniques in mobile robotics.
Counting the rotations of a wheel is simple, cheap, and computationally efficient.
Yet, over the past decades, wheel odometry has gathered a rather poor reputation.
It is commonly described as inaccurate, limited to planar motion, and unreliable as soon as the wheels slip on the ground~\cite{borenstein1996measurement}.
Motivated by the need for accurate and robust ego-motion estimation, the robotics community has put a tremendous amount of effort into exteroceptive sensor-based odometry and \ac{slam} with cameras, lidars, and radars~\cite{cadena2016past,lee2024lidar,harlow2024newwave}.
In the context of autonomous driving, public benchmarks, starting with the KITTI dataset~\cite{geiger2012kitti}, have driven this research by ranking methods based on their drift over kilometres of trajectories.
Interestingly, simple wheel-based baselines are almost never part of these comparisons, and few automotive datasets even provide wheel-encoder data.

The authors of~\cite{legentil2025dowe} questioned this state of affairs by evaluating one of the simplest odometry algorithms: the direct integration of a wheel encoder and a yaw-rate gyroscope, denoted \ac{og} odometry.
On the Boreas leaderboard~\cite{burnett2023boreas}, the planar \ac{og} odometry outperformed all the state-of-the-art radar-based methods with a relative translation error of \SI{0.20}{\percent}.
However, SE(2) estimates are of limited use for a full autonomy stack.
Real roads are not flat, and highway ramps, bridges, or hilly rural roads make planar odometry inconsistent with the 3D maps used for localization.
In this work, we extend \ac{og} odometry to SE(3) by integrating the full three-axis gyroscope measurements, and we show that, given a simple calibration procedure, it reaches levels of accuracy close to \ac{sota} \ac{lio} frameworks for a negligible computational cost.

Beyond these results, we believe that odometry accuracy is not the most relevant metric for autonomous driving.
In most real-world deployments, the vehicle navigates between known locations within a map built beforehand.
Therefore, the critical enabling component is localization, and odometry is `only' used locally: to correct the motion distortion of exteroceptive data, to provide an initial guess (and potentially a prior) for map registration, and to propagate the pose estimate between registration steps.
State-of-the-art lidar localization pipelines, such as \ac{ltr}~\cite{burnett2022arewe} or 2Fast-2Lamaa~\cite{legentil20262fast}, generally rely on lidar(-inertial) odometry for these tasks.

Thus, each lidar scan is processed twice: once for scan-to-scan odometry and once for scan-to-map registration.
Replacing the lidar odometry with \ac{og} odometry has several appealing properties.
The computational cost of the odometry becomes negligible (a few microseconds per integration step), the pose is available at the frequency of the proprioceptive sensors, and the motion estimate is completely agnostic to the geometry of the environment and to the presence of dynamic objects.
The latter is especially relevant in geometrically degenerate environments such as tunnels, open fields, or bridges, where lidar odometry is known to struggle~\cite{lisus2026boreasrt}.

Naturally, \ac{og} odometry has its own weaknesses.
Its fundamental assumption is the absence of slip between the wheel and the ground.
It is also sensitive to the calibration of the wheel scale and of the encoder-gyroscope extrinsics, and to the slowly varying biases of the gyroscope.
The question is how much these limitations matter in the field.
To answer this question, we leverage around \SI{1000}{\km} of automotive data from the Boreas~\cite{burnett2023boreas} and Boreas Road Trip~\cite{lisus2026boreasrt} datasets, collected on the same platform over several years in various environments ranging from highly structured suburban areas to geometrically challenging tunnels and dirt roads on farmland.
These datasets also span a wide range of weather conditions from sunny summer days to snowstorms.
As normal driving rarely generates significant slippage, we also collected data on a university campus where the driver purposely induced slippage on snow-covered roads by pulling the handbrake in sharp turns, with differences between the wheel-measured and ground-truth velocities of up to \SI{7}{\m\per\s}.
Figure~\ref{fig:teaser} illustrates such a slippage.

While we also propose a simple slip-resilient extension of \ac{og} odometry, this field report primarily aims to factually analyze the performance, the limitations, and the practical implications of wheel-gyroscope state estimation for autonomous driving.
Concretely, we address the following questions: How accurate is SE(3) \ac{og} odometry compared to \ac{sota} lidar-inertial odometry over hundreds of kilometres of diverse environments?
How sensitive is it to the gyroscope quality and to the gyroscope bias estimation strategy?
Can it replace lidar odometry within lidar localization pipelines without degrading the localization accuracy, and can the prior maps themselves be built without lidar odometry?
What happens to odometry and localization when the no-slip assumption is strongly violated, and how should the odometry be used in the localization process in such scenarios?
Can the accelerometer, available in any \ac{imu}, mitigate the impact of slip?

To summarize, our contributions are:
\begin{itemize}
    \item An SE(3) formulation of \ac{og} odometry with a 5-\ac{dof} encoder-gyroscope calibration procedure and a simple static-detection-based gyroscope bias estimation.
    \item An extensive odometry evaluation with more than \SI{1000}{\km} of automotive data, including a gyroscope-quality ablation that compares a high-quality gyroscope with low-cost ones.
    \item The integration of \ac{og} odometry in two lidar localization pipelines, 2Fast-2Lamaa~\cite{legentil20262fast} and \ac{ltr}~\cite{burnett2022arewe}, with ablations on the source of the trajectory used to build the maps, on the use of an odometry prior in the registration, and on the frequency of the map registration.
    \item A new set of sequences with induced slippage, which will be made publicly available, and an analysis of the impact of slip on both odometry and localization.
    \item \Ac{oga} odometry, a lightweight and causal sliding-window estimator that fuses the encoder and accelerometer measurements with a robust loss to mitigate the impact of wheel slip, as a drop-in replacement of \ac{og} odometry for odometry and localization.
\end{itemize}

The rest of this paper is organized as follows.
Section~\ref{sec:related} reviews the related literature.
Section~\ref{sec:problem} formally states the problem, and Section~\ref{sec:odometry} presents \ac{og} odometry, its calibration, and its slip-resilient extension, \ac{oga} odometry.
The two localization pipelines are described in Section~\ref{sec:localization}.
After describing our experimental setup in Section~\ref{sec:setup}, we analyze the odometry and localization results in Sections~\ref{sec:odom_analysis} and~\ref{sec:loc_analysis}, respectively.
Finally, Section~\ref{sec:discussion} discusses the lessons learned, practical recommendations, and limitations of this study, before Section~\ref{sec:conclusion} concludes the paper.

%% file: sections/related_work.tex
\subsection{Wheel-based odometry and dead reckoning}

Integrating wheel rotations to estimate a robot's motion is as old as mobile robotics itself.
For differential-drive robots, the systematic errors caused by uncertain wheel diameters and wheelbase are the main source of drift, and they are traditionally mitigated through dedicated calibration procedures~\cite{borenstein1996measurement}.
Later, the odometry intrinsics were jointly calibrated with the extrinsics of exteroceptive sensors in a maximum-likelihood fashion~\cite{censi2013simultaneous}.
In the land-vehicle navigation community, the wheel odometer is generally used as an aiding source for an inertial navigation system~\cite{groves2013principles}.
The non-holonomic constraints of wheeled vehicles (no lateral and vertical velocity in the vehicle frame) were shown to significantly limit the drift of low-cost \acp{imu}~\cite{dissanayake2001aiding,niu2007accurate}, and the modelling of the odometer measurements in such systems has been carefully studied~\cite{ouyang2021insodometer}.
The self-calibration of the misalignment between the \ac{imu} and the odometer has been analyzed in terms of observability~\cite{wu2009selfcalibration}.
Recently, an online \ac{imu}-odometer calibration using raw GNSS measurements confirmed that the vertical translation between the two sensors is not observable for ground vehicles~\cite{song2026online}, similarly to the reduced 5-\ac{dof} calibration used in the present work.

In robotics, many works have fused wheel encoders and inertial data for dead reckoning.
Wheel-INS~\cite{niu2021wheel} and Wheel-SLAM~\cite{wu2023wheel} mount the \ac{imu} directly on the wheel to measure its rotation.
Invariant extended Kalman filters have been used for contact-aided~\cite{hartley2020contact} and slip-velocity-aware~\cite{yu2023fully} proprioceptive state estimation of legged and wheeled robots.
To go beyond planar motion, the authors of~\cite{zhang2021pose} model the local terrain as a manifold to lift 2D wheel odometry to 3D motion estimates.
Learning-based approaches have also been proposed to correct the errors of wheel and inertial models, for example with \acp{gp}~\cite{brossard2019learning} or neural networks~\cite{onyekpe2021whonet,jiang2025wing,li2026learning}.
For cars, the authors of~\cite{brossard2019rinsw} and~\cite{brossard2020aiimu} even discard the wheel information and learn to detect specific motion patterns (e.g., zero velocity or no lateral slip) or to adapt the noise parameters of an invariant Kalman filter, respectively, for \ac{imu}-only dead reckoning.
Similar ideas were applied to denoise gyroscope measurements for open-loop attitude estimation~\cite{brossard2020denoising} and to low-cost \ac{imu} dead reckoning of wheeled robots~\cite{guo2024modelbased}.

A common thread in most inertial-based dead reckoning methods is the need to estimate the \ac{imu} biases.
Stationary periods provide `free' information to do so: zero-velocity and zero-angular-rate updates have been extensively studied for pedestrian navigation~\cite{skog2010zerovelocity,wahlstrom2021fifteen}, adapted to land vehicles by detecting stops from the \ac{imu} vibration signature~\cite{li2024stationary}, and combined with wheel odometry on planetary rovers that periodically stop to recalibrate~\cite{kilic2019improved}.
\ac{og} odometry uses the simplest version of this idea: the vehicle is considered static when the encoder does not tick, and the gyroscope biases are estimated by averaging the corresponding measurements.

In contrast with the ever-increasing complexity of the above approaches, we purposely use one of the simplest possible models: the forward displacement of a single fixed-orientation wheel combined with the integration of the three-axis gyroscope.
The relevance of this approach for SE(2) odometry was demonstrated in~\cite{legentil2025dowe}.
The present work extends it to SE(3), analyzes its limitations with field data, and evaluates its use for map-based localization.

\subsection{Wheel slip and adverse conditions}

The no-slip assumption is the Achilles' heel of wheel-based odometry.
The problem has been extensively studied in the context of planetary exploration, where rovers operate on loose and steep terrain~\cite{gonzalez2018slippage}.
Early works detected slippage from motor currents~\cite{ojeda2006current} or by comparing wheel odometry with visual odometry~\cite{helmick2006slip}.
Using only proprioceptive sensors, the authors of~\cite{kilic2019improved} periodically stop the rover to apply zero-velocity and zero-angular-rate updates in a wheel-inertial filter, and~\cite{kilic2021slip} later triggers these stops based on a \ac{gp} prediction of the slip.
Learning-based approaches have also been proposed to estimate longitudinal slip~\cite{nourizadeh2023situ} and lateral skid~\cite{nourizadeh2024situ} of outdoor robots from \ac{imu} and wheel-encoder data only.
For skid-steer platforms, slip is inherent to the locomotion.
Accordingly, several works focus on more accurate kinematic and dynamic models, from high-fidelity physics-based models~\cite{seegmiller2016high} to the evaluation of kinematic models on snow and ice~\cite{baril2020evaluation}, and data-driven motion models~\cite{baril2024drive}.
In the automotive domain, the related problems of sideslip-angle estimation~\cite{puscul2024literature,haudum2018vehicle} and tire-road friction estimation~\cite{khaleghian2017technical} are generally addressed for vehicle control and driver assistance rather than for long-term ego-motion estimation.

Adverse weather does not only affect wheel-ground contact.
Precipitation, fog, and snow also degrade the data from cameras and lidars~\cite{zhang2023perception}, which motivated the collection of winter driving datasets such as CADC~\cite{pitropov2021canadian} and Boreas~\cite{burnett2023boreas}.
Interestingly, lidar localization was shown to remain accurate in moderate snow and rain~\cite{burnett2022arewe}, and a field report on winter teach-and-repeat in subarctic forests identified the accumulated snow on the ground, rather than falling snow, as the main source of difficulty for lidar localization~\cite{baril2022kilometer}.
The present work does not attempt to model or detect slip.
Instead, we quantify how much slip is needed to significantly degrade \ac{og} odometry, and how this degradation propagates to map-based localization, using data where slip is purposely induced on snow-covered roads.

\subsection{Wheel odometry in exteroceptive state estimation}

Modern \ac{lio} frameworks display impressive levels of accuracy and robustness~\cite{xu2022fastlio2,chen2023dlio,vizzo2023kiss,he2023pointlio,chen2024iglio,koide2024glim,ferrari2024madicp,legentil20262fast}, as do radar-based methods~\cite{adolfsson2023cfear,burnett2024continuous,lisus2025doppler,legentil2025dro} (we refer the reader to~\cite{lee2024lidar} and~\cite{harlow2024newwave} for recent surveys).
However, they remain sensitive to the geometry of the environment.
In long tunnels, on highways, or in open fields, the registration problem becomes degenerate along some directions~\cite{zhang2016degeneracy}.
Localizability-aware registration methods detect such degeneracies and constrain the optimization along the ill-conditioned directions~\cite{tuna2024xicp,lee2025genzicp}.
A recent field analysis of these techniques concluded that most of them still rely on external odometry to fill the information gap~\cite{tuna2025informed}.

A natural source of such external information for ground vehicles is wheel odometry.
In visual-inertial estimation, wheel encoders were shown to make the scale observable under the constrained motions of ground vehicles~\cite{wu2017vins}.
Many visual-inertial-wheel odometry frameworks followed, with pre-integrated wheel-inertial constraints~\cite{liu2019visual}, vehicle dynamics models~\cite{kang2019vins}, online calibration of the wheel intrinsics and extrinsics~\cite{lee2020visual}, invariant filtering~\cite{hua2023piekf}, or line features~\cite{zhang2025plviwo}.
More general multi-sensor-aided inertial navigation systems also treat wheel odometry as one of many aiding sources~\cite{lee2025mins,yin2024groundfusion}.
Similarly, wheel encoders have been integrated in lidar-inertial pipelines~\cite{su2021grloam,yuan2023liwo}, including for skid-steer robots with online calibration~\cite{okawara2024tightly} or online learning~\cite{okawara2025tightly} of the kinematic model to cope with slip.
Closer to the spirit of our work, Kinematic-ICP~\cite{guadagnino2025kinematic} uses the wheel odometry of planar robots as a motion prior in lidar registration and adaptively balances it with the lidar data.
In all these works, wheel odometry is an auxiliary measurement that supports an exteroceptive estimator.
In contrast, we investigate whether the exteroceptive odometry can be removed altogether, keeping the lidar only for registration against a prior map.

\subsection{Map-based localization}

Accurate localization within a prior map is a key enabler of autonomous driving, with accuracy and integrity requirements that can be derived from the geometry of roads and vehicles~\cite{reid2019localization}.
Early automotive works built lidar reflectivity maps of the ground and localized the vehicle with a particle filter that used GPS, \ac{imu}, and wheel odometry as the motion model~\cite{levinson2007map,levinson2010robust}.
Later, multiresolution Gaussian mixture maps improved robustness to poor weather and changes in the environment~\cite{wolcott2017robust}, and \ac{ndt}-based scan matching became a standard tool for automated driving~\cite{akai2017robust}.
Recent frameworks address large-scale and long-term localization with efficient coarse-to-fine registration~\cite{sun2020localising}, flexible map manipulation~\cite{blanco2025mola}, or lifelong submap management~\cite{fang2025liloc}.
We refer the reader to~\cite{elhousni2020survey} for a survey of 3D lidar localization, and to~\cite{yin2025general} for the related problem of place recognition (global relocalization).

An alternative to localization in a single globally consistent map is topometric localization.
It was shown early on that repeated navigation does not require a globally consistent map~\cite{brooks1987teachandrepeat,baumgartner1994teachandrepeat}, and topometric approaches combine a topological graph of places with local metric information~\cite{badino2011visual}.
This idea is at the core of \ac{vtr}~\cite{furgale2010vtr}, where the robot is localized relative to local submaps attached to the vertices of a pose graph built during a demonstration.
Over the years, \ac{vtr} has been extended to multi-modal localization for long-term operations~\cite{paton2016bridging}, to lidar~\cite{burnett2022arewe} and radar~\cite{qiao2025radar} sensing, and to local obstacle avoidance~\cite{sehn2023along}.
Lidar teach-and-repeat has also been deployed over kilometres of subarctic forest trails in winter~\cite{baril2022kilometer}, and a recent review argues that local maps are sufficient for most repeated navigation tasks~\cite{krawciw2026local}.
2Fast-2Lamaa~\cite{legentil20262fast} also implements a topometric localization mode with a chain of distance-field submaps.

In most modern lidar localization pipelines, the local motion between registrations is estimated with lidar {\mbox{(-inertial)}} odometry~\cite{burnett2022arewe,legentil20262fast,blanco2025mola}.
Interestingly, radar teach-and-repeat relies on a gyroscope to complement the radar~\cite{qiao2025radar}, and early automotive localization systems used wheel odometry in their motion model~\cite{levinson2007map}.
This paper builds upon these observations and systematically analyzes the use of \ac{og} odometry in place of lidar odometry for map-based localization, including for the construction of the maps themselves.

%% file: sections/localization_2f2l.tex
\subsection{2Fast-2Lamaa}
\label{sec:loc_2f2l}

2Fast-2Lamaa~\cite{legentil20262fast} is a lidar-inertial framework for odometry, mapping, and localization.
In its original form, it consists of two modules.
The first one corrects the motion distortion of each incoming lidar scan by estimating the continuous trajectory of the sensor during the scan with continuous \ac{imu} preintegration~\cite{legentil2023latent,legentil2024undistortion}.
The trajectory is locally parameterized by only eleven state variables (initial velocity, gravity direction, and \ac{imu} biases) that are estimated by minimizing point-to-plane and point-to-line distances between lidar features of consecutive scans.
The second module performs scan-to-map registration of the undistorted scans using a \ac{gp}-based distance field~\cite{legentil2024accurate}.
The map can either be built incrementally (odometry and mapping) or loaded from a previous traversal (pure localization).
In this work, we use 2Fast-2Lamaa in its pure localization mode, and we replace its lidar-inertial undistortion module with \ac{og} odometry.
Accordingly, the lidar data is not used for ego-motion estimation between scans anymore; it is solely used to register the scans against the prior map.

\subsubsection{Motion-distortion correction}

The first benefit of \ac{og} odometry for lidar localization is the availability of pose estimates at the frequency of the proprioceptive sensors (around \SI{200}{\hertz} in our setup). %, which is much higher than the lidar scan rate (typically \SI{10}{\hertz}).
Let us consider a lidar scan that starts at time $\frametime{i}$ and ends at $\frametime{i\plus1}$.
Each lidar point $\lidarpoint{\lidar}{j}$ is collected at time $\pointtime{j} \in [\frametime{i}, \frametime{i\plus1}]$.
Denoting $\time{k}$ and $\time{k\plus1}$ the two consecutive \ac{og} timestamps such that $\time{k} \leq \pointtime{j} < \time{k\plus1}$, the pose of the encoder frame at $\pointtime{j}$ is obtained by linear interpolation on SE(3)
\begin{equation}
    \trans{0}{\pointtime{j}} = \trans{0}{k}\ \Exp\left(\alpha_j\Log\left((\trans{0}{k})\inv\trans{0}{k\plus1}\right)\right),
    \label{eq:og_interpolation}
\end{equation}
with $\alpha_j = (\pointtime{j} - \time{k})/(\time{k\plus1} - \time{k})$, and where $\trans{0}{k}$ is \ac{og} pose~\eqref{eq:og_integration} at time $\time{k}$.
The undistorted point $\lidarpointundis{}{j}$, expressed in the encoder frame at the beginning of the scan, is then
\begin{equation}
    \begin{bmatrix}
        \lidarpointundis{}{j} \\ 1
    \end{bmatrix}
    = (\trans{0}{\frametime{i}})\inv\trans{0}{\pointtime{j}}\trans{\encoder}{\imu}\Tc
    \begin{bmatrix}
        \lidarpoint{\lidar}{j} \\ 1
    \end{bmatrix},
    \label{eq:og_undistortion}
\end{equation}
with $\Tc$ the extrinsic calibration between the lidar and the \ac{imu}.
We denote $\pointcloud{i}{}$ the resulting undistorted point cloud.
Similarly, the pose increment between the beginning of two consecutive scans is
\begin{equation}
    \Delta\trans{\frametime{i\minus1}}{\frametime{i}} = (\trans{0}{\frametime{i\minus1}})\inv\trans{0}{\frametime{i}}.
    \label{eq:og_increment}
\end{equation}

\subsubsection{Scan-to-map registration}

The localization step follows the original formulation of 2Fast-2Lamaa.
Given a submap $\map_m$ that provides a continuous approximation $\dist(\cdot)$ of the Euclidean distance to the closest surface, the global pose $\trans{\map_m}{{\frametime{i}}}$ of the undistorted scan $\pointcloud{i}{}$ is estimated as
\begin{equation}
    \transest{\map_m}{\frametime{i}} = \underset{\trans{\map_m}{{\frametime{i}}}}{\argmin} \sum_{\lidarpointundis{}{j}\in\pointcloud{i}{}} \rho\left(\dist\left(\trans{\map_m}{{\frametime{i}}}\begin{bmatrix}
        \lidarpointundis{}{j} \\ 1
    \end{bmatrix}\right)^2\right),
\end{equation}
using $\check{\mathbf{T}}_{\map_m}^{\frametime{i}} = \trans{\map_m}{{\frametime{i\minus1}}} \Delta\trans{\frametime{i\minus1}}{\frametime{i}}$ as the initial guess, and with $\rho(\cdot)$ the Cauchy loss function to attenuate outliers.
Note that no additional prior is used.

%% file: sections/experimental_setup.tex
\begin{figure*}
    \centering
        \def\hdist{0.12cm}
    \def\vdist{0.45cm}
    \def\legenddist{0.0cm}
    \def\datasetdist{0.1cm}
    \def\legendtextsize{\small}
    \def\datasettextsize{\normalsize}
    % TODO: check the route of each poster snapshot (file names are guesses: cam_farm_gravel, cam_forest_gravel_a, cam_freeway_b)
    \resizebox{\linewidth}{!}{%
    \begin{tikzpicture}
        \node[inner sep=0, outer sep=0] (a) {\includegraphics[width=5.6cm, height=4.68cm]{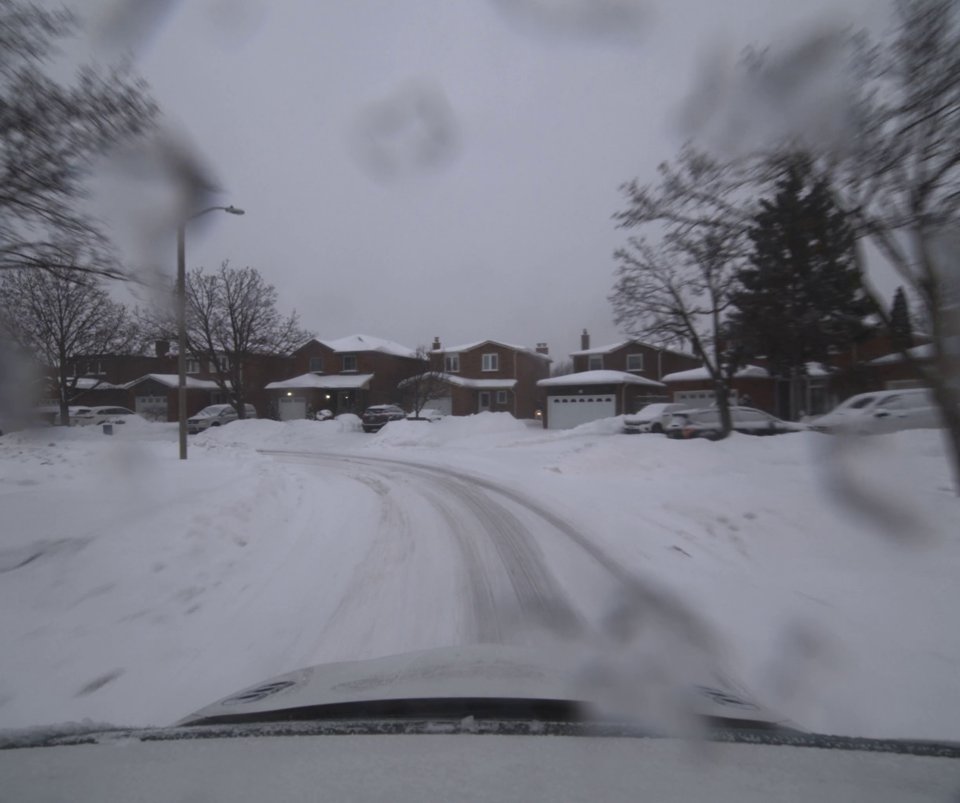}};
        \node[inner sep=0, outer sep=0, right=\hdist of a] (b) {\includegraphics[width=5.6cm, height=4.68cm]{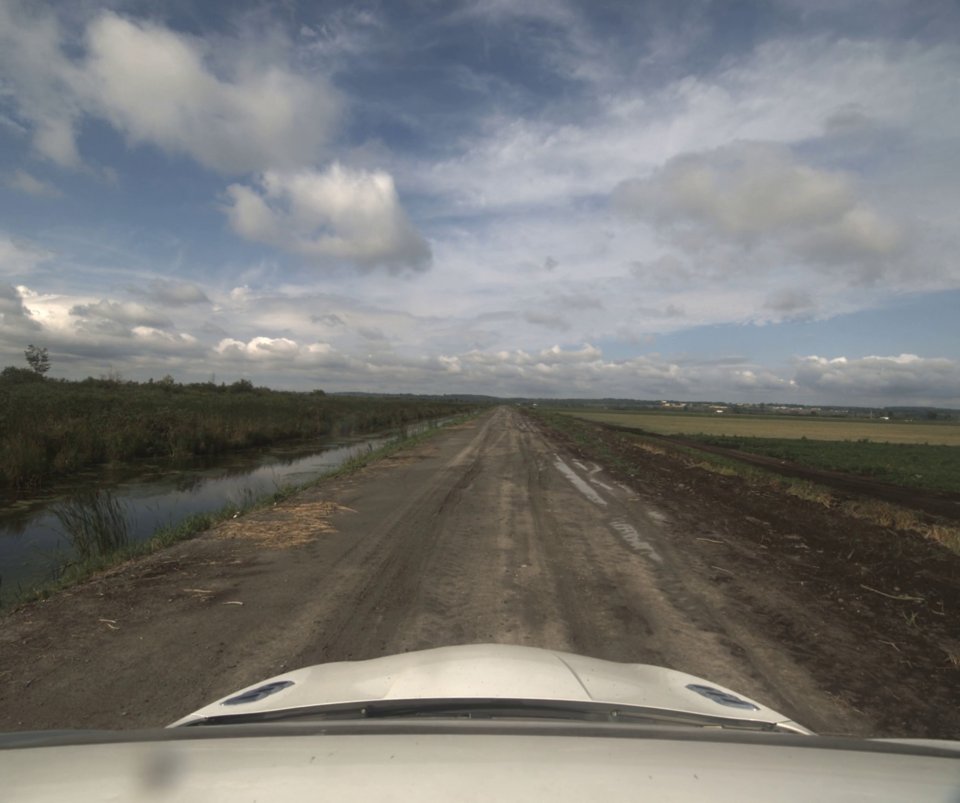}};
        \node[inner sep=0, outer sep=0, right=\hdist of b] (c) {\includegraphics[width=5.6cm, height=4.68cm]{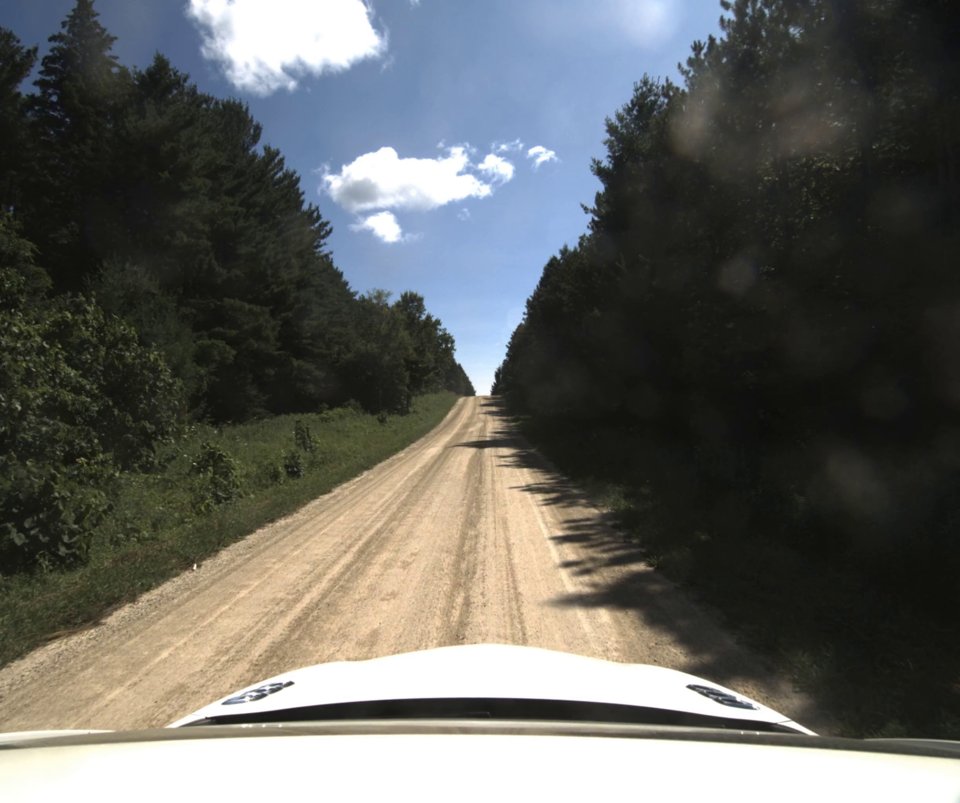}};
        \node[inner sep=0, outer sep=0, below=\vdist of a] (d) {\includegraphics[width=5.6cm, height=4.68cm]{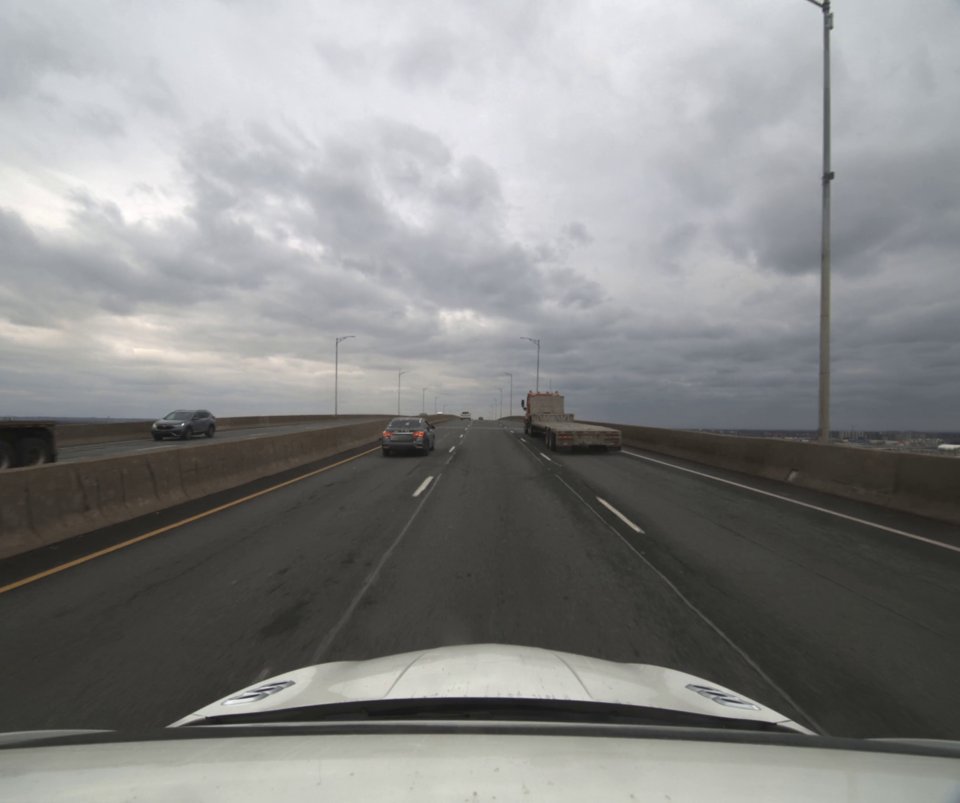}};
        \node[inner sep=0, outer sep=0, right=\hdist of d] (e) {\includegraphics[width=5.6cm, height=4.68cm]{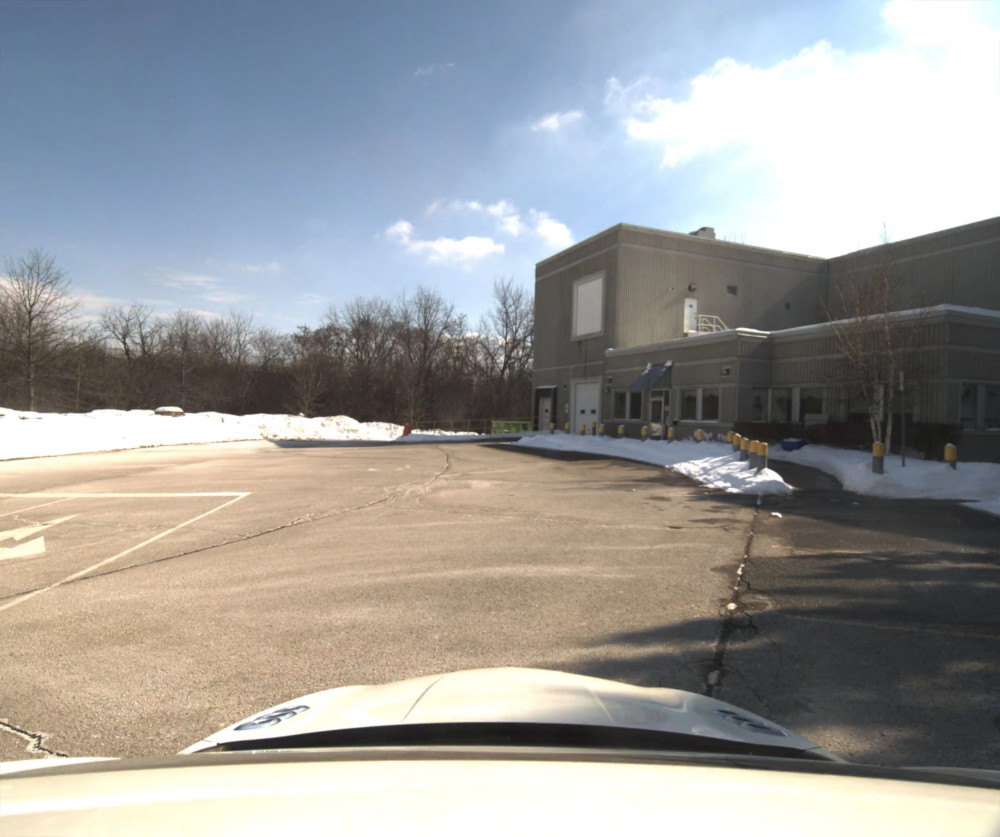}};
        \node[inner sep=0, outer sep=0, right=\hdist of e] (f) {\includegraphics[width=5.6cm, height=4.68cm]{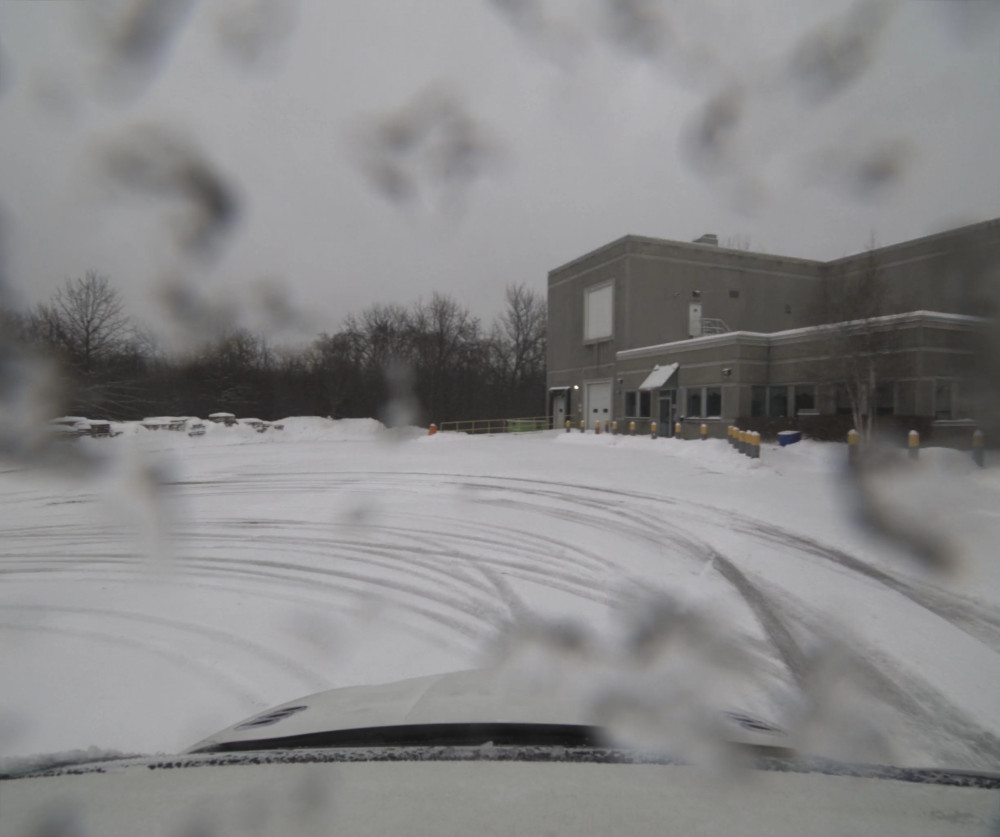}};
        \node[below=\legenddist of a] {\legendtextsize (a) \texttt{suburbs}};
        \node[below=\legenddist of b] {\legendtextsize (b) \texttt{farm}};
        \node[below=\legenddist of c] {\legendtextsize (c) \texttt{forest}};
        \node[below=\legenddist of d] {\legendtextsize (d) \texttt{skyway}};
        \node[below=\legenddist of e] {\legendtextsize (e) \texttt{campus}};
        \node[below=\legenddist of f] {\legendtextsize (f) \texttt{campus drift}};
        \node[fill=white,rounded corners=2pt,inner sep=3pt, below right=\datasetdist of a.north, anchor=north, align=left] {\datasettextsize \textbf{Boreas}};
        \node[fill=white,rounded corners=2pt,inner sep=3pt, below right=\datasetdist of b.north, anchor=north, align=left] {\datasettextsize \textbf{Boreas RT}};
        \node[fill=white,rounded corners=2pt,inner sep=3pt, below right=\datasetdist of c.north, anchor=north, align=left] {\datasettextsize \textbf{Boreas RT}};
        \node[fill=white,rounded corners=2pt,inner sep=3pt, below right=\datasetdist of d.north, anchor=north, align=left] {\datasettextsize \textbf{Boreas RT}};
        \node[fill=white,rounded corners=2pt,inner sep=3pt, below right=\datasetdist of e.north, anchor=north, align=left] {\datasettextsize \textbf{Self-collected}};
        \node[fill=white,rounded corners=2pt,inner sep=3pt, below right=\datasetdist of f.north, anchor=north, align=left] {\datasettextsize \textbf{Self-collected}};
    \end{tikzpicture}}
    \caption{Sample images from the onboard camera for different route types. The data spans suburban, rural, and highway environments in all seasons, from dusty gravel roads in summer (b)(c) to snow-covered roads during snowstorms (a)(f). \todo{Blurred for anonymity.}}
    \label{fig:data_samples}
\end{figure*}

To analyze the accuracy of \ac{og} odometry, we leverage two public automotive datasets and some self-collected data.
The former are the Boreas dataset~\cite{burnett2023boreas} and the Boreas Road Trip (Boreas RT) dataset~\cite{lisus2026boreasrt}.
Together, they represent approximately \SI{1000}{\km} of data collected over multiple years across various environments and weather conditions.
The collection platform consists of a standard car equipped with a wheel encoder, a 6-\ac{dof} \ac{imu}, a high-end 3D lidar, a 2D spinning radar, and an INS-RTK ground-truth solution.
While exhaustive in some regards, these datasets are collected with a `normal' driving behaviour that induces only very little slippage despite driving during snowstorms or on dirt roads.
To push the limits of \ac{og}, we collected 10 sequences over a \SI{2.7}{\km} on-campus route with and without driver-induced slippage.
These sequences were collected with the automotive platform shown in Figure~\ref{fig:teaser} and equipped with a wheel encoder, a Silicon Sensing DMU41 6-\ac{dof} \ac{imu}, a Velodyne Alpha Prime lidar, and an Applanix INS-RTK system for ground-truth.
In this paper, we refer to these data as \texttt{campus} and \texttt{campus drift}, and the data will be made publicly available upon publication of this paper.
Table~\ref{tab:data_overview} summarizes the different route types used in this work, and Figure~\ref{fig:data_samples} shows sample images from the onboard camera.

\begin{table*}
    \centering
    \caption{Overview of the route types used in this work. The average length and speed are per sequence.}
    \label{tab:data_overview}
    \setlength{\tabcolsep}{4pt}
    \begin{tabularx}{\linewidth}{llcccY}
        \toprule
        \textbf{Dataset} & \textbf{Route} & \textbf{Seq.} & \textbf{Avg. length} & \textbf{Avg. speed} & \textbf{Characteristics}
        \\
        \midrule
        \multirow{2}{*}{Boreas~\cite{burnett2023boreas}} & \texttt{suburbs} & 43 & \SI{7.9}{\km} & \SI{26.8}{\km\per\hour} & One year of seasonal and weather variations
        \\
        & \texttt{alternate} & 1 & \SI{7.0}{\km} & \SI{13.0}{\km\per\hour} & Structured, stop-and-go traffic
        \\
        \midrule
        \multirow{9}{*}{Boreas RT~\cite{lisus2026boreasrt}}
        & \texttt{suburbs} & 10 & \SI{7.9}{\km} & \SI{26.8}{\km\per\hour} & Structured, mix of clear and snow-covered roads
        \\
        & \texttt{industrial} & 5 & \SI{5.4}{\km} & \SI{22.1}{\km\per\hour} & Structured, mostly snowstorm
        \\
        & \texttt{urban}$^*$ & 7 & \SI{8.6}{\km} & \SI{13.2}{\km\per\hour} & Structured, stop-and-go traffic
        \\
        \cmidrule(lr){2-6}
        & \texttt{forest}$^*$ & 4 & \SI{16.4}{\km} & \SI{52.0}{\km\per\hour} & Rural, mostly gravel roads
        \\
        & \texttt{farm} & 10 & \SI{10.8}{\km} & \SI{38.2}{\km\per\hour} & Rural, mostly dirt roads
        \\
        \cmidrule(lr){2-6}
        & \texttt{regional} & 6 & \SI{9.3}{\km} & \SI{39.7}{\km\per\hour} & Highway
        \\
        & \texttt{tunnel} & 10 & \SI{1.9}{\km} & \SI{33.5}{\km\per\hour} & Highway
        \\
        & \texttt{skyway} & 5 & \SI{11.1}{\km} & \SI{66.7}{\km\per\hour} & Highway
        \\
        & \texttt{freeway} & 3 & \SI{57.6}{\km} & \SI{61.8}{\km\per\hour} & Highway, long continuous driving
        \\
        \midrule
        \multirow{2}{*}{Self-collected}
        & \texttt{campus} & 5 & \SI{2.7}{\km} & \SI{23.0}{\km\per\hour} & Dry roads, nominal driving
        \\
        & \texttt{campus drift} & 5 & \SI{2.7}{\km} & \SI{22.3}{\km\per\hour} & Snowstorm, handbrake-induced slippage
        \\
        \bottomrule
        \multicolumn{6}{l}{\scriptsize $^{*}$ Not used for localization due to the lack of sequence-to-sequence consistency of the ground-truth.}
    \end{tabularx}
\end{table*}

\subsection{Dataset descriptions}

In this subsection, we provide details about the different datasets used in our odometry and localization analysis of \ac{og} performance. Table~\ref{tab:data_overview} provides an overview of the different routes and number of sequences and Figure~\ref{fig:data_samples} contains images collected with the vehicle's onboard camera to illustrate the diversity of the road conditions.

\subsubsection{Boreas}
The Boreas dataset~\cite{burnett2023boreas} contains 44 sequences recorded along the same route in a \SI{7.9}{\km} suburban environment, with the exception of one sequence that drives through downtown Toronto, Canada.
The data collection spans a full year, from November 2020 to November 2021, spanning a wide range of seasonal variations and adverse weather conditions such as heavy rain, falling snow, and snow-covered roads.
The vehicle is equipped with a Velodyne Alpha Prime lidar, a Navtech CIR304-H imaging radar, a FLIR Blackfly S camera, and an Applanix POS LV RTK-GNSS-INS system with a Dynapar HS35R wheel encoder, used to generate centimetre-accurate post-processed ground-truth.
The only inertial sensor aboard the vehicle is the Applanix \ac{imu}.
Accordingly, both \ac{og} odometry and the inertial-aided baselines leverage an \ac{imu} that is also used in the ground-truth generation, which can positively bias the evaluation.
The wheel encoder is an incremental optical encoder (1024 pulses per revolution) mounted on the rear-left wheel of the vehicle.
Similarly to the \ac{imu}, the encoder is used in the post-processing of the ground-truth, which makes \ac{og} estimates slightly correlated with the ground-truth.

Boreas comes with public leaderboards for odometry and localization.
The ground-truth of 13 of the sequences (more than \SI{100}{\km}) is withheld and used as the test set.
These test sequences span the whole year of data collection and cover sunny, overcast, rainy, snowy, and night-time conditions, including two sequences with heavy snow coverage on the road.
The odometry leaderboard evaluates trajectories with the KITTI odometry metric (described below).

\subsubsection{Boreas RT}
\label{sec:setup_boreasrt}
The Boreas RT dataset~\cite{lisus2026boreasrt} uses the same vehicle as Boreas with an updated sensor suite.
Notably, it includes a stand-alone Silicon Sensing DMU41 \ac{imu} (\SI{200}{\hertz}) that is not part of the ground-truth system, thus preventing the data contamination mentioned above for the inertial data.
The platform also carries an Aeva Aeries II \ac{fmcw} lidar with an embedded InvenSense IAM-20680HP \ac{imu} (\SI{100}{\hertz}).

Boreas RT consists of 60 sequences (\SI{643}{\km}) collected over nine routes between December 2024 and August 2025.
The routes are grouped into three categories.
The \emph{structured} routes are \texttt{suburbs}, which follows the Boreas route, \texttt{industrial}, and \texttt{urban}, driven in downtown Toronto among many pedestrians at low speed.
Several \texttt{suburbs} and \texttt{industrial} sequences were collected with large snowbanks on the side of the road or during snowstorms.
The \emph{rural} routes are \texttt{forest} and \texttt{farm}.
They mostly consist of gravel and dirt roads, with dense foliage along the \texttt{forest} route and very few geometric features and large dust clouds along the \texttt{farm} route.
The \emph{highway} routes are \texttt{regional}, \texttt{tunnel}, \texttt{skyway}, and \texttt{freeway}.
They are driven at higher speeds and present challenging conditions for lidar-based state estimation.
The \texttt{tunnel} sequences go through a kilometre-long tunnel with very few geometric features, the \texttt{skyway} goes over a bridge where most of the non-ground lidar points belong to other vehicles, and the \texttt{freeway} sequences correspond to around one hour of continuous driving each.
The \texttt{regional}, \texttt{tunnel}, and \texttt{freeway} sequences are one-way trips driven in both directions.

Boreas RT also provides a live public leaderboard for odometry and localization using 10 sequences representative of the challenging conditions encountered in the dataset.
It uses the same benchmarking protocol as in the original Boreas dataset~\cite{burnett2023boreas}.
For odometry, all the sequences are evaluated with the KITTI metric.
For localization, the first sequence of each route (or of each driving direction for the one-way routes) is used to build the map, and all the subsequent sequences driven in the same direction are localized within it.
We follow this protocol for all our localization experiments.
As detailed in~\cite{lisus2026boreasrt}, the ground-truth of the \texttt{urban} and \texttt{forest} routes is not consistent enough between sequences (differences of up to \SI{0.8}{\m} and \SI{0.4}{\m}, respectively) for centimetre-level localization evaluation, and the ground-truth accuracy degrades to about \SI{0.15}{\m} inside the tunnel.
Accordingly, the \texttt{urban} and \texttt{forest} routes are only used for the odometry analysis.

\subsubsection{Campus/campus drift}
\begin{figure*}
    \includegraphics[width=0.99\linewidth]{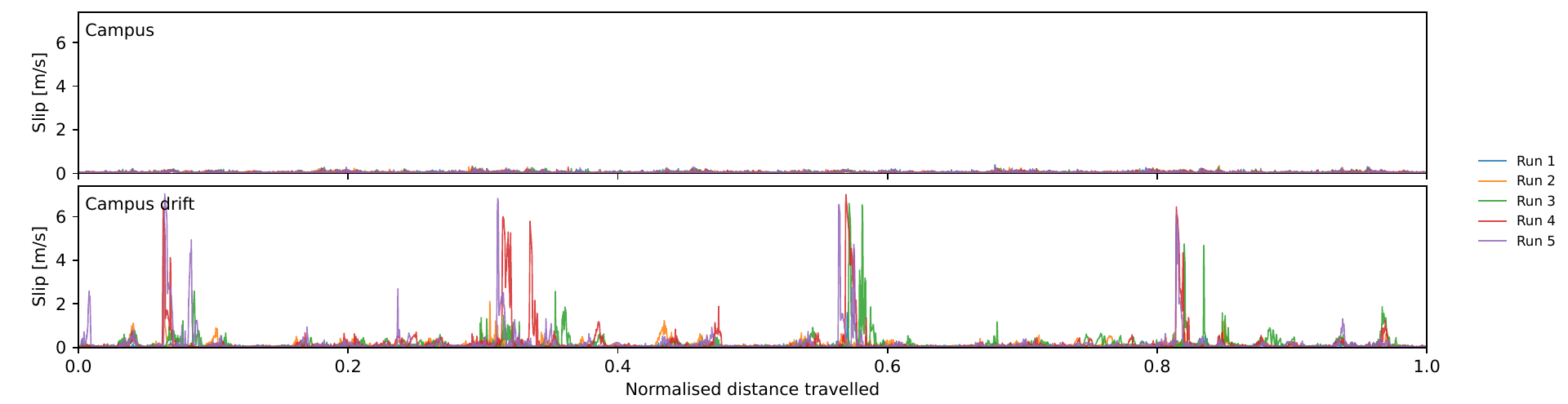}
    \caption{Norm of slip velocities over the 10 self-collected sequences.}
    \label{fig:campus_slip_trajectories}
\end{figure*}

The \texttt{campus} and \texttt{campus drift} data were collected in winter months on a university campus by driving twice around a loop between two parking lots (\SI{2.7}{\km} and around \SI{7}{\min} per sequence).
The five \texttt{campus} sequences were collected with normal driving on dry roads.
The five \texttt{campus drift} sequences were collected on the same route during a snowstorm.
By pulling the handbrake while turning on snow-covered surfaces and trying to maintain slippage as long as possible, the difference between the ground-truth and wheel-measured velocities reaches up to \SI{7}{\m\per\s}, as illustrated in Figure~\ref{fig:campus_slip_trajectories}.
The amount of induced slippage increases from one sequence to the next, with \ac{rms} lateral and longitudinal slip velocities of up to \SI{0.43}{\m\per\s} and \SI{0.67}{\m\per\s}, respectively (vs. \SI{0.05}{\m\per\s} and \SI{0.04}{\m\per\s} for the \texttt{campus} sequences).
Figure~\ref{fig:teaser}(a) shows the vehicle during one of these manoeuvres.
As opposed to the Boreas and Boreas RT datasets, the ground-truth trajectories of the self-collected sequences are generated without the wheel encoder, thus removing any correlation between \ac{og} odometry and the ground-truth.
Note that the car is \ac{awd}; thus, the encoder wheel receives engine torque and is more prone to longitudinal slip than the non-driven wheels of a front-wheel-drive car.

%% Swap figures for final version
%\begin{figure*}
%    \includegraphics[width=0.99\linewidth]{figures/utias_slip_trajectories.pdf}
%    \caption{Norm of slip velocities overlaid over the 10 self-collected sequences.}
%    \label{fig:campus_slip_trajectories}
%\end{figure*}

\subsection{Calibration and baselines}

\Ac{og} calibration~\eqref{eq:calibration} is performed once per dataset using a single calibration sequence, and the same parameters are used for all the other sequences, regardless of the route type or the date of collection.
Unless specified otherwise, the calibration for the Boreas and Boreas RT datasets uses the first sequence of the \texttt{suburbs} routes.
For the self-collected dataset, the calibration uses the first sequence of the \texttt{campus} route.

For the odometry analysis, we compare \ac{og} odometry with \ac{sota} lidar(-inertial) odometry frameworks: \ac{ltr} with gyroscope~\cite{burnett2022arewe}, 2Fast-2Lamaa~\cite{legentil20262fast}, Fast-LIO2~\cite{xu2022fastlio2}, DLIO~\cite{chen2023dlio}, and KISS-ICP~\cite{vizzo2023kiss}.
All the inertial-aided baselines use the DMU41 \ac{imu} on Boreas RT and are run on a laptop equipped with an Intel i7-1370p CPU and \SI{32}{\giga\byte} of RAM, except as stated otherwise.
For  \ac{ltr} and 2Fast-2Lamaa, we use the Boreas parameter sets provided in their respective repositories.
For Fast-LIO2, we have used a version that does not store the global map but only keeps a local map around the current vehicle pose for computational efficiency.
The parameters of DLIO and KISS-ICP are tuned to obtain the best performance while ensuring real-time operation.\footnote{KISS-ICP required the most parameter tuning. We found the method to be quite sensitive to the parameters, with a fine line between success and complete failure of independent sequences. We also tried using a desktop computer equipped with a high-end AMD Ryzen 7 9800X3D CPU and \SI{64}{\giga\byte} of RAM and observed a similar behaviour.}

For the localization analysis, both 2Fast-2Lamaa and \ac{ltr} (Section~\ref{sec:localization}) are run with their original lidar(-inertial) odometry and with the newly implemented \ac{og} odometry.
The \ac{ltr} also enables the use of ground-truth poses for mapping purposes.
It is used in some experiments to isolate the mapping performance from the localization performance, ensuring that the evaluation of localization is not influenced by mapping errors.
For all experiments, we replay the data in real time.

\subsection{Metrics}

\subsubsection{Odometry}
\label{sec:metrics_odom}
Following the Boreas and Boreas RT benchmarks~\cite{burnett2023boreas,lisus2026boreasrt}, we report the KITTI odometry metric~\cite{geiger2012kitti}.
Succinctly, this metric considers all the subsequences of length \SI{100}{\m}, \SI{200}{\m}, $\dots$, \SI{800}{\m} of the estimated trajectory.
Each subsequence is aligned with the ground-truth based on its first pose, and the translation and rotation errors are computed at the end of the subsequence.
The average translation error is reported as a percentage of the subsequence length [\si{\percent}], and the average rotation error as the drift accumulated over \SI{100}{\m} [\si{\degree}/\SI{100}{\m}].
A sequence is considered failed if its translation error is larger than \SI{5}{\percent}.
The results are averaged over the successful sequences of each route type.

\subsubsection{Localization}
\label{sec:metrics_loc}
For each route type, the first sequence (in each driving direction for the one-way routes) is used to build the map, and all the subsequent sequences are localized within this map, as proposed in~\cite{burnett2023boreas}.
The metric is the \ac{rmse} between the estimated scan-to-(sub)map transformation and the corresponding ground-truth transformation, computed separately for each component.
Concretely, the error transformation $(\trans{\map}{i})\inv\transest{\map}{i}$, where $\transest{\map}{i}$ and $\trans{\map}{i}$ are the estimated and ground-truth poses of the vehicle at time $\time{i}$ with respect to the current submap (or vertex), is decomposed into its longitudinal, lateral, and vertical translation components [\si{\m}] in the vehicle frame and its roll, pitch, and yaw angles [\si{\degree}].
The lateral error is the most critical for autonomous driving, as it determines the position of the vehicle within its lane.
A localization run is considered successful if both its longitudinal and lateral \acp{rmse} are below \SI{3}{\m} as defined on the Boreas RT benchmark~\cite{lisus2026boreasrt}.
We report the number of successful runs per route type, and the errors are averaged over the successful runs.
Note that the localization estimates are evaluated at the frequency of the lidar scans for both pipelines regardless of the odometry source.

\subsubsection{Slippage}
To characterize the amount of slippage in a sequence, we define the slip velocity as the difference between the velocity measured by the wheel encoder and the ground-truth velocity projected in the encoder frame.
The forward component corresponds to the longitudinal slip, and the component perpendicular to the wheel's rolling direction in the horizontal plane corresponds to the lateral slip (side slip).
We report the \ac{rms} of both components over each sequence.
Note that the ground-truth velocity contains some noise and that the roll motion of the car's body is not accounted for; thus, the reported slip velocity is not exactly zero even in nominal driving conditions.

%% file: sections/odometry_analysis.tex
This section analyzes the odometry performance of \ac{og} odometry.
We first compare it to \ac{sota} lidar(-inertial) methods on the public Boreas and Boreas RT benchmarks (nominal driving), before studying its sensitivity to the calibration data and to the gyroscope (yaw-only integration and low-cost sensors).
Finally, we use the \texttt{campus drift} sequences to analyze the impact of strong wheel slip and the benefit of the accelerometer in \ac{oga} odometry.

\subsection{Boreas}

\input{tables/odometry_analysis/boreas_odometry}

Table~\ref{tab:boreas_odometry} reports the results obtained on the SE(3) odometry leaderboard of the Boreas dataset, with the gyroscope bias updates.
\ac{og} odometry ranks first in terms of translation error (\SI{0.26}{\percent}), slightly ahead of 2Fast-2Lamaa (\SI{0.27}{\percent}), and ahead of the two continuous-time lidar frameworks \ac{ltr}~\cite{burnett2022arewe} and STEAM-ICP~\cite{burnett2024continuous}.
It is also the method with the lowest rotation error, with less than half the drift of the lidar-based methods (\SI{0.05}{\degree}/\SI{100}{\m}).
The results obtained on the sequences with public ground-truth (\SI{0.26}{\percent} and \SI{0.05}{\degree}/\SI{100}{\m}) are virtually identical to the leaderboard ones, which shows that the calibration does not overfit the data.
On these sequences, \ac{oga} odometry reaches similar errors to \ac{og} odometry (\SI{0.27}{\percent} and \SI{0.05}{\degree}/\SI{100}{\m}): in nominal driving the accelerometer does not bring further gains.

As shown in Table~\ref{tab:boreas_detailed}, the accuracy of \ac{og} odometry is not affected by the lighting conditions (e.g., \SI{0.26}{\percent} and \SI{0.21}{\percent} at night), as expected for a purely proprioceptive method.
There is a slight correlation between the error and the presence of snow: the sequences with falling snow or high snow coverage on the road display some of the largest errors (\SI{0.31}{\percent} to \SI{0.39}{\percent}), which can be explained by the higher likelihood of wheel slip.
However, this difference is not significant when compared to other `high-error' sequences collected without snow, such as the one in September under a partly cloudy sky (\SI{0.30}{\percent}) or the one at dusk in June (\SI{0.29}{\percent}).
In other words, the snow-covered roads encountered during normal driving do not significantly degrade \ac{og} odometry.
Two caveats need to be kept in mind with the Boreas results.
First, the only \ac{imu} aboard the vehicle is the one of the ground-truth system.
Second, the wheel encoder is also used in the ground-truth generation.
Both can bias the evaluation of \ac{og} odometry (and of the inertial-aided baselines) in a positive manner.
The following experiments on Boreas RT address the first issue by using a stand-alone \ac{imu}.

\subsection{Boreas RT}

\input{tables/odometry_analysis/boreas_rt_odometry}

\subsubsection{Nominal conditions}

\begin{figure*}
    \centering
    \includegraphics[width=0.89\linewidth]{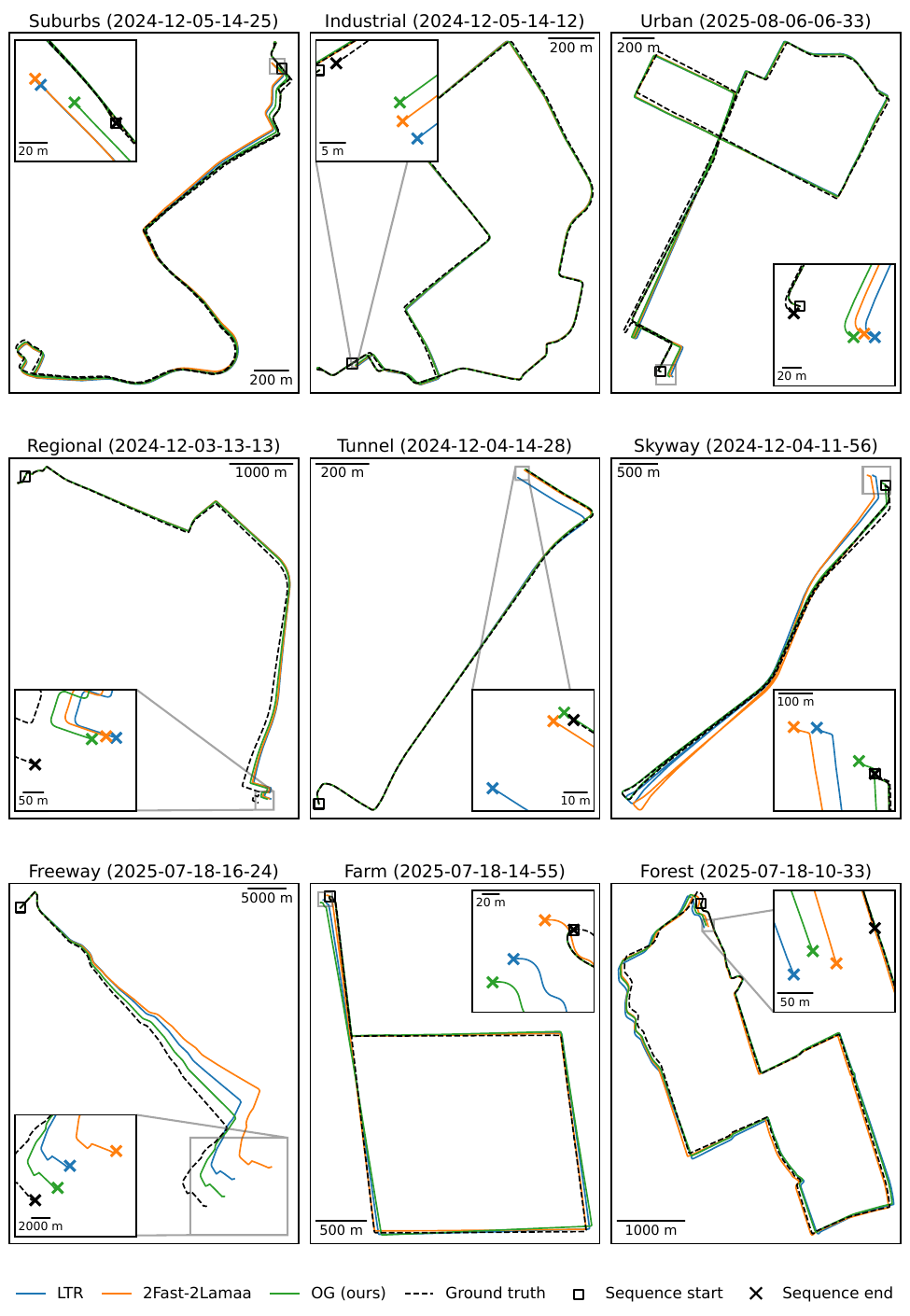}
    \caption{Trajectories estimated by \ac{og} odometry on Boreas RT sequences.}
    \label{fig:boreasrt_odom_trajectories}
\end{figure*}

Table~\ref{tab:odomse3} reports the per-route average SE(3) odometry errors and computational load on the 60 sequences of Boreas RT, and Figure~\ref{fig:boreasrt_odom_trajectories} shows trajectory samples for each route type.
Over the whole dataset, \ac{og} odometry with the gyroscope bias updates displays an average error of \SI{0.39}{\percent} and \SI{0.07}{\degree}/\SI{100}{\m}, and the corresponding computational load is negligible compared to any other lidar baseline.
Accuracy-wise, it is only outperformed by 2Fast-2Lamaa (\SI{0.30}{\percent}), and it is more accurate than LTR with gyroscope (\SI{0.65}{\percent}), Fast-LIO2 (\SI{0.73}{\percent}), DLIO (\SI{1.11}{\percent}), and KISS-ICP (\SI{1.72}{\percent}).
Additionally, \ac{og} odometry is one of only four methods that never fail on any of the 60 sequences.
In comparison, KISS-ICP fails on 19 sequences (all the \texttt{tunnel} ones and nine of the \texttt{farm} ones), Fast-LIO2 on two \texttt{freeway} sequences, and DLIO on all the \texttt{freeway} sequences and one \texttt{tunnel} sequence.

The comparison per route type is informative.
In the structured environments (\texttt{suburbs} and \texttt{industrial}), where the lidar data is rich in geometric features, the best lidar-inertial methods are more accurate than \ac{og} odometry.
The difference is the largest on the \texttt{industrial} route, which is driven at a low average speed (\SI{22.1}{\km\per\hour}) during a snow storm, without regular full stops that would trigger frequent gyroscope bias updates.
We believe that this is partly due to the nature of the KITTI metric, which evaluates the drift over fixed distances: at low speed, each \SI{100}{\m}-to-\SI{800}{\m} subsequence corresponds to a longer integration time, thus accumulating more gyroscope noise and residual bias in the estimate for the same travelled distance. The \texttt{urban} route, driven at the lowest average speed (\SI{13.2}{\km\per\hour}), is an exception: its frequent stops also trigger frequent gyroscope bias updates, and \ac{og} odometry is the most accurate method on this route (\SI{0.35}{\percent} and \SI{0.09}{\degree}/\SI{100}{\m}, versus \SI{0.53}{\percent} and \SI{0.23}{\degree}/\SI{100}{\m} without the bias updates).
However, as soon as the environment becomes challenging for lidar-based methods, the gap closes or reverses.
On the \texttt{forest} route, with dense and unstructured vegetation, \ac{og} odometry is slightly more accurate than 2Fast-2Lamaa in translation (\SI{0.46}{\percent} vs. \SI{0.47}{\percent}) and displays the lowest rotation error.
On the geometrically degenerate \texttt{tunnel} and \texttt{skyway} routes, and on the long \texttt{freeway} sequences, \ac{og} odometry provides consistent results (between \SI{0.33}{\percent} and \SI{0.63}{\percent}), while several lidar-based methods display large errors or fail.
Overall, \ac{og} odometry provides the lowest rotation error on seven of the nine route types among the methods other than \ac{oga} odometry.
This highlights one of the key properties of wheel-gyroscope odometry: its accuracy does not depend on the environment's geometry or on the presence of dynamic objects.
Its computational cost is also negligible: each integration step~\eqref{eq:og_integration} takes around \SI{4}{\micro\s} with a naive Python implementation, and the pose estimate is available at the frequency of the proprioceptive sensors (\SI{200}{\hertz}).
Thus, \ac{og} odometry adds virtually no computational load and no latency to the navigation stack, whereas lidar-based methods require tens to hundreds of milliseconds per scan and non-negligible CPU resources.

The last column of Table~\ref{tab:odomse3} reports the results of \ac{oga} odometry with the same calibration.
On average, it reaches the same errors as \ac{og} odometry (\SI{0.39}{\percent} and \SI{0.07}{\degree}/\SI{100}{\m}): in these nominal conditions, the wheel does not slip significantly and both methods benefit from the gyroscope bias updates, so the accelerometer does not bring a further gain on average.
\ac{oga} odometry succeeds on all 60 sequences, which required the per-axis wheel factors and the along-track loss scale.
With a single three-dimensional wheel factor and a unit Cauchy scale, it diverged on two \texttt{farm} sequences: on bumpy dirt roads, small disagreements between the encoder and the accelerometer, as well as vertical wheel velocities of around \SI{0.5}{\m\per\s}, rejected the encoder, after which nothing pulled the velocity estimate back.
With the final configuration, these two sequences reach \SI{0.48}{\percent} and \SI{0.38}{\percent}.
The computational load of \ac{oga} odometry (\SI{0.11}{\percent}, \SI{1.7}{\ms} per scan) is higher than that of \ac{og} odometry but remains one to two orders of magnitude below that of the lidar-based methods.

\begin{figure}
    \centering
    \includegraphics[width=0.99\columnwidth]{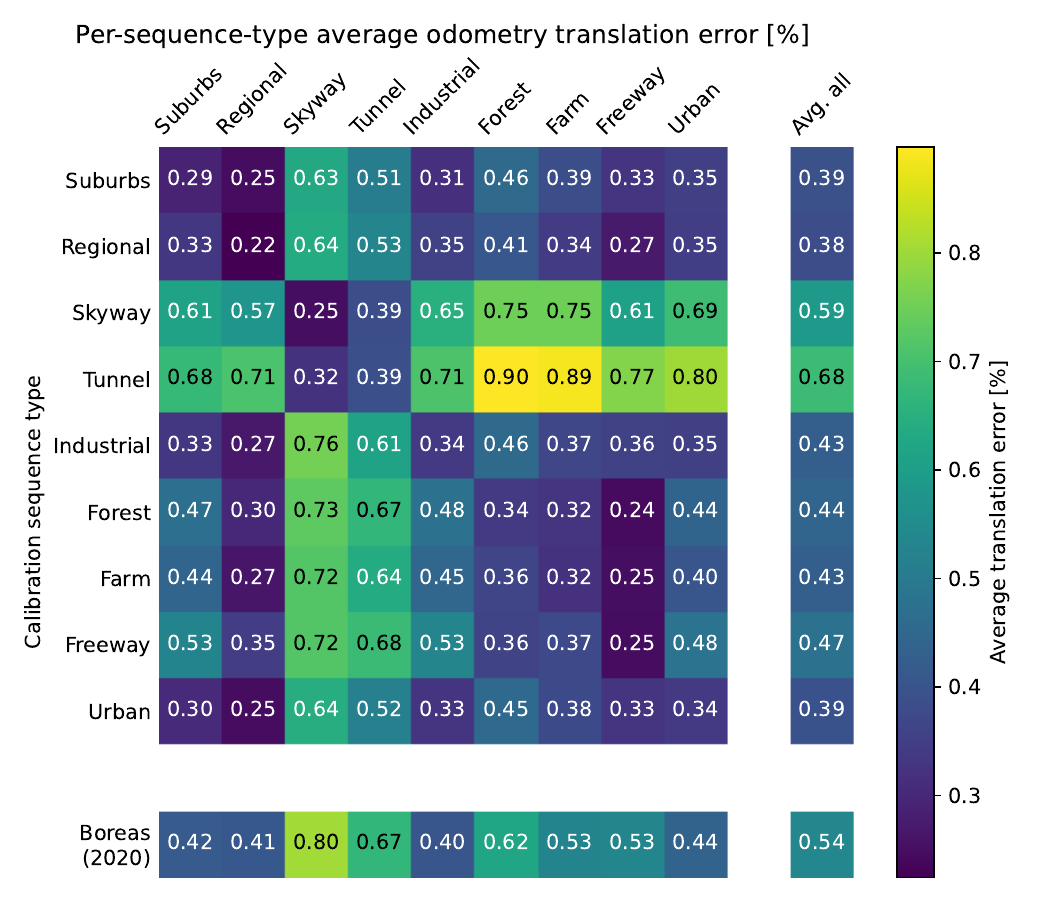}
    \caption{Average SE(3) odometry translation error [\%] of \ac{og} odometry with the gyroscope bias updates per route type (columns) when calibrating with the first sequence of different route types (rows). The bottom row uses a calibration sequence from the Boreas dataset, collected four years earlier.}
    \label{fig:boreas_rt_calibration_table}
\end{figure}

\subsubsection{Sensitivity to Calibration}
The results in Table~\ref{tab:odomse3} are obtained with a single calibration performed on the first \texttt{suburbs} sequence.
To analyze the sensitivity of \ac{og} odometry to the calibration data, Figure~\ref{fig:boreas_rt_calibration_table} reports the average translation error per route type when the calibration is performed with the first sequence of each route type.
For most calibration routes, the average error over the whole dataset stays between \SI{0.38}{\percent} and \SI{0.47}{\percent}.
In other words, the calibration of \ac{og} odometry is not tied to a specific environment: calibrating in the suburbs, on gravel roads, or on the freeway leads to similar performance on all the other routes.
Even more interestingly, using a calibration sequence from the original Boreas dataset, collected in 2020 (around four years before Boreas RT), results in an average error of \SI{0.54}{\percent}.
While this is a noticeable degradation, it remains more accurate than LTR, Fast-LIO2, DLIO, and KISS-ICP.
This is a strong argument for the practicality of wheel-based odometry at scale: the calibration does not need to be performed regularly.

\begin{figure}
    \centering
    \includegraphics[width=0.99\columnwidth]{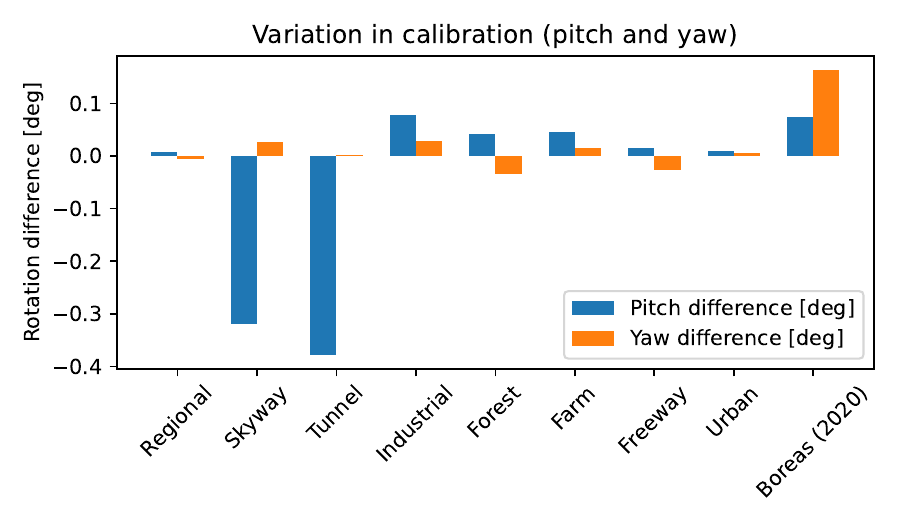}
    \caption{Difference in the calibrated encoder-gyroscope rotation (pitch and yaw) with respect to the calibration obtained with the first \texttt{suburbs} sequence, for the different calibration route types.}
    \label{fig:boreas_rt_pitch_difference}
\end{figure}

Two calibration route types stand out in Figure~\ref{fig:boreas_rt_calibration_table}: \texttt{skyway} and \texttt{tunnel}.
When calibrated with either of them, \ac{og} odometry performs very well on these two routes (down to \SI{0.25}{\percent} on \texttt{skyway}), but significantly worse on all the others (average errors of \SI{0.59}{\percent} and \SI{0.68}{\percent}).
Conversely, the \texttt{skyway} and \texttt{tunnel} routes are the ones with the largest errors when the calibration is performed on any other route.
Figure~\ref{fig:boreas_rt_pitch_difference} explains this behaviour: the pitch of the encoder-gyroscope rotation estimated with the \texttt{skyway} and \texttt{tunnel} sequences differs by around \SI{-0.35}{\degree} from the other calibrations, while all the other routes agree within less than \SI{0.1}{\degree}.
This difference is likely due to the payload of the vehicle.
As reported in~\cite{legentil20263dro}, most sequences were collected with one or two people in the front seats, while four people were in the car for the \texttt{skyway} and part of the \texttt{tunnel} sequences.
The additional weight changes the average pitch of the vehicle's body through the suspension, thus changing the rotation between the wheel (rigidly attached to the road through the axle) and the gyroscope (rigidly attached to the body).
While small, a pitch error of \SI{0.35}{\degree} projects around \SI{0.6}{\percent} of the forward displacement onto the vertical axis ($\sin(\SI{0.35}{\degree}) \approx 0.006$), which is in the same order of magnitude as the observed increase in translation error.
This result shows that the rigid encoder-gyroscope assumption is only approximately verified in practice, and that the payload of the vehicle is a first-order factor for SE(3) wheel-based odometry.
Note that the yaw component of the calibration is much more stable, and that the payload does not affect planar (SE(2)) odometry to the same extent.
A potential mitigation is the online calibration of the encoder-gyroscope extrinsics using sparse GNSS measurements, which are available on any modern vehicle, as recently proposed for \ac{imu}-odometer systems~\cite{song2026online}.
Such an approach would continuously adapt the calibration to the current payload of the vehicle without requiring a high-accuracy GNSS/INS solution.

\subsubsection{Gyroscope ablation}

\input{tables/odometry_analysis/boreas_rt_gyroscope}

\ac{og} odometry relies entirely on the gyroscope for the orientation of the vehicle.
We analyze this dependency with two ablations: the use of the yaw rate only (planar integration), and the use of low-cost gyroscopes.

\paragraph{Yaw-only integration}
The first ablation quantifies the contribution of the pitch and roll angular velocities to the SE(3) estimate.
To do so, we run \ac{og} odometry with the yaw angular velocities only, which corresponds to planar integration, and evaluate the resulting trajectories in SE(3) as for all the other methods.
As shown in the ``yaw-only'' column of Table~\ref{tab:boreas_rt_gyroscope}, ignoring the pitch and roll angular velocities increases the average error from \SI{0.39}{\percent} to \SI{1.47}{\percent} and from \SI{0.07}{\degree}/\SI{100}{\m} to \SI{0.65}{\degree}/\SI{100}{\m}, with the largest errors on the \texttt{forest} (\SI{3.06}{\percent}) and \texttt{tunnel} (\SI{2.27}{\percent}) routes.
Even on routes commonly considered `flat', such as \texttt{suburbs}, the error is about four times larger than with the full three-axis integration.
Two factors explain this degradation.
First, the elevation changes along the Boreas RT routes, while limited, are not negligible over the \SI{100}{\m}-to-\SI{800}{\m} subsequences of the KITTI metric.
Second, planar integration ignores the attitude of the vehicle: the roll and pitch of the vehicle's body with respect to the gravity-aligned frame (road slope and banking, suspension motion, and the mounting of the sensors) are not tracked, and the forward displacement measured by the encoder is thus not projected in the correct direction.
In other words, SE(3) integration is required for \ac{og} odometry to be used in a 3D localization stack.

\paragraph{Low-cost gyroscopes}
The DMU41 used in the previous experiments, while being a \ac{mems} \ac{imu}, is a high-quality sensor.
To analyze the impact of the gyroscope quality on \ac{og} odometry, we simulate low-cost gyroscopes using real data.
We recorded overnight static sequences with two consumer-grade \ac{mems} gyroscopes.
The first one is the Bosch BMI055 \ac{imu} of an Intel RealSense camera, recorded indoors on a desk.
The second one is the \ac{imu} embedded in an Ouster lidar (unknown model), recorded in a garage with temperature changes throughout the night, thus exposing the gyroscope to temperature-induced bias variations.
As the sensors are static, these recordings contain only the bias (and its temporal variations) and the noise of the gyroscopes.
We add these readings to the DMU41 measurements of the Boreas RT sequences, thus obtaining realistic gyroscope data with the error characteristics of low-cost sensors.
The biases are initialized with \SI{5}{\s} of static data, and the update strategy presented in Section~\ref{sec:odometry} is used without any modification.

The last two columns of Table~\ref{tab:boreas_rt_gyroscope} report the corresponding results.
Surprisingly, the low-cost gyroscopes only slightly degrade \ac{og} odometry.
With the RealSense gyroscope, the average error (\SI{0.44}{\percent} and \SI{0.10}{\degree}/\SI{100}{\m}) is close to the one obtained with the DMU41 (\SI{0.39}{\percent} and \SI{0.07}{\degree}/\SI{100}{\m}).
The Ouster gyroscope, exposed to temperature changes, leads to a slightly larger error (\SI{0.58}{\percent} and \SI{0.17}{\degree}/\SI{100}{\m}).
None of the sequences fail, and the per-route errors stay below \SI{0.7}{\percent} for both gyroscopes.

\begin{figure*}
    \centering
    \includegraphics[width=0.99\linewidth]{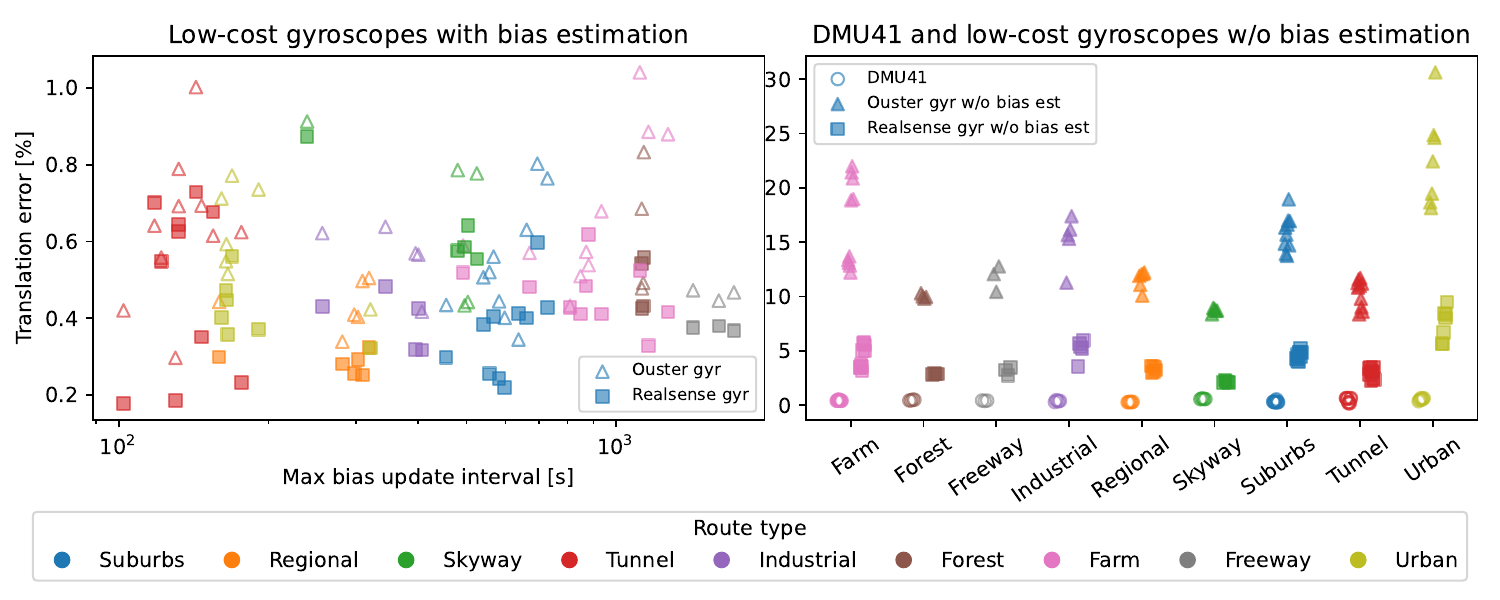}
    \caption{Impact of the gyroscope quality on \ac{og} odometry. Left: translation error of each sequence with simulated low-cost gyroscopes as a function of the maximum time interval between two bias estimation updates (static periods). Right: comparison between the DMU41 and the Ouster and RealSense gyroscopes, without bias estimation.}
    \label{fig:boreas_rt_gyroscope_ablation}
\end{figure*}

Figure~\ref{fig:boreas_rt_gyroscope_ablation} provides more insight into the role of the bias estimation.
The left plot shows the translation error of each sequence as a function of the maximum time interval between two bias estimation updates, i.e., the longest period without the vehicle stopping.
The intervals range from less than two minutes to more than twenty minutes, yet there is no apparent correlation between the error and the time between stops: all the sequences display errors between \SI{0.2}{\percent} and \SI{1.1}{\percent}.
This shows that, even for cheap \ac{mems} gyroscopes, the bias stability is good enough over the time scales encountered in normal driving, and that the simple zero-velocity bias update performed whenever the vehicle stops is sufficient.
That being said, the bias estimation itself is critical.
As shown in the right plot, using the Ouster gyroscope without any bias estimation leads to translation errors between \SI{8}{\percent} and \SI{30}{\percent}, and the RealSense one to errors between \SI{2}{\percent} and \SI{10}{\percent}, versus less than \SI{1}{\percent} for the DMU41 without bias estimation.

To put these numbers in perspective, \ac{og} odometry with a consumer-grade gyroscope remains more accurate than LTR, Fast-LIO2, DLIO, and KISS-ICP on average (Table~\ref{tab:odomse3}), for virtually no computational cost and with a sensor suite that costs a tiny fraction of a 3D lidar.
The impact of the worst-case configuration (Ouster gyroscope without bias estimation) on the localization accuracy is analyzed in Section~\ref{sec:loc_analysis}.

\subsection{Campus/campus drift}

\input{tables/odometry_analysis/campus_odometry}

Table~\ref{tab:campus_detailed} reports the odometry results on the self-collected \texttt{campus} and \texttt{campus drift} sequences, together with the \ac{rms} lateral (side) and longitudinal (forward) slip velocities.
In nominal driving conditions (\texttt{campus}), the slip velocities are small (\SI{0.05}{\m\per\s} and \SI{0.04}{\m\per\s}), and \ac{og} odometry displays an average error of \SI{0.27}{\percent}.
The lidar-inertial methods perform better on these sequences (\SI{0.14}{\percent}), as the campus environment provides abundant geometric features (buildings, parking lots).
The rotation error of \ac{og} odometry (\SI{0.14}{\degree}/\SI{100}{\m}) is also higher than on the Boreas RT dataset despite similar \ac{imu} quality.
This is likely due to the higher body roll of the vehicle: the \texttt{campus} loop contains many more sharp turns than the other routes, and the roll of the body with respect to the wheel, fixed in our calibration, is not accounted for by the rigid encoder-gyroscope model.

\begin{figure}
    \centering
    \includegraphics[width=0.99\columnwidth]{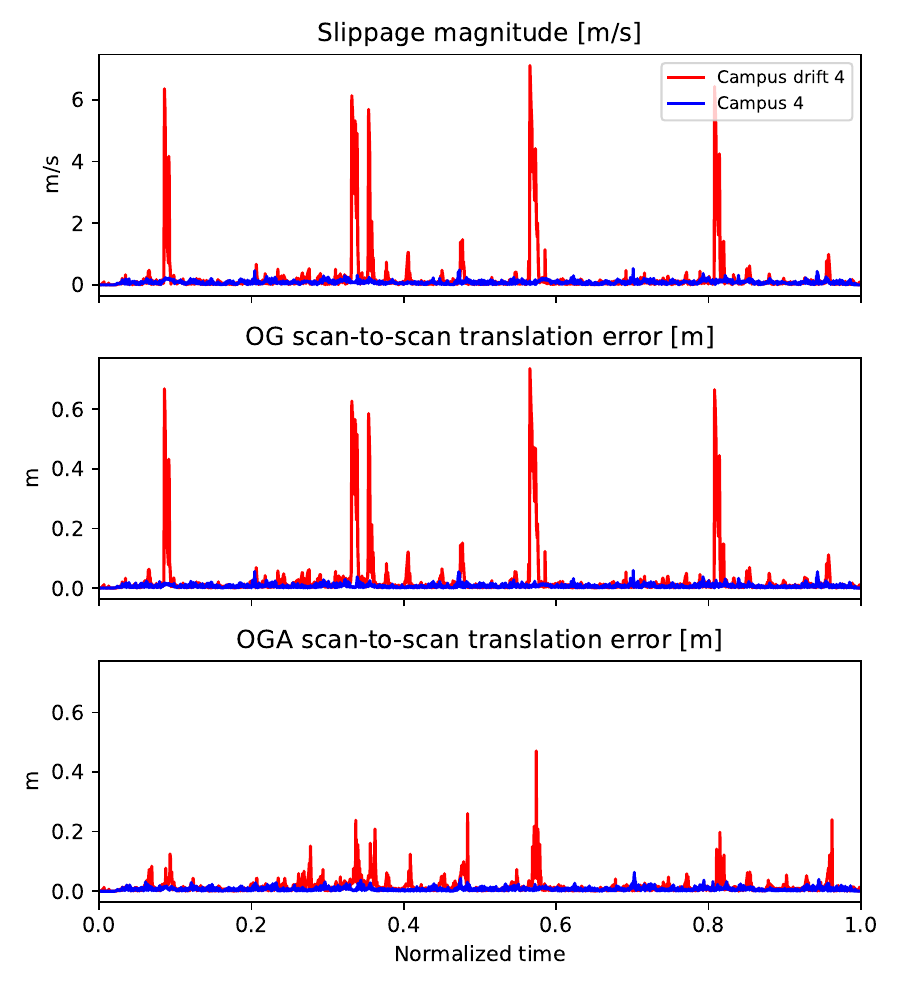}
    \caption{Norm of slip velocities (top) and \ac{og} odometry error (middle) and \ac{oga} odometry error (bottom) through time for the \texttt{campus\_04} and \texttt{campus\_drift\_04} sequences.}
    \label{fig:campus_slip_timeseries}
\end{figure}

On the \texttt{campus drift} sequences, the performance of the lidar-inertial methods is unaffected by the driver-induced slippage (\SI{0.14}{\percent} and \SI{0.13}{\percent} on average), which is expected as exteroceptive methods are agnostic to the wheel-ground contact.
In contrast, the error of \ac{og} odometry grows with the amount of slippage.
Sorting the sequences by \ac{rms} forward slip, the translation error increases monotonically from \SI{0.27}{\percent} (\SI{0.06}{\m\per\s}) to \SI{0.62}{\percent} (\SI{0.21}{\m\per\s}), \SI{1.09}{\percent} (\SI{0.43}{\m\per\s}), \SI{1.58}{\percent} (\SI{0.53}{\m\per\s}), and \SI{2.36}{\percent} (\SI{0.67}{\m\per\s}).
The first \texttt{campus drift} sequence, with slip levels close to the nominal ones despite the snow-covered roads, displays an error similar to the \texttt{campus} sequences.
This confirms the observation from~\cite{legentil2025dowe} that a significant amount of slippage is required to substantially degrade \ac{og} odometry.
Note that the rotation error increases less than the translation error (from \SI{0.14}{\degree}/\SI{100}{\m} to \SI{0.22}{\degree}/\SI{100}{\m} on average), as the orientation is obtained from the gyroscope, which is not affected by slip.
The translation error comes from the violation of the no-slip assumption: during the drifting manoeuvres, the wheel does not measure the actual displacement of the vehicle, neither in the longitudinal direction (wheel spinning or locked) nor in the lateral one (side slip).
Figure~\ref{fig:campus_slip_timeseries} illustrates this phenomenon on the \texttt{campus\_drift\_04} sequence: each drifting manoeuvre corresponds to a sudden increase in \ac{og} odometry error (displaying the absolute translation error from one lidar scan to the next).

The last column of Table~\ref{tab:campus_detailed} reports the results of \ac{oga} odometry.
On the \texttt{campus drift} sequences, the accelerometer makes the odometry largely insensitive to slip: the average error drops from \added{\SI{1.18}{\percent}} to \SI{0.41}{\percent}.
The error grows much less with the amount of slip and stays between \SI{0.26}{\percent} and \SI{0.53}{\percent} on all five sequences, including \texttt{campus\_drift\_04} (\SI{0.44}{\percent} vs. \SI{2.36}{\percent} with \ac{og} odometry).
As shown in the bottom plot of Figure~\ref{fig:campus_slip_timeseries}, the scan-to-scan error peaks of the drifting manoeuvres are greatly attenuated and only long-lasting slip events result in noticeable errors.
The peaks do not vanish completely, as the Cauchy losses reduce the weight of the encoder progressively.
In nominal conditions (\texttt{campus}), \ac{oga} odometry is slightly less accurate than \ac{og} odometry (\SI{0.29}{\percent} vs. \SI{0.27}{\percent}), mostly due to \texttt{campus\_01} (\SI{0.35}{\percent}).
In other words, the accelerometer provides robustness to slip at the cost of a small degradation without slip.

While a translation error of more than \SI{2}{\percent} might seem large, it is important to keep in mind that these sequences correspond to extreme and deliberate driving behaviours, far from what a normal autonomous vehicle would experience.
Moreover, odometry is only one component of an autonomous navigation stack.
The next section analyzes whether such errors actually matter when \ac{og} odometry is used within a map-based localization pipeline.

%% file: tables/odometry_analysis/boreas_odometry.tex
\begin{table}
    \centering
    \caption{Odometry results on the Boreas dataset~\cite{burnett2023boreas}. \ac{oga} odometry is only evaluated on the sequences with public ground-truth.}
    \label{tab:boreas_odometry}
    \setlength{\tabcolsep}{3pt}
    \scriptsize
    \begin{tabularx}{\linewidth}{l l Y Y}
        \toprule
        \textbf{Method} & \textbf{Sensors} & \textbf{Trans. err.} [\%] & \textbf{Rot. err.} [$^\circ$/100m]\\
        \midrule
        \multicolumn{4}{c}{Leaderboard (13 test sequences)}
        \\
        \midrule
        \textbf{OG} (ours) & Gyr, wheel & \textbf{0.26} & \textbf{0.05} \\
        \textbf{2Fast-2Lamaa}~\cite{legentil20262fast} & IMU, lidar & 0.27 & 0.10 \\
        \textbf{STEAM-ICP}~\cite{burnett2024continuous} & IMU, lidar & 0.45 & 0.15 \\
        \textbf{LTR}~\cite{burnett2022arewe} & lidar & 0.54 & 0.16 \\
        \midrule
        \multicolumn{4}{c}{{Non-leaderboard (31 train sequences)}}
        \\
        \midrule
        \textbf{OG} (ours) & Gyr, wheel & 0.26 & 0.05
        \\
        \textbf{OGA} (ours) & IMU, wheel & 0.27 & 0.05
        \\
        \bottomrule
    \end{tabularx}
\end{table}

\begin{table}
    \centering
    \caption{Per-sequence odometry results of the OG odometry on the Boreas dataset leaderboard~\cite{burnett2023boreas}.}
    \label{tab:boreas_detailed}
    \setlength{\tabcolsep}{2pt}
    \begin{tabularx}{\linewidth}{lYYY}
        \toprule
        \multicolumn{1}{c}{\textbf{\shortstack{Sequence\\ID}}} & \multicolumn{1}{c}{\textbf{\shortstack{Weather\\conditions}}} & \multicolumn{1}{c}{\shortstack{\textbf{Trans.}\\\textbf{err.} \scriptsize[\%]}} & \multicolumn{1}{c}{\shortstack{\textbf{Rot. err.} \\ \scriptsize[$\si{\degree}/100\,\si{\m}$]}}
        \\
        \midrule
        2020-12-04-14-00 & \FilledCloud\Snow & 0.26 & 0.06
        \\
        2021-01-26-10-59 & \FilledSnowCloud\Snow\Snow & 0.39 & 0.05
        \\
        2021-02-09-12-55 & \FilledSunCloud\Snow & 0.19 & 0.05
        \\
        2021-03-09-14-23 & \Sun & 0.24 & 0.05
        \\
        2021-04-22-15-00 & \FilledSnowCloud & 0.31 & 0.05
        \\
        2021-06-29-18-53 & \FilledRainCloud & 0.23 & 0.05
        \\
        2021-06-29-20-43 & \Cloud\HalfSun & 0.29 & 0.05
        \\
        2021-09-08-21-00 & \NoSun & 0.26 & 0.06
        \\
        2021-09-09-15-28 & \SunCloud & 0.30 & 0.07
        \\
        2021-10-05-15-35 & \FilledCloud & 0.23 & 0.04
        \\
        2021-10-26-12-35 & \FilledRainCloud & 0.17 & 0.04
        \\
        2021-11-06-18-55 & \NoSun & 0.21 & 0.05
        \\
        2021-11-28-09-18 & \FilledSnowCloud\Snow\Snow & 0.35 & 0.05
        \\
        \bottomrule
        \multicolumn{4}{c}{\FilledCloud: Overcast, \Snow: Snow coverage, \Snow\Snow: High snow coverage}
        \\
        \multicolumn{4}{c}{ \FilledSnowCloud: Snowing, \Sun: Sun, \FilledRainCloud: Rain, \HalfSun: Dusk, \NoSun: Night}
    \end{tabularx}
\end{table}

%% file: tables/odometry_analysis/boreas_rt_odometry.tex
\begin{table*}
    \centering
    \caption{Per-route average SE(3) odometry results on the Boreas-RT dataset~\cite{lisus2026boreasrt} using the KITTI odometry metric reported as \textit{XX / YY} with \textit{XX} [\%] and \textit{YY} [$\si{\degree}/100\,\si{\m}$] the translation and orientation errors, respectively. The computation load is given as the percentage of the full CPU usage using an Intel i7-1370p CPU except for the \ac{ltr} baseline and \ac{oga}. \ac{og} odometry uses the gyroscope bias updates of Section~\ref{sec:bias_update}.}
    \setlength{\tabcolsep}{6pt}
    \begin{tabularx}{\linewidth}{lYYYYYYY}
\label{tab:odomse3}\\
\toprule
\multirow{2}{*}{\textbf{Seq. type}} & \textbf{LTR} & \textbf{2Fast-} & \textbf{Fast-LIO2} & \textbf{DLIO} & \textbf{KISS-ICP} & \textbf{OG} & \textbf{OGA} \\
 & \textbf{w/ gyro}~\cite{burnett2022arewe} & \textbf{2Lamaa}~\cite{legentil20262fast} & \cite{xu2022fastlio2} & \cite{chen2023dlio} & \cite{vizzo2023kiss} & (ours) & (ours)\\
\midrule

% ---------------------- SUBURBS ----------------------
\texttt{suburbs} & 0.29/0.09 & \textbf{0.22}/\underline{0.08} & 0.33/0.11 & 0.86/0.25 & 0.84/0.25 & 0.29/\underline{0.08} & \underline{0.28}/\textbf{0.07} \\
% ---------------------- INDUSTRIAL ----------------------
\texttt{industrial} & \underline{0.25}/\underline{0.09} & \textbf{0.20}/\textbf{0.07} & 0.28/0.10 & 0.87/0.28 & 1.18/0.37 & 0.31/0.10 & 0.32/0.11 \\
% ---------------------- URBAN ----------------------
\texttt{urban} & 0.49/0.20 & 0.38/\underline{0.10} & 0.57/0.16 & 0.92/0.25 & 0.77/0.23 & \textbf{0.35}/\textbf{0.09} & \underline{0.36}/\textbf{0.09} \\
% ---------------------- FOREST ----------------------
\texttt{forest} & 0.70/0.11 & 0.47/0.18 & 0.49/0.16 & 1.10/0.31 & 1.14/0.32 & \underline{0.46}/\textbf{0.07} & \textbf{0.43}/\underline{0.08} \\
% ---------------------- FARM ----------------------
\texttt{farm} & 0.44/0.12 & \textbf{0.36}/\textbf{0.10} & 0.41/0.12 & 0.73/0.20 & 4.86/0.28$^9$ & \underline{0.39}/\underline{0.11} & 0.42/0.13 \\
% ---------------------- REGIONAL ----------------------
\texttt{regional} & 0.35/0.09 & \textbf{0.20}/\underline{0.08} & 0.35/0.11 & 0.83/0.23 & 0.79/0.18 & \underline{0.25}/\textbf{0.05} & 0.26/\textbf{0.05} \\
% ---------------------- TUNNEL ----------------------
\texttt{tunnel} & 2.06/\underline{0.10} & \underline{0.35}/0.11 & \textbf{0.34}/0.12 &  0.95/0.22$^{1}$ & -/-$^{10}$ & 0.51/\textbf{0.06} & 0.49/\textbf{0.06} \\
% ---------------------- SKYWAY ----------------------
\texttt{skyway} & 0.77/\underline{0.08} & \textbf{0.30}/0.09 & \underline{0.45}/0.09 & 2.62/0.19 & 3.18/0.27 & 0.63/\textbf{0.04} & 0.60/\textbf{0.04} \\
% ---------------------- FREEWAY ----------------------
\texttt{freeway} & 0.46/0.12 & \textbf{0.24}/0.09 & 3.35/0.11$^2$ & -/-$^3$& 1.02/0.15 & \underline{0.33}/\textbf{0.03} & \underline{0.33}/\underline{0.04} \\
\midrule
\textbf{average} & 0.65/0.11 & \textbf{0.30}/\underline{0.10} & 0.73/0.12$^2$ & 1.11/0.24$^{4}$ & 1.72/0.26$^{19}$ & \underline{0.39}/\textbf{0.07} & \underline{0.39}/\textbf{0.07}
\\
\midrule
\textbf{CPU load [\%]} & 15.16$^*$ & 3.02 & 5.20 & 28.39 & 8.46 & \textbf{0.003} & \underline{0.11}
\\
\bottomrule
\multicolumn{8}{l}{\scriptsize The superscript $^n$ indicates the number of failed sequences (error > \SI{5}{\percent})}
\vspace{-0.10cm}
\\
\multicolumn{8}{l}{\scriptsize $^*$ LTR uses an Intel Xeon E5-2698 v4, which has comparable computational power as the i7-1370p used elsewhere.}

\end{tabularx}
\end{table*}

%% file: tables/odometry_analysis/boreas_rt_gyroscope.tex
\begin{table}
    \centering
    \caption{Per-route average SE(3) odometry results of the OG odometry (with the gyroscope bias updates) on the Boreas-RT dataset with yaw-only integration (DMU41) and with simulated low-cost gyroscopes (Ouster and RealSense). The averages are computed over the successful sequences.} 
    \label{tab:boreas_rt_gyroscope}
    \setlength{\tabcolsep}{2pt}
    \begin{tabularx}{\linewidth}{lYYY}
        \toprule
        {\textbf{Seq. type}} & \textbf{OG yaw-only} & \textbf{OG Ouster} & {\textbf{OG Realsense}}
        \\
        \midrule
% ---------------------- SUBURBS ----------------------
\texttt{suburbs} & 1.26/0.56 & 0.54/0.19 & 0.36/0.11 \\
% ---------------------- INDUSTRIAL ----------------------
\texttt{industrial} & 1.23/0.61 & 0.56/0.22 & 0.40/0.15 \\
% ---------------------- URBAN ----------------------
\texttt{urban} & 1.23/0.62 & 0.61/0.20 & 0.42/0.12 \\
% ---------------------- FOREST ----------------------
\texttt{forest} & 3.06/1.22 & 0.62/0.17 & 0.49/0.11 \\
% ---------------------- FARM ----------------------
\texttt{farm} & 0.91/0.49 & 0.67/0.26 & 0.46/0.15 \\
% ---------------------- REGIONAL ----------------------
\texttt{regional} & 1.03/0.48 & 0.43/0.13 & 0.28/0.08 \\
% ---------------------- TUNNEL ----------------------
\texttt{tunnel} & 2.27/0.90 & 0.63/0.14 & 0.49/0.08 \\
% ---------------------- SKYWAY ----------------------
\texttt{skyway} & 1.20/0.59 & 0.67/0.11 & 0.65/0.05 \\
% ---------------------- FREEWAY ----------------------
\texttt{freeway} & 1.05/0.38 & 0.46/0.10 & 0.37/0.06 \\
\midrule
\textbf{average} & 1.47/0.65 & 0.58/0.17 & 0.44/0.10 \\
        \bottomrule
        \multicolumn{4}{l}{\scriptsize KITTI metric \textit{XX / YY} with \textit{XX} [\%] and \textit{YY} [$\si{\degree}/100\,\si{\m}$]}
\vspace{-0.10cm}
        \\
        \multicolumn{4}{l}{\scriptsize the translation and orientation errors, respectively.}
\vspace{-0.10cm}
        \\
\multicolumn{4}{l}{\scriptsize The superscript $^n$ indicates the number of failed sequences}
\vspace{-0.10cm}
        \\
\multicolumn{4}{l}{\scriptsize (error > \SI{5}{\percent}).}
    \end{tabularx}
\end{table}

%% file: tables/odometry_analysis/campus_odometry.tex
\begin{table*}
    \centering
    \caption{Per-sequence odometry results of the OG and OGA odometry on the self-collected \texttt{campus} sequences. \ac{og} odometry uses the gyroscope bias updates of Section~\ref{sec:bias_update}.} 
    \label{tab:campus_detailed}
    \setlength{\tabcolsep}{2pt}
    \begin{tabularx}{\linewidth}{lYYYYYY}
        \toprule
        {\textbf{Sequence ID}} & {\textbf{RMS side slip} [m/s]} & {\textbf{RMS forward slip} [m/s]} & {\textbf{LTR w/ gyro}~\cite{burnett2022arewe}} & {\textbf{2Fast-2Lamaa}~\cite{legentil20262fast}} & {\textbf{OG} (ours)} & {\textbf{OGA} (ours)}
        \\
        \midrule
        \texttt{campus\_01} & 0.05 & 0.04 & 0.19/0.09 & 0.13/0.07 & 0.32/0.18 & 0.35/0.18\\
        \texttt{campus\_02} & 0.05 & 0.04 & 0.14/0.07 & 0.14/0.06 & 0.26/0.14 & 0.28/0.14\\
        \texttt{campus\_03} & 0.05 & 0.04 & 0.12/0.06 & 0.13/0.06 & 0.29/0.12 & 0.29/0.12\\
        \texttt{campus\_04} & 0.05 & 0.04 & 0.13/0.06 & 0.14/0.07 & 0.26/0.15 & 0.27/0.15\\
        \texttt{campus\_05} & 0.05 & 0.04 & 0.13/0.06 & 0.14/0.07 & 0.23/0.12 & 0.24/0.12\\
        \cline{4-7}
        \textbf{average} &  &  &  0.14/0.07 & 0.14/0.07 & 0.27/0.14 & 0.29/0.14\\
        \midrule
        \texttt{campus\_drift\_01} & 0.07 & 0.06 & 0.14/0.07 & 0.13/0.07 & 0.27/0.10 & 0.26/0.10\\
        \texttt{campus\_drift\_02} & 0.15 & 0.21 & 0.13/0.07 & 0.14/0.07 & 0.62/0.14 & 0.41/0.10\\
        \texttt{campus\_drift\_03} & 0.20 & 0.43 & 0.14/0.07 & 0.13/0.07 & 1.09/0.23 & 0.53/0.11\\
        \texttt{campus\_drift\_04} & 0.43 & 0.67 & 0.16/0.07 & 0.12/0.06 & 2.36/0.36 & 0.44/0.14\\
        \texttt{campus\_drift\_05} & 0.31 & 0.53 & 0.14/0.07 & 0.13/0.07 & 1.58/0.26 & 0.38/0.11\\
        \cline{4-7}
        \textbf{average} &  &  & 0.14/0.07 & 0.13/0.07 & 1.18/0.22 & 0.41/0.11\\
        \bottomrule
        \multicolumn{7}{l}{\scriptsize KITTI odometry metric \textit{XX / YY} with \textit{XX} [\%] and \textit{YY} [$\si{\degree}/100\,\si{\m}$] the translation and orientation errors, respectively.}
    \end{tabularx}
\end{table*}

%% file: sections/localization_analysis.tex
This section analyzes the use of \ac{og} odometry within the two lidar localization pipelines presented in Section~\ref{sec:localization}.
Due to the small difference in data and \ac{og} performance between the original Boreas dataset and the \texttt{suburbs} sequences of Boreas RT, we omit the original Boreas data from our localization analysis.
Using Boreas RT, we first compare the localization accuracy obtained with \ac{og} odometry and with lidar(-inertial) odometry in nominal conditions, before analyzing the impact of the gyroscope quality, of the trajectory used to build the maps, and of the odometry prior in the registration.
Finally, the \texttt{campus drift} sequences are used to analyze the impact of strong wheel slip on localization, and the benefit of \ac{oga} odometry in such conditions.
Note that the 2Fast-2Lamaa implementation can optionally use keyframing: on automotive platforms, the scan-to-map registration is performed on average every 4 to 5 lidar scans (distance, orientation, and time thresholds) by default, and the pose is propagated with the odometry in between.

\subsection{Boreas RT}

\subsubsection{Nominal conditions}

\input{tables/localization_analysis/nominal_conditions}

Table~\ref{tab:se3_loc_comparison} reports the localization errors obtained by both pipelines in maps built with their respective lidar(-inertial) odometry, when localizing with either \ac{og} odometry or the original lidar-based odometry.

With 2Fast-2Lamaa, replacing the lidar-inertial odometry with \ac{og} odometry has virtually no impact on the localization accuracy.
The lateral error, the most critical one for autonomous driving, stays between \SI{2}{\cm} and \SI{5}{\cm} on all the route types for both odometry sources, and the longitudinal, vertical, and rotational errors are similar.
All 39 localization runs are successful in both cases (the per-sequence results with \ac{og} odometry are provided in Appendix~\ref{app:2f2l_seq}).
The only noticeable exception is the longitudinal error in the \texttt{tunnel} (\SI{0.34}{\m} and \SI{0.60}{\m} with \ac{og} odometry vs. \SI{0.14}{\m} and \SI{0.12}{\m} with the lidar-inertial odometry, for the two driving directions).
Inside the tunnel, the registration is weakly constrained along the driving direction, and the longitudinal accuracy mostly relies on the odometry and on the quality of the map.
As discussed in the mapping ablation below and illustrated in Figure~\ref{fig:tunnel_errors}, the \ac{lio} map itself is likely to be imperfect in this environment with weak geometry, and \ac{og} odometry provides much better results when used with a map built from \ac{og} trajectory.

With \ac{ltr}, \ac{og} odometry leads to a larger longitudinal error than the lidar \ac{icp} odometry on most routes (e.g., \SI{0.10}{\m} vs. \SI{0.04}{\m} on \texttt{suburbs}), while the lateral error remains similar (between \SI{2}{\cm} and \SI{7}{\cm}).
The \texttt{farm} route is an exception, with a lower longitudinal error when using \ac{og} odometry (\SI{0.25}{\m} vs. \SI{0.41}{\m}).
Neither of the two odometry sources allows \ac{ltr} to localize in the \texttt{tunnel} and on the \texttt{skyway} with these maps, and the \texttt{freeway} sequence fails with \ac{og} odometry only.
The \texttt{tunnel}, \texttt{skyway}, and \texttt{freeway} routes are very challenging for point-to-point lidar registration, with close to no geometric features in places, and the mapping ablation below shows that the maps built with the lidar odometry are the main cause of the failures.
Additionally, the \ac{ltr} prior compounds the mapping edges, estimated with the lidar odometry, with \ac{og} increments.
These two sources of odometry are likely to be inconsistent, which can explain the larger longitudinal errors obtained with \ac{og} odometry in these maps.

Overall, these results show that \ac{og} odometry can replace lidar odometry in a lidar-localization pipeline without significant loss of accuracy, while substantially reducing computational load.
Table~\ref{tab:localization_cpu_load} reports CPU utilization for 2Fast-2Lamaa and \ac{ltr} on Boreas RT.
During localization, replacing \ac{lio} with \ac{og} odometry reduces total CPU load by about \SI{35}{\percent} on 2Fast-2Lamaa and \SI{40}{\percent} on \ac{ltr}.
While the computational burden of the lidar scan registration to the current submap stays relatively constant in all scenarios, the odometry/undistortion load falls by about \SI{50}{\percent} and \SI{60}{\percent}, respectively, when compared with \ac{lio}.
Despite \ac{og} integration itself being negligible (as shown in Table~\ref{tab:odomse3}), the computational burden does not fully disappear, as \ac{og} odometry modules are drop-in replacements that perform lidar feature extraction and downsampling, as well as point-wise scan motion correction.
Building maps with \ac{og} odometry reduces the total mapping load by about \SI{60}{\percent} on 2Fast-2Lamaa and \SI{65}{\percent} on \ac{ltr}.

\input{tables/localization_analysis/localization_cpu_load}

\subsubsection{Gyroscope quality}

\input{tables/localization_analysis/gyroscope_ablation}

To assess the robustness of the localization to the quality of the odometry, we consider the worst-case scenario of the gyroscope ablation of Section~\ref{sec:odom_analysis}: the simulated Ouster gyroscope without any bias estimation, for which \ac{og} odometry alone drifts by \SIrange{8}{30}{\percent}.
Table~\ref{tab:se3_loc_gyro} reports the localization accuracy of 2Fast-2Lamaa in this configuration and with the DMU41.
Despite the very large odometry drift, the longitudinal and lateral errors are virtually identical for both gyroscopes on all the route types, and all the runs are successful.
The main difference is in the pitch error, which roughly doubles with the low-cost gyroscope (between \SI{0.07}{\degree} and \SI{0.10}{\degree} vs. \SI{0.02}{\degree} to \SI{0.05}{\degree}), but remains below \SI{0.1}{\degree}.
Thus, as long as the lidar registration is performed regularly, even poor odometry is sufficient for accurate localization: the odometry only needs to be locally accurate over the short time interval between consecutive registrations.

\subsubsection{Mapping technique}
\label{sec:mapping_ablation}

\input{tables/localization_analysis/mapping_ablation}

As both pipelines only require local consistency of the maps, one can wonder whether the lidar odometry is needed at all, even during the mapping phase.
Table~\ref{tab:se3_loc_map_ablation} reports the localization accuracy obtained with \ac{og} odometry in maps built from different trajectories: the ground-truth (GT map, \ac{ltr} only), \ac{og} odometry (OG map), and the lidar(-inertial) odometry (\ac{lio} map).
Note that with OG maps both frameworks directly undistort and aggregate the scans along the raw \ac{og} trajectory.

For 2Fast-2Lamaa, the OG maps lead to localization accuracy similar to the \ac{lio} maps, with all 39 runs successful and lateral errors between \SI{2.6}{\cm} and \SI{4.9}{\cm}.
The rotational errors (mostly pitch) are slightly higher, which is consistent with the lower pitch accuracy of \ac{og} odometry.
Interestingly, the OG maps significantly improve the longitudinal accuracy in the \texttt{tunnel} (\SI{0.06}{\m} and \SI{0.03}{\m} vs. \SI{0.34}{\m} and \SI{0.60}{\m}).
We believe that this is due to the quality of the \ac{lio} maps in this environment: with weak geometry along the driving direction, the lidar-inertial odometry used during mapping is likely to produce imperfect (e.g., slightly stretched or compressed) submaps, while \ac{og} odometry is not affected by the geometry of the environment.

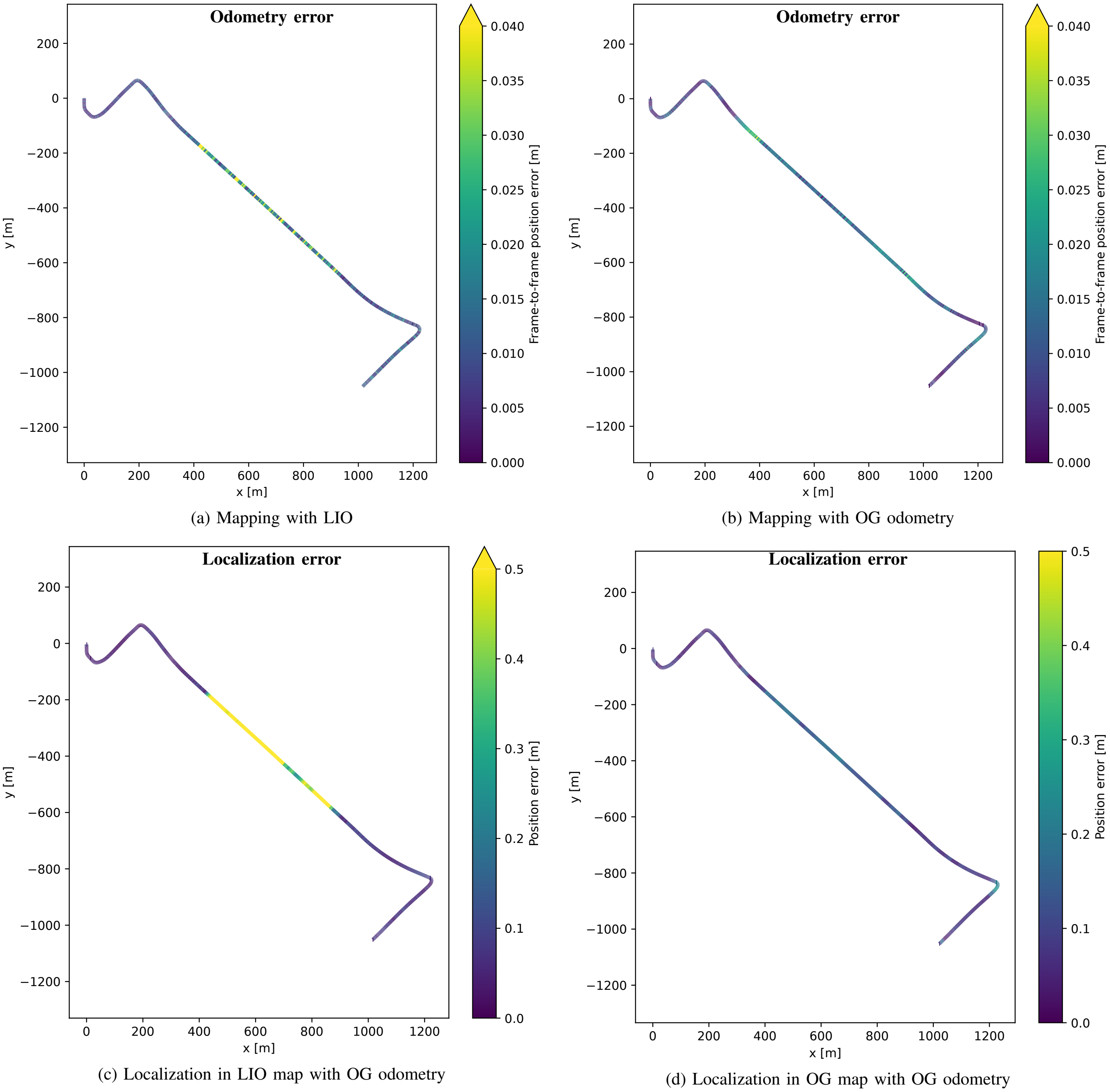
\begin{figure*}
    \centering
    \def\hdist{0.4cm}
    \def\plotwidth{\dimexpr(\linewidth-\hdist)/2\relax}
    \def\vdist{0.6cm}
    \def\legenddist{0.05cm}
    \def\labeldist{0.12cm}
    \def\legendtextsize{\small}
    \def\labeltextsize{\footnotesize}
    \begin{tikzpicture}
        \node[inner sep=0, outer sep=0] (a) {\includegraphics[width=\plotwidth,clip,trim=2mm 2mm 2mm 0mm]{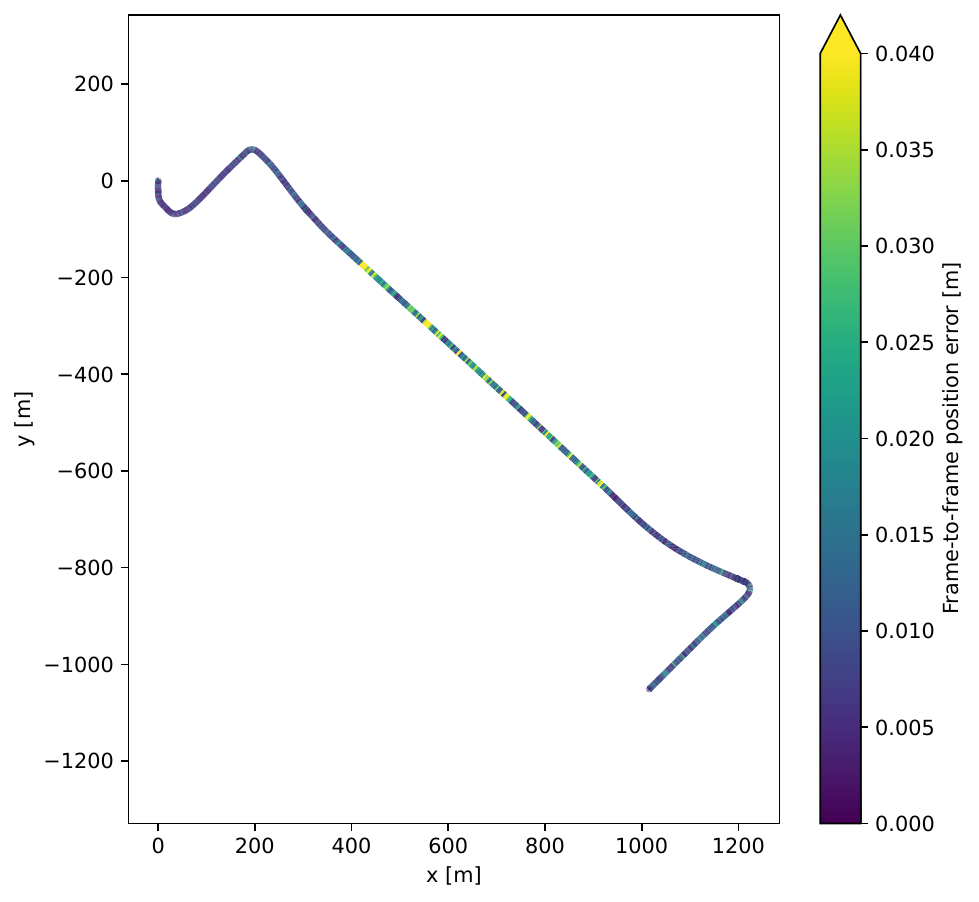}};
        \node[inner sep=0, outer sep=0, right=\hdist of a] (b) {\includegraphics[width=\plotwidth,clip,trim=2mm 2mm 2mm 0mm]{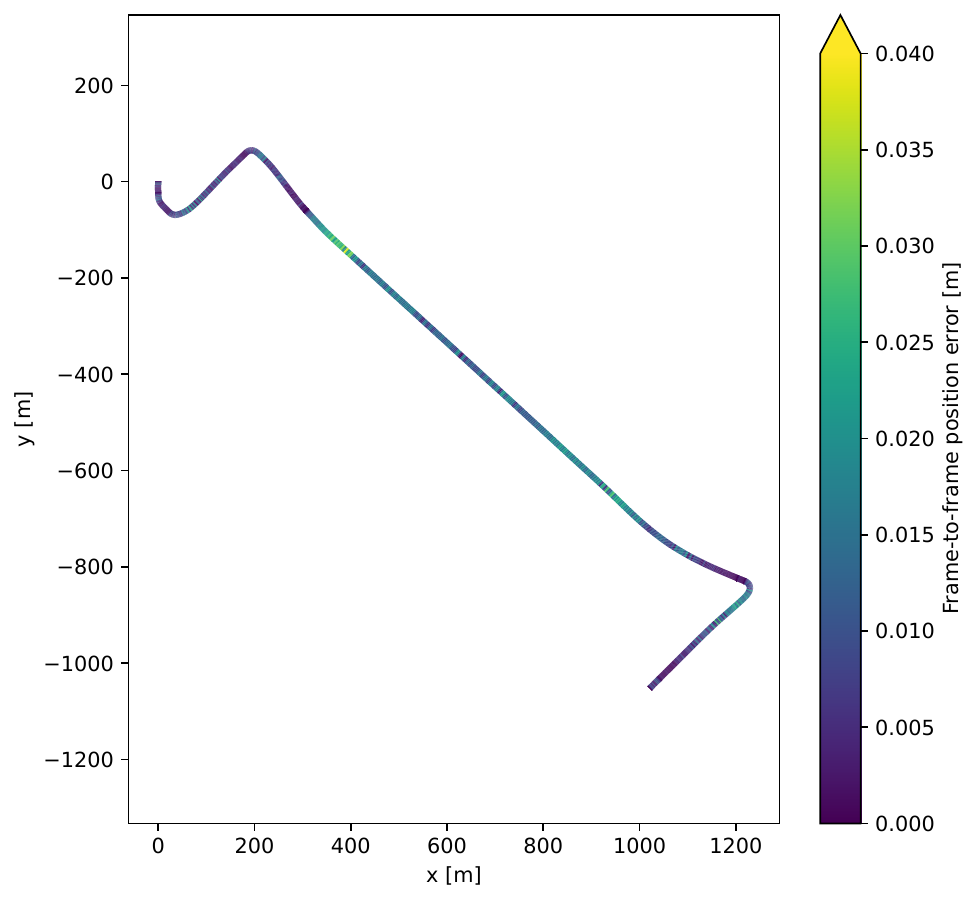}};
        \node[inner sep=0, outer sep=0, below=\vdist of a] (c) {\includegraphics[width=\plotwidth,clip,trim=2mm 2mm 2mm 0mm]{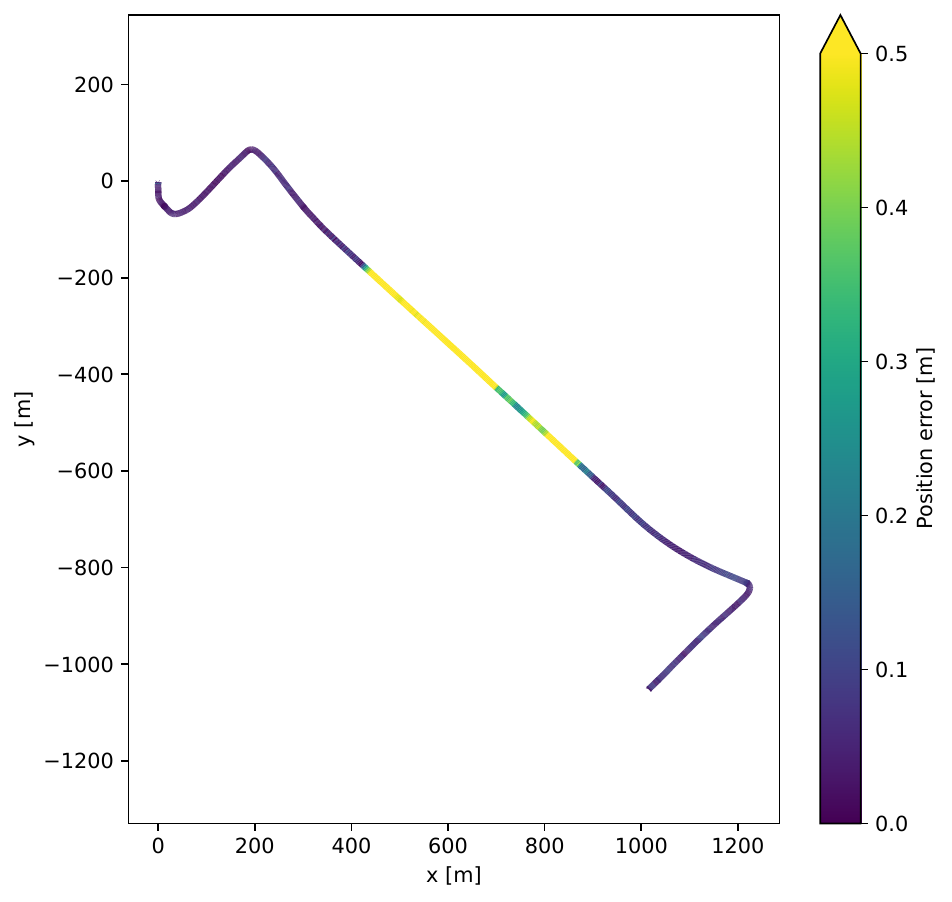}};
        \node[inner sep=0, outer sep=0, below=\vdist of b] (d) {\includegraphics[width=\plotwidth,clip,trim=2mm 2mm 2mm 0mm]{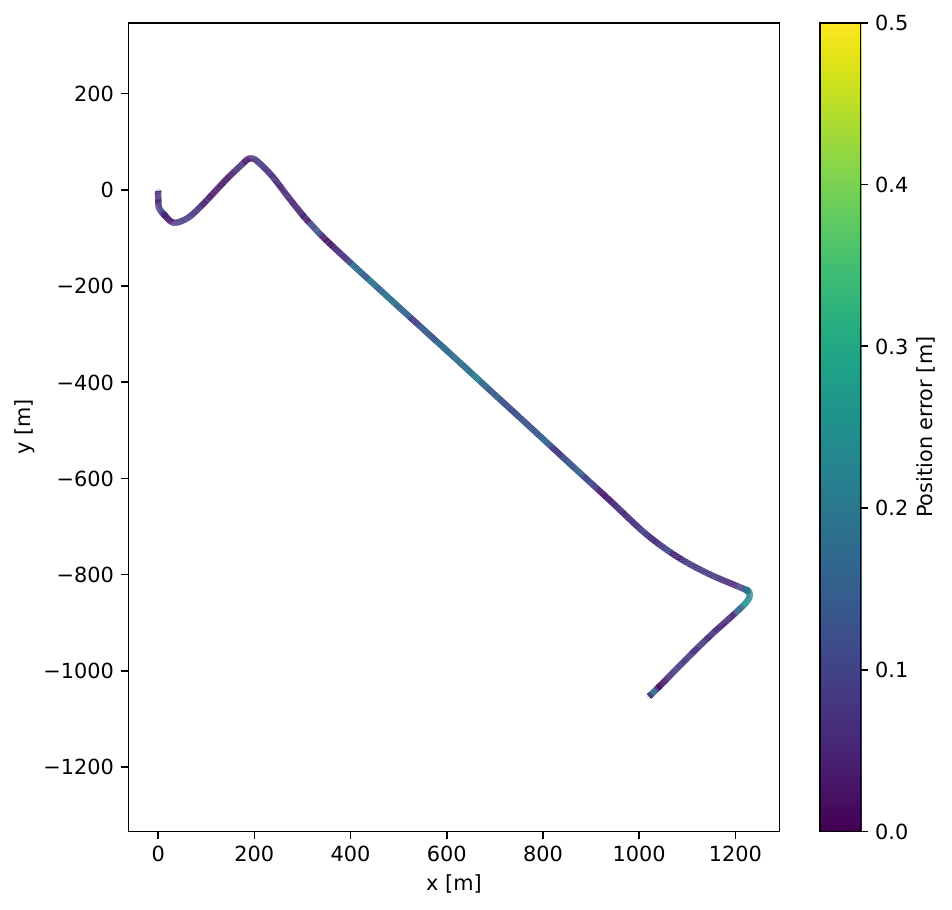}};
        \node[below=\legenddist of a] {\legendtextsize (a) Mapping with LIO};
        \node[below=\legenddist of b] {\legendtextsize (b) Mapping with OG odometry};
        \node[below=\legenddist of c] {\legendtextsize (c) Localization in LIO map with OG odometry};
        \node[below=\legenddist of d] {\legendtextsize (d) Localization in OG map with OG odometry};
        \node[fill=none,rounded corners=2pt,inner sep=3pt, below=\labeldist of a.north, anchor=north, align=center] {\labeltextsize \textbf{Odometry error}};
        \node[fill=none,rounded corners=2pt,inner sep=3pt, below=\labeldist of b.north, anchor=north, align=center] {\labeltextsize \textbf{Odometry error}};
        \node[fill=none,rounded corners=2pt,inner sep=3pt, below=\labeldist of c.north, anchor=north, align=center] {\labeltextsize \textbf{Localization error}};
        \node[fill=none,rounded corners=2pt,inner sep=3pt, below=\labeldist of d.north, anchor=north, align=center] {\labeltextsize \textbf{Localization error}};
    \end{tikzpicture}
    \caption{Odometry and localization errors of 2Fast-2Lamaa on the \texttt{tunnel north} route (the tunnel corresponds to the long straight section). Top: frame-to-frame translation error of the lidar-inertial (a) and \ac{og} (b) odometry on the mapping sequence (\texttt{2024-12-04-14-28}), i.e., of the trajectories used to build the LIO and OG maps. Bottom: position error when localizing with \ac{og} odometry in the LIO map (c) and in the OG map (d) on the localization sequence \texttt{2024-12-04-14-38}. Note the different colour scales between the top and bottom rows.}
    \label{fig:tunnel_errors}
\end{figure*}

Figure~\ref{fig:tunnel_errors} supports this explanation.
The top row shows the frame-to-frame translation error of the two odometry sources along the trajectory used for mapping.
Inside the tunnel, the error of the lidar-inertial odometry increases (up to \SIrange{2}{3}{\cm} per frame), as the lidar data hardly constrains the motion along the driving direction, while the error of \ac{og} odometry remains low and uniform.
As the scans are aggregated along these trajectories, the small but systematic frame-to-frame errors of the lidar-inertial odometry accumulate over the length of the tunnel and distort the \ac{lio} submaps along the driving direction.
The bottom row shows the consequence for localization with \ac{og} odometry.
In the \ac{lio} map (Figure~\ref{fig:tunnel_errors}(c)), the position error grows above \SI{0.5}{\m} inside the tunnel: as the registration is weakly constrained longitudinally, the localization follows \ac{og} odometry, which is inconsistent with the distorted map.
The error then `snaps back' to the centimetre level at the tunnel's exit, when the geometry of the environment constrains the registration again.
In the OG map (Figure~\ref{fig:tunnel_errors}(d)), the map and the odometry used for localization are consistent, and the position error remains low along the whole tunnel.
In other words, a fully lidar-odometry-free 2Fast-2Lamaa pipeline, from mapping to localization, provides \ac{sota} localization accuracy.

For \ac{ltr}, the GT maps generally provide the best accuracy, as expected (the per-sequence results of this configuration are provided in Appendix~\ref{app:vtr_seq}).
The OG maps provide similar accuracy on the \texttt{suburbs}, \texttt{regional}, and \texttt{freeway} routes, but degrade the lateral accuracy on \texttt{industrial} (\SI{8.5}{\cm}), the longitudinal accuracy in one direction of the \texttt{tunnel} (\SI{2.07}{\m}), and the success rate on the \texttt{farm} route (2/9).
The \ac{lio} maps lead to failures in the \texttt{tunnel} and on the \texttt{freeway}, where the lidar odometry used for mapping is itself challenged.
None of the \ac{ltr} configurations succeeds on the \texttt{skyway}, where long sections of the bridge provide close to no geometric features (most of the non-ground points belonging to other vehicles), which points to a limitation of the registration on small submaps rather than of the odometry.

\subsubsection{Odometry prior}

\input{tables/localization_analysis/prior_factor_ablation}

Unlike 2Fast-2Lamaa, \ac{ltr} can use the odometry as a prior factor in the registration~\eqref{eq:ltr_localization}.
Table~\ref{tab:se3_loc_prior_ablation} reports the results obtained with and without this prior, using GT maps and \ac{og} odometry.
In feature-rich environments, the prior has little impact.
However, it is critical in geometrically degenerate environments.
In the \texttt{tunnel}, removing the prior increases the longitudinal error from \SI{0.09}{\m} and \SI{0.06}{\m} to more than \SI{2}{\m}, with two failed runs in one direction.
On the \texttt{farm} route, the success rate drops from 9/9 to 2/9 without the prior, and on \texttt{industrial}, the lateral error increases from \SI{1.7}{\cm} to \SI{8.5}{\cm}.
In these scenarios, \ac{og} odometry fills the information gap of the lidar registration along the degenerate directions, similarly to the external odometry used by degeneracy-aware registration methods~\cite{tuna2024xicp,tuna2025informed}.

\subsection{Campus/campus drift}
\label{sec:loc_campus}

\input{tables/localization_analysis/campus_slip}

Table~\ref{tab:se3_loc_campus} reports the localization results on the \texttt{campus} and \texttt{campus drift} sequences.
On the \texttt{campus} sequences, \ac{ltr} with \ac{og} odometry provides centimetre-level accuracy with and without the prior (around \SI{2}{\cm} longitudinal and lateral errors).

The \texttt{campus drift} sequences reveal the other side of the odometry prior.
With the prior, one of the four runs fails, and the remaining ones display longitudinal and lateral errors of \SI{0.62}{\m} and \SI{0.54}{\m}.
During the drifting manoeuvres, \ac{og} odometry is significantly wrong, and the prior pulls the registration away from the correct solution.
Without the prior, all the runs are successful, and the accuracy (\SI{1.9}{\cm} and \SI{2.8}{\cm}) is similar to the nominal \texttt{campus} sequences: \ac{og} odometry is then only used as an initial guess and for undistortion, which is sufficient for the \ac{icp} to converge in this feature-rich environment.
In other words, the odometry prior is a double-edged sword: it is critical in geometrically degenerate environments (previous section) but harmful when the odometry is corrupted by slip.
This calls for an adaptive use of the prior, for example, by weighting it according to the localizability of the registration problem~\cite{tuna2024xicp} or to the consistency between the odometry and the registration~\cite{guadagnino2025kinematic}, or by detecting slip directly from the proprioceptive data.
These implications are further discussed in Section~\ref{sec:discussion}.

\begin{figure*}
    \centering
    \begin{tikzpicture}[every node/.style={inner sep=0pt}]
        \def\labw{0.04\linewidth}
        \def\panw{0.95\linewidth}
        \def\figgap{0.12cm}
        \coordinate (L) at (0,0);
        \coordinate (R) at ({\labw+\panw},0);
        % Campus
        \draw[line width=0.05em] (L) -- (R);
        \node[anchor=north west] (cog) at (\labw,-\figgap) {\includegraphics[width=\panw]{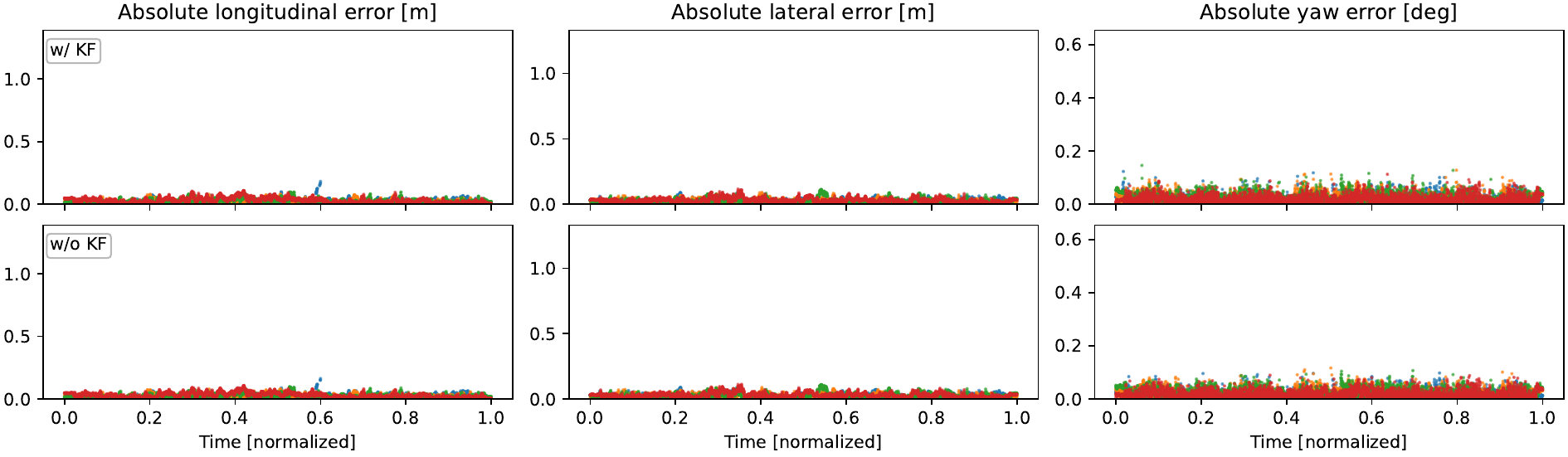}};
        \coordinate (t) at (cog.north |- L);
        \node[anchor=south] (clab) at ([yshift=\figgap]t) {\textbf{Campus}};
        \coordinate (t2) at ([yshift=\figgap]clab.north);
        \draw[line width=0.08em] (t2 -| L) -- (t2 -| R);
        \node[rotate=90] at ([xshift=-0.5*\labw]cog.west) {\Large\textbf{OG}};
        \draw[line width=0.03em] ([yshift=-\figgap]cog.south west) -- ([yshift=-\figgap]cog.south east);
        \node[anchor=north west] (coga) at ([yshift=-2*\figgap]cog.south west) {\includegraphics[width=\panw]{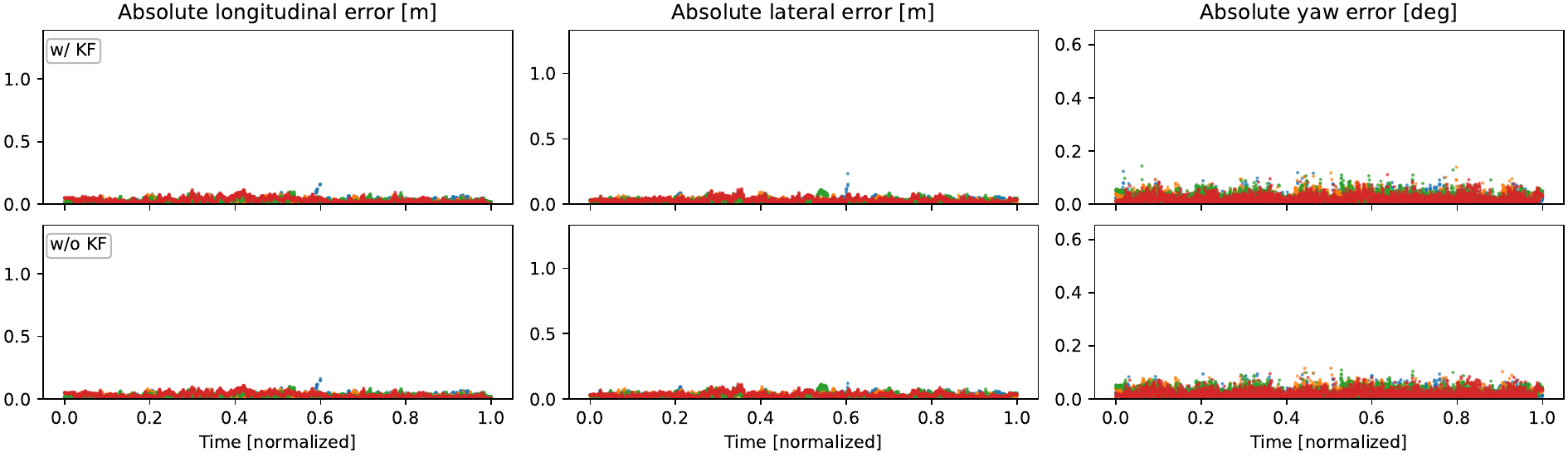}};
        \node[rotate=90] at ([xshift=-0.5*\labw]coga.west) {\Large\textbf{OGA}};
        % Campus drift
        \coordinate (m0) at ([yshift=-\figgap]coga.south);
        \draw[line width=0.05em] (m0 -| L) -- (m0 -| R);
        \node[anchor=north] (dlab) at ([yshift=-\figgap]m0) {\textbf{Campus drift}};
        \coordinate (m) at ([yshift=-\figgap]dlab.south);
        \draw[line width=0.05em] (m -| L) -- (m -| R);
        \coordinate (m2) at ([yshift=-\figgap]m);
        \node[anchor=north west] (dog) at (m2 -| cog.west) {\includegraphics[width=\panw]{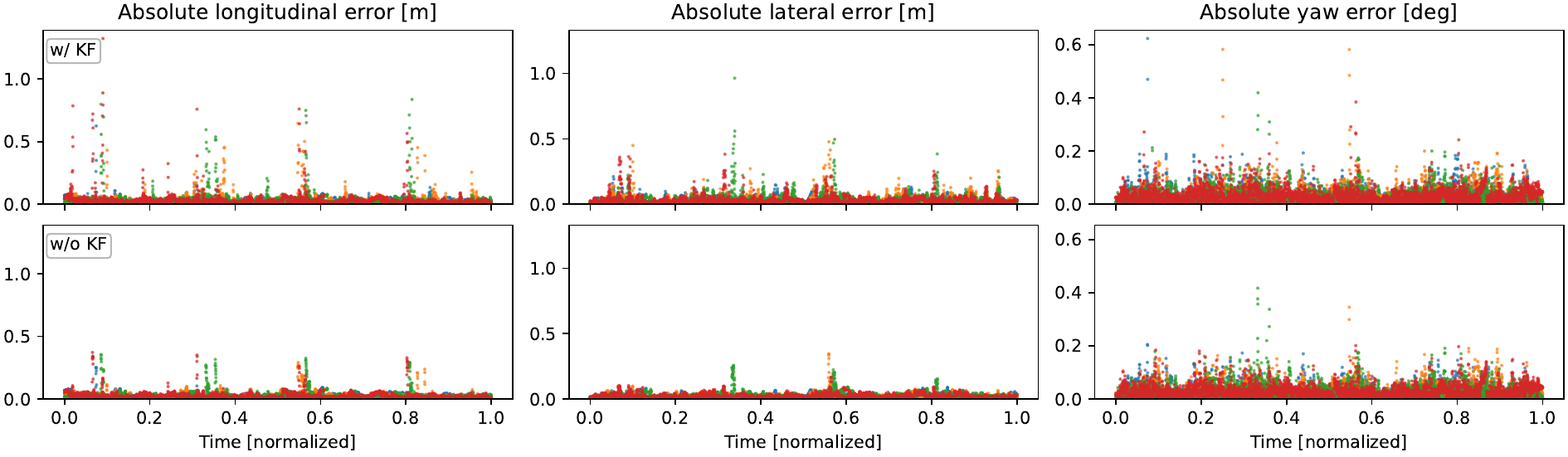}};
        \node[rotate=90] at ([xshift=-0.5*\labw]dog.west) {\Large\textbf{OG}};
        \draw[line width=0.03em] ([yshift=-\figgap]dog.south west) -- ([yshift=-\figgap]dog.south east);
        \node[anchor=north west] (doga) at ([yshift=-2*\figgap]dog.south west) {\includegraphics[width=\panw]{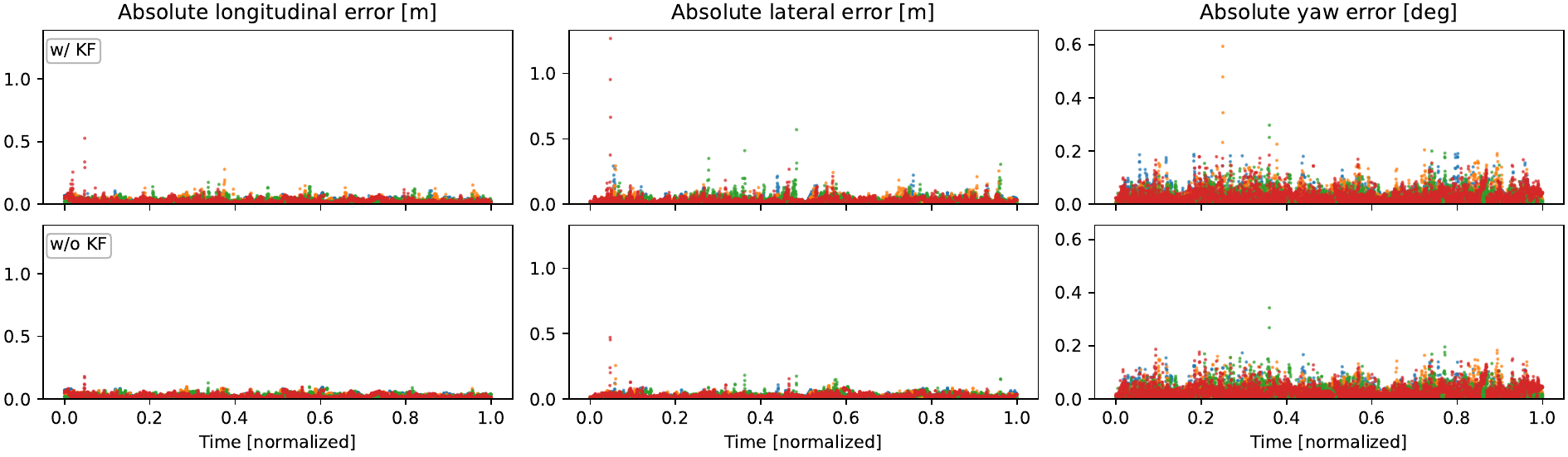}};
        \node[rotate=90] at ([xshift=-0.5*\labw]doga.west) {\Large\textbf{OGA}};
        % Bottom rule and run legend
        \coordinate (b) at ([yshift=-\figgap]doga.south);
        \draw[line width=0.08em] (b -| L) -- (b -| R);
        \node[anchor=north] at ([yshift=-\figgap]b) {\includegraphics[width=0.3135\linewidth]{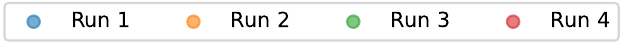}};
    \end{tikzpicture}
    \caption{Absolute longitudinal, lateral, and yaw localization errors of 2Fast-2Lamaa with \ac{og} and \ac{oga} odometry on the \texttt{campus} and \texttt{campus drift} sequences, with (w/ KF) and without (w/o KF) keyframing. The time is normalized by the duration of each run. The error peaks on the \texttt{campus drift} sequences correspond to the handbrake-induced drifting manoeuvres, which occur at similar locations along the route in all the runs.}
    \label{fig:campus_localization_abs_errors}
\end{figure*}
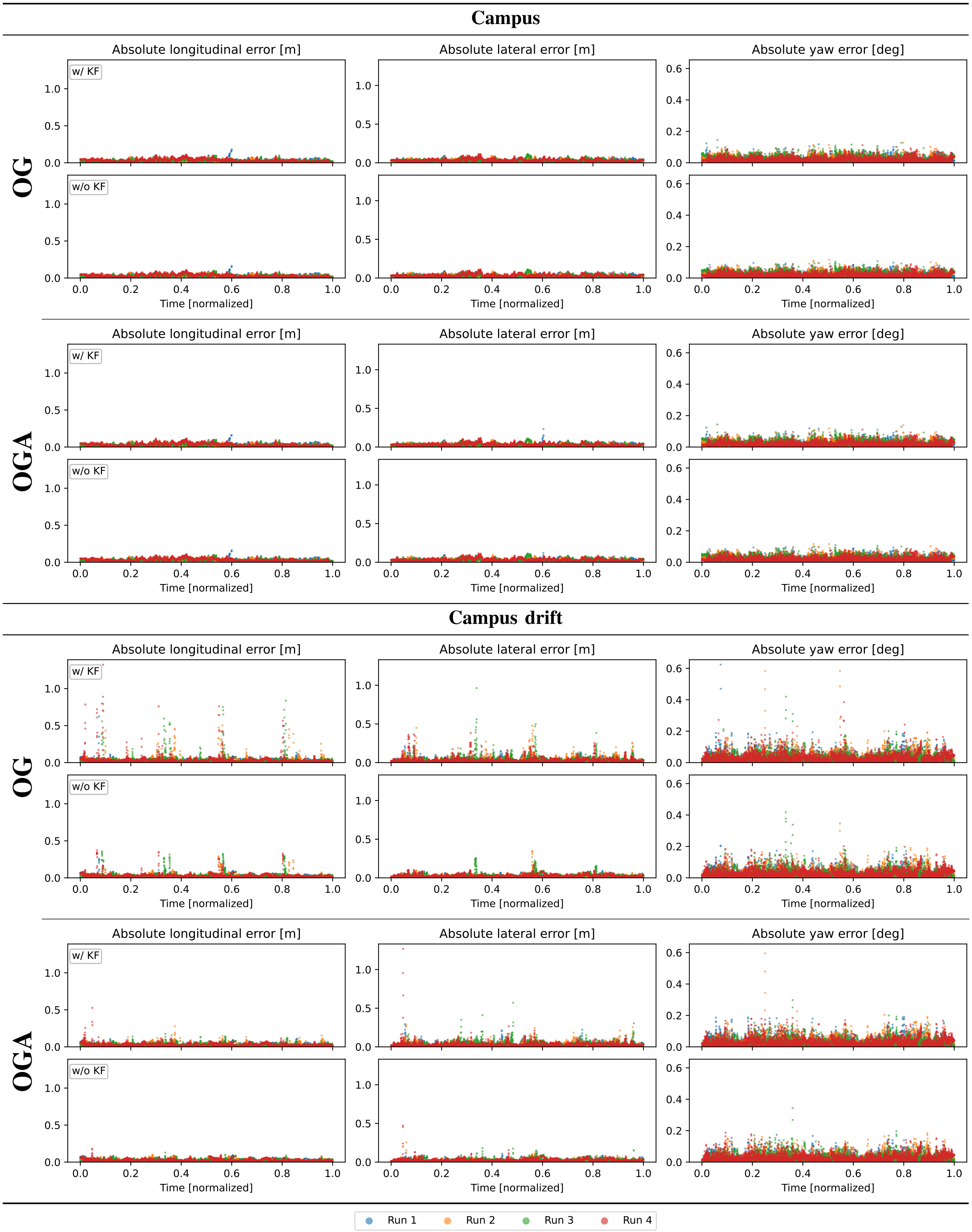

For 2Fast-2Lamaa, which does not use any odometry prior, the main issue with slip comes from keyframing.
In nominal conditions, the drift of \ac{og} odometry over a few scans is negligible, and keyframing reduces the computational load without degrading the accuracy.
However, during the drifting manoeuvres, the pose propagated with the slipping \ac{og} odometry between two keyframes can be significantly wrong, and the error is only corrected at the next keyframe.
This is easily solved by performing the registration at every lidar scan (\emph{no KF}), at the cost of a higher computational load.
On the \texttt{campus} sequences, both variants provide the same accuracy (\SI{2.9}{\cm} longitudinal and \SIrange{2.5}{2.6}{\cm} lateral errors), confirming that keyframing does not degrade the localization in nominal conditions.
On the \texttt{campus drift} sequences, all the runs are successful with both variants.
With keyframing, the longitudinal and lateral errors increase to \SI{4.6}{\cm} and \SI{3.9}{\cm}, while registering every scan brings them back to \SI{3.3}{\cm} and \SI{2.7}{\cm}, close to the nominal values.
Thus, in terms of \ac{rmse}, the impact of slip on 2Fast-2Lamaa remains limited to about one centimetre, an order of magnitude below the errors of \ac{ltr} with the odometry prior.

Figure~\ref{fig:campus_localization_abs_errors} shows that the \ac{rmse} hides part of the story.
On the \texttt{campus} sequences, the absolute errors of both variants are virtually identical and stay below \SI{0.1}{\m} throughout the runs.
On the \texttt{campus drift} sequences, the errors display short peaks at the locations of the drifting manoeuvres, which are similar for all the runs.
With keyframing, these peaks reach up to \SI{1.3}{\m} in the longitudinal direction, \SI{0.9}{\m} in the lateral direction, and \SI{0.6}{\degree} in yaw: between two keyframes, the pose is propagated with the slipping \ac{og} odometry.
Registering every scan reduces the peaks by a factor of two to three (below \SI{0.4}{\m} longitudinally and \SI{0.35}{\m} laterally), but does not remove them completely.
Even without keyframing, \ac{og} odometry provides the initial guess of each registration and is used to correct the motion distortion of the scans, which are both corrupted during strong slip.
In all cases, the errors return to the nominal level within a few scans after each manoeuvre: as the registration does not include any prior, the corrupted odometry does not persist in the estimate, and the scan-to-map registration recovers the correct pose.
For an autonomous vehicle, such transient errors of a few tens of centimetres during an extreme manoeuvre are arguably acceptable, but they show that a slip-aware/resilient use of the odometry (e.g., for motion-distortion correction) would further improve the robustness of the localization.

\ac{oga} odometry provides such a slip-resilient odometry.
To analyze its impact on localization, we replace \ac{og} odometry by \ac{oga} for the motion-distortion correction, the initial guess of the registration, and the propagation between keyframes, without any other change to the pipeline.
On the \texttt{campus} sequences, it provides the same accuracy as \ac{og} odometry with and without keyframing (Table~\ref{tab:se3_loc_campus}), as expected without slip.
On the \texttt{campus drift} sequences, it reduces the longitudinal error with keyframing from \SI{4.7}{\cm} to \SI{2.8}{\cm}, and the lateral error from \SI{4.0}{\cm} to \SI{3.7}{\cm}.
Without keyframing, the errors (\SI{2.4}{\cm} and \SI{2.5}{\cm}) are on par with the nominal \texttt{campus} sequences: the impact of slip on the \ac{rmse} vanishes almost completely.

The bottom four rows of Figure~\ref{fig:campus_localization_abs_errors} show the corresponding absolute errors.
With keyframing, the longitudinal peaks of the drifting manoeuvres, which reach up to \SI{1.3}{\m} with \ac{og} odometry, stay below \SI{0.55}{\m} with \ac{oga} odometry, as the pose propagated between keyframes follows the accelerometer rather than the slipping wheel.
Most lateral and yaw peaks are also reduced, with the exception of the first manoeuvre of one run, where the lateral error reaches \SI{1.3}{\m}.
Without keyframing, \ac{oga} odometry keeps the errors below \SI{0.5}{\m} in all directions, and the number of scans with a horizontal error above \SI{0.2}{\m} drops from 112 to 5 over the four runs (from 193 to 32 with keyframing).
In other words, the accelerometer removes most of the slip-induced errors at the level of the odometry, rather than relying on the registration to correct them, and allows keyframing to be used even under strong slip, for a small computational cost (around \SI{2}{\ms} per scan).

%% file: tables/localization_analysis/nominal_conditions.tex
%% NOMINAL CONDITIONS
\begin{table*}[!t]
\centering
\caption{Summary of $SE(3)$ longitudinal, lateral, and yaw RMSE localization errors averaged per route type and method. Sequences that fail to achieve longitudinal \& lateral accuracy below 3 $\si{\meter}$ are marked with an \xmark.}
\label{tab:se3_loc_comparison}
\begin{tabularx}{\linewidth}{@{}L C c c *{6}{Y}@{}}
\toprule
\textbf{Seq. type} & \textbf{Method} & \textbf{Map} & \textbf{Loc.} & \textbf{Long.} & \textbf{Lat.} & \textbf{Vert.} & \textbf{Roll} & \textbf{Pitch} & \textbf{Yaw} \\
\midrule

% ===================== SUBURBS =====================
\multirow{4}{*}{\texttt{suburbs}}
 & \multirow{2}{*}{2fast2lamaa} & \multirow{2}{*}{LIO} & OG  & 0.024 & 0.023 & 0.133 & 0.058 & 0.037 & 0.025 \\
 &                        &                      & LIO & 0.024 & 0.024 & 0.131 & 0.058 & 0.035 & 0.027 \\
\cmidrule(lr){2-10}
 & \multirow{2}{*}{LTR}  & \multirow{2}{*}{LIO} & OG  & 0.101 & 0.067 & 0.120 & 0.123 & 0.068 & 0.055 \\
 &                        &                      & LIO & 0.037 & 0.020 & 0.119 & 0.092 & 0.044 & 0.031 \\
\midrule

% ===================== REGIONAL NORTH =====================
\multirow{4}{*}{\texttt{regional north}}
 & \multirow{2}{*}{2fast2lamaa} & \multirow{2}{*}{LIO} & OG  & 0.026 & 0.022 & 0.024 & 0.031 & 0.022 & 0.027 \\
 &                        &                      & LIO & 0.032 & 0.025 & 0.024 & 0.030 & 0.023 & 0.031 \\
\cmidrule(lr){2-10}
 & \multirow{2}{*}{LTR}  & \multirow{2}{*}{LIO} & OG  & 0.064 & 0.020 & 0.022 & 0.028 & 0.020 & 0.028 \\
 &                        &                      & LIO & 0.033 & 0.017 & 0.019 & 0.016 & 0.012 & 0.024 \\
\midrule

% ===================== REGIONAL SOUTH =====================
\multirow{4}{*}{\texttt{regional south}}
 & \multirow{2}{*}{2fast2lamaa} & \multirow{2}{*}{LIO} & OG  & 0.029 & 0.024 & 0.036 & 0.028 & 0.021 & 0.023 \\
 &                        &                      & LIO & 0.029 & 0.024 & 0.039 & 0.028 & 0.021 & 0.028 \\
\cmidrule(lr){2-10}
 & \multirow{2}{*}{LTR}  & \multirow{2}{*}{LIO} & OG  & 0.059 & 0.021 & 0.034 & 0.027 & 0.021 & 0.030 \\
 &                        &                      & LIO & 0.030 & 0.020 & 0.035 & 0.018 & 0.011 & 0.024 \\
\midrule

% ===================== TUNNEL NORTH =====================
\multirow{4}{*}{\texttt{tunnel north}}
 & \multirow{2}{*}{2fast2lamaa} & \multirow{2}{*}{LIO} & OG  & 0.335 & 0.023 & 0.040 & 0.096 & 0.022 & 0.025 \\
 &                        &                      & LIO & 0.141 & 0.024 & 0.039 & 0.105 & 0.022 & 0.029 \\
\cmidrule(lr){2-10}
 & \multirow{2}{*}{LTR}  & \multirow{2}{*}{LIO} & OG  & \xmark & \xmark & \xmark & \xmark & \xmark & \xmark \\
 &                        &                      & LIO & \xmark & \xmark & \xmark & \xmark & \xmark & \xmark \\
\midrule

% ===================== TUNNEL SOUTH =====================
\multirow{4}{*}{\texttt{tunnel south}}
 & \multirow{2}{*}{2fast2lamaa} & \multirow{2}{*}{LIO} & OG  & 0.595 & 0.032 & 0.042 & 0.088 & 0.030 & 0.026 \\
 &                        &                      & LIO & 0.124 & 0.036 & 0.040 & 0.097 & 0.026 & 0.032 \\
\cmidrule(lr){2-10}
 & \multirow{2}{*}{LTR}  & \multirow{2}{*}{LIO} & OG  & \xmark & \xmark & \xmark & \xmark & \xmark & \xmark \\
 &                        &                      & LIO & \xmark & \xmark & \xmark & \xmark & \xmark & \xmark \\
\midrule

% ===================== SKYWAY =====================
\multirow{4}{*}{\texttt{skyway}}
 & \multirow{2}{*}{2fast2lamaa} & \multirow{2}{*}{LIO} & OG  & 0.052 & 0.027 & 0.037 & 0.049 & 0.027 & 0.028 \\
 &                        &                      & LIO & 0.063 & 0.028 & 0.035 & 0.050 & 0.031 & 0.031 \\
\cmidrule(lr){2-10}
 & \multirow{2}{*}{LTR}  & \multirow{2}{*}{LIO} & OG  & \xmark & \xmark & \xmark & \xmark & \xmark & \xmark \\
 &                        &                      & LIO & \xmark & \xmark & \xmark & \xmark & \xmark & \xmark \\
\midrule

% ===================== INDUSTRIAL =====================
\multirow{4}{*}{\texttt{industrial}}
 & \multirow{2}{*}{2fast2lamaa} & \multirow{2}{*}{LIO} & OG  & 0.022 & 0.020 & 0.031 & 0.049 & 0.037 & 0.029 \\
 &                        &                      & LIO & 0.020 & 0.021 & 0.031 & 0.048 & 0.036 & 0.032 \\
\cmidrule(lr){2-10}
 & \multirow{2}{*}{LTR}  & \multirow{2}{*}{LIO} & OG  & 0.049 & 0.019 & 0.031 & 0.065 & 0.042 & 0.030 \\
 &                        &                      & LIO & 0.025 & 0.017 & 0.031 & 0.016 & 0.013 & 0.024 \\
\midrule

% ===================== FARM =====================
\multirow{4}{*}{\texttt{farm}}
 & \multirow{2}{*}{2fast2lamaa} & \multirow{2}{*}{LIO} & OG  & 0.059 & 0.045 & 0.122 & 0.121 & 0.050 & 0.038 \\
 &                        &                      & LIO & 0.063 & 0.050 & 0.126 & 0.119 & 0.046 & 0.040 \\
\cmidrule(lr){2-10}
 & \multirow{2}{*}{LTR}  & \multirow{2}{*}{LIO} & OG  & 0.253 & 0.040 & 0.070 & 0.073 & 0.048 & 0.057 \\
 &                        &                      & LIO & 0.405 & 0.037 & 0.071 & 0.065 & 0.032 & 0.043 \\
\midrule

% ===================== FREEWAY SOUTH =====================
\multirow{4}{*}{\texttt{freeway south}}
 & \multirow{2}{*}{2fast2lamaa} & \multirow{2}{*}{LIO} & OG  & 0.064 & 0.030 & 0.065 & 0.052 & 0.026 & 0.032 \\
 &                        &                      & LIO & 0.049 & 0.034 & 0.067 & 0.052 & 0.026 & 0.037 \\
\cmidrule(lr){2-10}
 & \multirow{2}{*}{LTR}  & \multirow{2}{*}{LIO} & OG  & \xmark & \xmark & \xmark & \xmark & \xmark & \xmark \\
 &                        &                      & LIO & 0.052 & 0.030 & 0.055 & 0.053 & 0.023 & 0.042 \\
\bottomrule

\end{tabularx}
\end{table*}

%% file: tables/localization_analysis/localization_cpu_load.tex
\begin{table*}
    \centering
\caption{CPU load analysis for mapping and localization tasks with 2Fast-2Lamaa and LTR on the Boreas RT dataset. The CPU load is expressed as a percentage of the total CPU capacity. Although they are not identical, the two CPUs have comparable computational power for multi-threaded operations.}
\begin{tabularx}{\linewidth}{cXcccXccc}
\toprule
\multirow{2}{*}{\shortstack[l]{\textbf{Mapping / localization} \\ \textbf{configuration}}}  &  & \multicolumn{3}{c}{\textbf{Mapping sequences} (CPU [\%])} & & \multicolumn{3}{c}{\textbf{Localization sequences} (CPU [\%])} \\
\cmidrule(lr){3-5} \cmidrule(lr){7-9}
 & & Undistortion & Mapping & Total & & Undistortion & Reg. to map & Total \\
 \midrule
\textbf{2Fast-2Lamaa} \scriptsize (Intel i7-1370P, \SI{32}{\giga\byte}) \\
\textbf{LIO map / LIO odom} & & 1.96 & 1.14 & 3.10 & & 1.95 & 0.83 & 2.78 \\
\textbf{LIO map / OG odom} & & 1.80 & 1.06 & 2.86 & & 0.97 & 0.73 & 1.70 \\
\textbf{OG map / OG odom} & & 0.94 & 0.33 & 1.27 & & 1.01 & 0.91 & 1.92 \\
\midrule
\textbf{LTR} \scriptsize(Intel Xeon E5-2698 v4, \SI{256}{\giga\byte}) \\
\textbf{LIO map / LIO odom} & & 15.16 & 0.00$^*$ & 15.16 & & 15.77 & 7.55 & 23.32 \\
\textbf{LIO map / OG odom} & & 15.35 & 0.00$^*$ & 15.35 & & 4.75 & 7.58 & 12.33 \\
\textbf{OG map / OG odom} & & 5.33 & 0.00$^*$ & 5.33 & & 5.68 & 9.12 & 14.80 \\
\bottomrule
\multicolumn{9}{l}{$^*$ in LTR, the ``mapping'' (the construction of the topometric graph of submaps) is directly performed in the odometry process.}
\end{tabularx}
\label{tab:localization_cpu_load}
\end{table*}

%% file: tables/localization_analysis/gyroscope_ablation.tex
%% GYROSCOPE ABLATION
\begin{table*}[!t]
\centering
\caption{Summary of $SE(3)$ longitudinal, lateral, and yaw RMSE localization errors averaged per route type, ablating gyroscope quality with LIO map and OG odometry. The Ouster gyroscope is used without bias estimation (worst case for the OG odometry). Sequences that fail to achieve longitudinal \& lateral accuracy below 3 $\si{\meter}$ are marked with an \xmark.}
\label{tab:se3_loc_gyro}
\begin{tabularx}{\linewidth}{@{}L C c c c *{6}{Y}@{}}
\toprule
\textbf{Seq. type} & \textbf{Method} & \textbf{Map} & \textbf{Loc.} & \textbf{Gyro} & \textbf{Long.} & \textbf{Lat.} & \textbf{Vert.} & \textbf{Roll} & \textbf{Pitch} & \textbf{Yaw} \\
\midrule

% ===================== SUBURBS =====================
\multirow{2}{*}{\texttt{suburbs}}
 & \multirow{2}{*}{2fast2lamaa} & \multirow{2}{*}{LIO} & \multirow{2}{*}{OG} & ouster    & 0.023 & 0.021 & 0.133 & 0.061 & 0.091 & 0.030 \\
 &                        &                      &                     & DMU  & 0.024 & 0.023 & 0.133 & 0.058 & 0.037 & 0.025 \\
\midrule

% ===================== REGIONAL NORTH =====================
\multirow{2}{*}{\texttt{regional north}}
 & \multirow{2}{*}{2fast2lamaa} & \multirow{2}{*}{LIO} & \multirow{2}{*}{OG} & ouster    & 0.028 & 0.023 & 0.025 & 0.035 & 0.076 & 0.027 \\
 &                        &                      &                     & DMU  & 0.026 & 0.022 & 0.024 & 0.031 & 0.022 & 0.027 \\
\midrule

% ===================== REGIONAL SOUTH =====================
\multirow{2}{*}{\texttt{regional south}}
 & \multirow{2}{*}{2fast2lamaa} & \multirow{2}{*}{LIO} & \multirow{2}{*}{OG} & ouster    & 0.026 & 0.023 & 0.039 & 0.034 & 0.080 & 0.027 \\
 &                        &                      &                     & DMU  & 0.029 & 0.024 & 0.036 & 0.028 & 0.021 & 0.023 \\
\midrule

% ===================== TUNNEL NORTH =====================
\multirow{2}{*}{\texttt{tunnel north}}
 & \multirow{2}{*}{2fast2lamaa} & \multirow{2}{*}{LIO} & \multirow{2}{*}{OG} & ouster    & 0.172 & 0.024 & 0.040 & 0.084 & 0.073 & 0.029 \\
 &                        &                      &                     & DMU  & 0.335 & 0.023 & 0.040 & 0.096 & 0.022 & 0.025 \\
\midrule

% ===================== TUNNEL SOUTH =====================
\multirow{2}{*}{\texttt{tunnel south}}
 & \multirow{2}{*}{2fast2lamaa} & \multirow{2}{*}{LIO} & \multirow{2}{*}{OG} & ouster    & 0.558 & 0.031 & 0.042 & 0.095 & 0.082 & 0.026 \\
 &                        &                      &                     & DMU  & 0.595 & 0.032 & 0.042 & 0.088 & 0.030 & 0.026 \\
\midrule

% ===================== SKYWAY =====================
\multirow{2}{*}{\texttt{skyway}}
 & \multirow{2}{*}{2fast2lamaa} & \multirow{2}{*}{LIO} & \multirow{2}{*}{OG} & ouster    & 0.053 & 0.026 & 0.038 & 0.052 & 0.074 & 0.031 \\
 &                        &                      &                     & DMU  & 0.052 & 0.027 & 0.037 & 0.049 & 0.027 & 0.028 \\
\midrule

% ===================== INDUSTRIAL =====================
\multirow{2}{*}{\texttt{industrial}}
 & \multirow{2}{*}{2fast2lamaa} & \multirow{2}{*}{LIO} & \multirow{2}{*}{OG} & ouster    & 0.019 & 0.019 & 0.031 & 0.053 & 0.082 & 0.033 \\
 &                        &                      &                     & DMU  & 0.022 & 0.020 & 0.031 & 0.049 & 0.037 & 0.029 \\
\midrule

% ===================== FARM =====================
\multirow{2}{*}{\texttt{farm}}
 & \multirow{2}{*}{2fast2lamaa} & \multirow{2}{*}{LIO} & \multirow{2}{*}{OG} & ouster    & 0.060 & 0.045 & 0.123 & 0.123 & 0.097 & 0.054 \\
 &                        &                      &                     & DMU  & 0.059 & 0.045 & 0.122 & 0.121 & 0.050 & 0.038 \\
\midrule

% ===================== FREEWAY SOUTH =====================
\multirow{2}{*}{\texttt{freeway south}}
 & \multirow{2}{*}{2fast2lamaa} & \multirow{2}{*}{LIO} & \multirow{2}{*}{OG} & ouster    & 0.060 & 0.030 & 0.066 & 0.053 & 0.073 & 0.033 \\
 &                        &                      &                     & DMU  & 0.064 & 0.030 & 0.065 & 0.052 & 0.026 & 0.032 \\
\bottomrule

\end{tabularx}
\end{table*}

%% file: tables/localization_analysis/mapping_ablation.tex
%% MAPPING ABLATION
\begin{table*}[!t]
\centering
\renewcommand{\arraystretch}{0.92}
\caption{Summary of $SE(3)$ longitudinal, lateral, and yaw RMSE localization errors averaged per route type, ablating mapping technique. Sequences that fail to achieve longitudinal \& lateral accuracy below 3 $\si{\meter}$ are marked with an \xmark. \textbf{Succ.} column reports the number of successful sequences per route.}
\label{tab:se3_loc_map_ablation}
\begin{tabularx}{\linewidth}{@{}L C c c *{7}{Y}@{}}
\toprule
\textbf{Seq. type} & \textbf{Method} & \textbf{Map} & \textbf{Loc.} & \textbf{Succ.} & \textbf{Long.} & \textbf{Lat.} & \textbf{Vert.} & \textbf{Roll} & \textbf{Pitch} & \textbf{Yaw} \\
\midrule

% ===================== SUBURBS =====================
\multirow{5}{*}{\texttt{suburbs}}
 & \multirow{2}{*}{2fast2lamaa} & OG  & \multirow{2}{*}{OG} & 9/9 & 0.035 & 0.028 & 0.162 & 0.067 & 0.075 & 0.032 \\
 &                        & LIO &                     & 9/9 & 0.024 & 0.023 & 0.133 & 0.058 & 0.037 & 0.025 \\
\cmidrule(lr){2-11}
 & \multirow{3}{*}{LTR}  & GT  & \multirow{3}{*}{OG} & 8/9 & 0.024 & 0.038 & 0.110 & 0.115 & 0.059 & 0.043 \\
 &                        & OG  &                     & 9/9 & 0.027 & 0.050 & 0.125 & 0.140 & 0.064 & 0.050 \\
 &                        & LIO &                     & 9/9 & 0.101 & 0.067 & 0.120 & 0.123 & 0.068 & 0.055 \\
\midrule

% ===================== REGIONAL NORTH =====================
\multirow{5}{*}{\texttt{regional north}}
 & \multirow{2}{*}{2fast2lamaa} & OG  & \multirow{2}{*}{OG} & 2/2 & 0.033 & 0.033 & 0.045 & 0.037 & 0.063 & 0.038 \\
 &                        & LIO &                     & 2/2 & 0.026 & 0.022 & 0.024 & 0.031 & 0.022 & 0.027 \\
\cmidrule(lr){2-11}
 & \multirow{3}{*}{LTR}  & GT  & \multirow{3}{*}{OG} & 2/2 & 0.024 & 0.018 & 0.021 & 0.025 & 0.024 & 0.028 \\
 &                        & OG  &                     & 2/2 & 0.029 & 0.030 & 0.023 & 0.060 & 0.029 & 0.038 \\
 &                        & LIO &                     & 2/2 & 0.064 & 0.019 & 0.022 & 0.028 & 0.020 & 0.028 \\
\midrule

% ===================== REGIONAL SOUTH =====================
\multirow{5}{*}{\texttt{regional south}}
 & \multirow{2}{*}{2fast2lamaa} & OG  & \multirow{2}{*}{OG} & 2/2 & 0.025 & 0.026 & 0.049 & 0.033 & 0.071 & 0.031 \\
 &                        & LIO &                     & 2/2 & 0.029 & 0.024 & 0.036 & 0.028 & 0.021 & 0.023 \\
\cmidrule(lr){2-11}
 & \multirow{3}{*}{LTR}  & GT  & \multirow{3}{*}{OG} & 2/2 & 0.025 & 0.023 & 0.035 & 0.026 & 0.024 & 0.029 \\
 &                        & OG  &                     & 2/2 & 0.027 & 0.024 & 0.036 & 0.028 & 0.024 & 0.028 \\
 &                        & LIO &                     & 2/2 & 0.059 & 0.021 & 0.034 & 0.027 & 0.021 & 0.030 \\
\midrule

% ===================== TUNNEL NORTH =====================
\multirow{5}{*}{\texttt{tunnel north}}
 & \multirow{2}{*}{2fast2lamaa} & OG  & \multirow{2}{*}{OG} & 4/4 & 0.058 & 0.037 & 0.077 & 0.151 & 0.139 & 0.038 \\
 &                        & LIO &                     & 4/4 & 0.335 & 0.023 & 0.040 & 0.096 & 0.022 & 0.025 \\
\cmidrule(lr){2-11}
 & \multirow{3}{*}{LTR}  & GT  & \multirow{3}{*}{OG} & 4/4 & 0.092 & 0.023 & 0.042 & 0.032 & 0.048 & 0.058 \\
 &                        & OG  &                     & 4/4 & 2.070 & 0.078 & 0.052 & 0.040 & 0.029 & 0.045 \\
 &                        & LIO &                     & 0/4 & \xmark & \xmark & \xmark & \xmark & \xmark & \xmark \\
\midrule

% ===================== TUNNEL SOUTH =====================
\multirow{5}{*}{\texttt{tunnel south}}
 & \multirow{2}{*}{2fast2lamaa} & OG  & \multirow{2}{*}{OG} & 4/4 & 0.034 & 0.037 & 0.069 & 0.131 & 0.143 & 0.044 \\
 &                        & LIO &                     & 4/4 & 0.595 & 0.032 & 0.042 & 0.088 & 0.030 & 0.026 \\
\cmidrule(lr){2-11}
 & \multirow{3}{*}{LTR}  & GT  & \multirow{3}{*}{OG} & 4/4 & 0.060 & 0.042 & 0.043 & 0.039 & 0.065 & 0.064 \\
 &                        & OG  &                     & 4/4 & 0.059 & 0.046 & 0.092 & 0.057 & 0.067 & 0.062 \\
 &                        & LIO &                     & 0/4 & \xmark & \xmark & \xmark & \xmark & \xmark & \xmark \\
\midrule

% ===================== SKYWAY =====================
\multirow{5}{*}{\texttt{skyway}}
 & \multirow{2}{*}{2fast2lamaa} & OG  & \multirow{2}{*}{OG} & 4/4 & 0.039 & 0.030 & 0.067 & 0.082 & 0.137 & 0.045 \\
 &                        & LIO &                     & 4/4 & 0.052 & 0.027 & 0.037 & 0.049 & 0.027 & 0.028 \\
\cmidrule(lr){2-11}
 & \multirow{3}{*}{LTR}  & GT  & \multirow{3}{*}{OG} & 0/4 & \xmark & \xmark & \xmark & \xmark & \xmark & \xmark \\
 &                        & OG  &                     & 0/4 & \xmark & \xmark & \xmark & \xmark & \xmark & \xmark \\
 &                        & LIO &                     & 0/4 & \xmark & \xmark & \xmark & \xmark & \xmark & \xmark \\
\midrule

% ===================== INDUSTRIAL =====================
\multirow{5}{*}{\texttt{industrial}}
 & \multirow{2}{*}{2fast2lamaa} & OG  & \multirow{2}{*}{OG} & 4/4 & 0.035 & 0.049 & 0.059 & 0.061 & 0.100 & 0.034 \\
 &                        & LIO &                     & 4/4 & 0.022 & 0.020 & 0.031 & 0.049 & 0.037 & 0.029 \\
\cmidrule(lr){2-11}
 & \multirow{3}{*}{LTR}  & GT  & \multirow{3}{*}{OG} & 4/4 & 0.020 & 0.017 & 0.031 & 0.064 & 0.035 & 0.030 \\
 &                        & OG  &                     & 4/4 & 0.042 & 0.085 & 0.038 & 0.182 & 0.089 & 0.086 \\
 &                        & LIO &                     & 4/4 & 0.049 & 0.019 & 0.031 & 0.065 & 0.042 & 0.030 \\
\midrule

% ===================== FARM =====================
\multirow{5}{*}{\texttt{farm}}
 & \multirow{2}{*}{2fast2lamaa} & OG  & \multirow{2}{*}{OG} & 9/9 & 0.063 & 0.046 & 0.129 & 0.137 & 0.107 & 0.045 \\
 &                        & LIO &                     & 9/9 & 0.059 & 0.045 & 0.122 & 0.121 & 0.050 & 0.038 \\
\cmidrule(lr){2-11}
 & \multirow{3}{*}{LTR}  & GT  & \multirow{3}{*}{OG} & 9/9 & 0.058 & 0.035 & 0.071 & 0.066 & 0.035 & 0.054 \\
 &                        & OG  &                     & 2/9 & 0.553 & 0.071 & 0.070 & 0.029 & 0.029 & 0.055 \\
 &                        & LIO &                     & 9/9 & 0.253 & 0.040 & 0.070 & 0.073 & 0.048 & 0.057 \\
\midrule

% ===================== FREEWAY SOUTH =====================
\multirow{5}{*}{\texttt{freeway south}}
 & \multirow{2}{*}{2fast2lamaa} & OG  & \multirow{2}{*}{OG} & 1/1 & 0.052 & 0.031 & 0.074 & 0.060 & 0.061 & 0.049 \\
 &                        & LIO &                     & 1/1 & 0.064 & 0.030 & 0.065 & 0.052 & 0.026 & 0.032 \\
\cmidrule(lr){2-11}
 & \multirow{3}{*}{LTR}  & GT  & \multirow{3}{*}{OG} & 1/1 & 0.081 & 0.029 & 0.058 & 0.074 & 0.037 & 0.047 \\
 &                        & OG  &                     & 1/1 & 0.071 & 0.037 & 0.059 & 0.074 & 0.035 & 0.050 \\
 &                        & LIO &                     & 0/1 & \xmark & \xmark & \xmark & \xmark & \xmark & \xmark \\
\bottomrule

\end{tabularx}
\end{table*}

%% file: tables/localization_analysis/prior_factor_ablation.tex
%% PRIOR FACTOR ABLATION
\begin{table*}[!t]
\centering
\caption{Summary of $SE(3)$ longitudinal, lateral, and yaw RMSE localization errors averaged per route type, ablating the prior factor with GT map and OG odometry. Sequences that fail to achieve longitudinal \& lateral accuracy below 3 $\si{\meter}$ are marked with an \xmark. \textbf{Succ.} column reports the number of successful sequences per route.}
\label{tab:se3_loc_prior_ablation}
\begin{tabularx}{\linewidth}{@{}L c c c c *{7}{Y}@{}}
\toprule
\textbf{Seq. type} & \textbf{Method} & \textbf{Map} & \textbf{Loc.} & \textbf{Prior} & \textbf{Succ.} & \textbf{Long.} & \textbf{Lat.} & \textbf{Vert.} & \textbf{Roll} & \textbf{Pitch} & \textbf{Yaw} \\
\midrule

% ===================== SUBURBS =====================
\multirow{2}{*}{\texttt{suburbs}}
 & \multirow{2}{*}{LTR} & \multirow{2}{*}{GT} & \multirow{2}{*}{OG} & off & 9/9 & 0.026 & 0.048 & 0.125 & 0.139 & 0.063 & 0.048 \\
 &                       &                     &                     & on  & 8/9 & 0.024 & 0.038 & 0.110 & 0.115 & 0.059 & 0.043 \\
\midrule

% ===================== REGIONAL NORTH =====================
\multirow{2}{*}{\texttt{regional north}}
 & \multirow{2}{*}{LTR} & \multirow{2}{*}{GT} & \multirow{2}{*}{OG} & off & 2/2 & 0.029 & 0.030 & 0.023 & 0.060 & 0.029 & 0.038 \\
 &                       &                     &                     & on  & 2/2 & 0.024 & 0.018 & 0.021 & 0.025 & 0.024 & 0.028 \\
\midrule

% ===================== REGIONAL SOUTH =====================
\multirow{2}{*}{\texttt{regional south}}
 & \multirow{2}{*}{LTR} & \multirow{2}{*}{GT} & \multirow{2}{*}{OG} & off & 2/2 & 0.027 & 0.024 & 0.036 & 0.028 & 0.024 & 0.028 \\
 &                       &                     &                     & on  & 2/2 & 0.025 & 0.023 & 0.035 & 0.026 & 0.024 & 0.029 \\
\midrule

% ===================== TUNNEL NORTH =====================
\multirow{2}{*}{\texttt{tunnel north}}
 & \multirow{2}{*}{LTR} & \multirow{2}{*}{GT} & \multirow{2}{*}{OG} & off & 4/4 & 2.052 & 0.078 & 0.052 & 0.040 & 0.029 & 0.046 \\
 &                       &                     &                     & on  & 4/4 & 0.092 & 0.023 & 0.042 & 0.032 & 0.048 & 0.058 \\
\midrule

% ===================== TUNNEL SOUTH =====================
\multirow{2}{*}{\texttt{tunnel south}}
 & \multirow{2}{*}{LTR} & \multirow{2}{*}{GT} & \multirow{2}{*}{OG} & off & 2/4 & 2.103 & 0.107 & 0.038 & 0.048 & 0.088 & 0.118 \\
 &                       &                     &                     & on  & 4/4 & 0.060 & 0.042 & 0.043 & 0.039 & 0.065 & 0.064 \\
\midrule

% ===================== SKYWAY =====================
\multirow{2}{*}{\texttt{skyway}}
 & \multirow{2}{*}{LTR} & \multirow{2}{*}{GT} & \multirow{2}{*}{OG} & off & 0/4 & \xmark & \xmark & \xmark & \xmark & \xmark & \xmark \\
 &                       &                     &                     & on  & 0/4 & \xmark & \xmark & \xmark & \xmark & \xmark & \xmark \\
\midrule

% ===================== INDUSTRIAL =====================
\multirow{2}{*}{\texttt{industrial}}
 & \multirow{2}{*}{LTR} & \multirow{2}{*}{GT} & \multirow{2}{*}{OG} & off & 4/4 & 0.042 & 0.085 & 0.037 & 0.176 & 0.087 & 0.086 \\
 &                       &                     &                     & on  & 4/4 & 0.020 & 0.017 & 0.031 & 0.064 & 0.035 & 0.030 \\
\midrule

% ===================== FARM =====================
\multirow{2}{*}{\texttt{farm}}
 & \multirow{2}{*}{LTR} & \multirow{2}{*}{GT} & \multirow{2}{*}{OG} & off & 2/9 & 0.553 & 0.057 & 0.070 & 0.026 & 0.029 & 0.051 \\
 &                       &                     &                     & on  & 9/9 & 0.058 & 0.035 & 0.071 & 0.066 & 0.035 & 0.054 \\
\midrule

% ===================== FREEWAY SOUTH =====================
\multirow{2}{*}{\texttt{freeway south}}
 & \multirow{2}{*}{LTR} & \multirow{2}{*}{GT} & \multirow{2}{*}{OG} & off & 1/1 & 0.062 & 0.038 & 0.059 & 0.074 & 0.035 & 0.050 \\
 &                       &                     &                     & on  & 1/1 & 0.081 & 0.029 & 0.058 & 0.074 & 0.037 & 0.047 \\
\bottomrule

\end{tabularx}
\end{table*}

%% file: tables/localization_analysis/campus_slip.tex
\begin{table*}[!t]
\centering
\caption{Summary of $SE(3)$ longitudinal, lateral, and yaw RMSE localization errors on the \texttt{campus} and \texttt{campus drift} sequences, split between slip and non-slip conditions, with \ac{og} and \ac{oga} odometry. Sequences that fail to achieve longitudinal \& lateral accuracy below 3 $\si{\meter}$ are marked with an \xmark. The \textbf{Succ.} column reports the number of successful localizations over total runs.}
\label{tab:se3_loc_campus}
\begin{tabularx}{\linewidth}{@{}C C c c c *{7}{Y}@{}}
\toprule
\textbf{Route} & \textbf{Method} & \textbf{Map} & \textbf{Loc.} & \textbf{Detail} & \textbf{Succ.} & \textbf{Long.} & \textbf{Lat.} & \textbf{Vert.} & \textbf{Roll} & \textbf{Pitch} & \textbf{Yaw} \\
\midrule

% ===================== CAMPUS =====================
\multirow{6}{*}{\texttt{campus}}
 & \multirow{4}{*}{2fast2lamaa} & \multirow{4}{*}{LIO} & \multirow{2}{*}{OG} &    KF   & 4/4 &  0.029  &  0.026   &  0.044  &  0.052  &  0.036  &  0.025  \\
 &                               &                      &                     & no KF  &  4/4 & 0.029  &  0.025  &  0.043  & 0.052  &  0.036  &  0.024  \\
\cmidrule(lr){4-12}
 &  &  & \multirow{2}{*}{OGA} & KF & 4/4 & 0.028 & 0.028 & 0.044 & 0.052 & 0.035 & 0.027 \\
 &  &  & & no KF & 4/4 & 0.028 & 0.029 & 0.044 & 0.052 & 0.033 & 0.026 \\
\cmidrule(lr){2-12}
 & \multirow{2}{*}{LTR}         & \multirow{2}{*}{GT}  & \multirow{2}{*}{OG} & prior on & 4/4 & 0.022 & 0.023 & 0.042 & 0.029 & 0.031 & 0.024 \\
 &                               &                      &                     & prior off & 4/4 & 0.024 & 0.025 & 0.042 & 0.033 & 0.033 & 0.025 \\
\midrule

% ===================== CAMPUS DRIFT =====================
\multirow{6}{*}{\shortstack[l]{\texttt{campus}\\\texttt{drift}}}
 & \multirow{4}{*}{2fast2lamaa} & \multirow{4}{*}{LIO} & \multirow{2}{*}{OG} &    KF  & 4/4   &  0.046  &  0.039 &  0.025  &  0.068  &  0.042  &  0.040  \\
 &                               &                      &                     & no KF  & 4/4  &   0.033  &  0.027  & 0.023 &  0.066  & 0.038   &  0.037  \\
\cmidrule(lr){4-12}
 &  &  & \multirow{2}{*}{OGA} & KF & 4/4 & 0.028 & 0.037 & 0.024 & 0.068 & 0.040 & 0.038 \\
 &  &  & & no KF & 4/4 & 0.024 & 0.025 & 0.022 & 0.067 & 0.038 & 0.035 \\
\cmidrule(lr){2-12}
 & \multirow{2}{*}{LTR}         & \multirow{2}{*}{GT}  & \multirow{2}{*}{OG} & prior on & 3/4 & 0.623 & 0.540 & 0.034 & 0.079 & 0.084 & 0.108 \\
 &                               &                      &                     & prior off & 4/4 & 0.019 & 0.028 & 0.023 & 0.047 & 0.024 & 0.035 \\
\bottomrule

\end{tabularx}
\end{table*}

%% file: sections/discussion.tex
This section summarizes the main lessons learned from our analysis and discusses their practical implications, as well as the limitations of this study.

\subsection{Wheel odometry is not inaccurate}
The common belief that wheel odometry is inaccurate does not hold for modern automotive platforms in nominal driving conditions.
Over the \SI{643}{\km} of Boreas RT, \ac{og} odometry displays an average relative translation error of \SI{0.39}{\percent}, without any failure, and outperforms several \ac{sota} lidar(-inertial) frameworks.
More importantly, its accuracy is consistent across environments: it does not depend on the geometry of the surroundings, on the presence of dynamic objects, or on the weather conditions affecting exteroceptive sensors.
The best lidar-inertial methods remain more accurate in feature-rich environments, but \ac{og} odometry provides this level of accuracy for a negligible computational cost, with sensors that are already present on most commercial vehicles.
Similarly to~\cite{legentil2025dowe}, we believe that wheel-based odometry should be a standard baseline when benchmarking odometry for ground vehicles, and that more datasets should provide wheel-encoder data.

\subsection{Calibration matters, but it is not a burden}
The accuracy of \ac{og} odometry relies on the calibration of the wheel scale and of the encoder-gyroscope rotation.
Our experiments show that a single calibration sequence is sufficient for all the route types, and that a calibration performed four years earlier still provides competitive results.
However, they also reveal that the rigid encoder-gyroscope model is only an approximation: the payload of the vehicle changes the pitch of its body through the suspension, and the body roll in sharp turns increases the rotation error.
For SE(3) odometry, these effects are first-order.
In practice, the calibration should thus be performed in a configuration representative of the operations, or, better, continuously estimated online.
As GNSS receivers are available on any modern vehicle, the online calibration of the encoder-gyroscope extrinsics with sparse GNSS measurements~\cite{song2026online} appears as a simple and effective mitigation that does not require a high-end GNSS/INS solution.
Modelling the motion of the vehicle's body with respect to the wheels (e.g., suspension) is another avenue for improvement.

\subsection{Gyroscopes: three axes, and bias estimation}
Two lessons emerge from the gyroscope ablations.
First, full SE(3) integration is required: ignoring the pitch and roll angular velocities increases the error by a factor of about four, even on routes commonly considered flat.
Second, the quality of the gyroscope matters less than expected.
Consumer-grade \ac{mems} gyroscopes, including one exposed to temperature variations, only slightly degrade the odometry, provided that the biases are estimated whenever the vehicle stops.
In our data, there is no apparent correlation between the error and the time between stops, which ranges from less than two minutes to more than twenty minutes.
Without bias estimation, however, the odometry drifts by \SIrange{8}{30}{\percent}, which makes this simple zero-velocity update a critical component of the pipeline for odometry-only operations.

\subsection{Localization does not need lidar odometry}
Perhaps the most important practical lesson of this work is that lidar odometry is not needed for accurate lidar localization.
With 2Fast-2Lamaa, replacing the lidar-inertial odometry with \ac{og} odometry does not degrade the localization accuracy, and the lateral error stays within a few centimetres on all the route types.
Even in the worst-case scenario of a low-cost gyroscope without bias estimation, for which the odometry alone drifts by up to \SI{30}{\percent}, the localization accuracy is virtually unchanged: the odometry only needs to be locally accurate between two consecutive registrations.
Moreover, the maps themselves can be built with \ac{og} odometry as in~\cite{marshall2008autonomous}, which even improves the localization accuracy in weakly structured environments such as the \texttt{tunnel} route, where lidar-based mapping is challenged.
Thus, a lidar localization pipeline can process the lidar data only for map registration, which significantly reduces its computational load.
With 2Fast-2Lamaa, the total CPU load is reduced by around \SI{40}{\percent} during localization and by almost \SI{60}{\percent} during mapping (Table~\ref{tab:localization_cpu_load}), freeing computational resources for the other components of the autonomy stack, or enabling the use of lower-power hardware.

The \ac{ltr} experiments add a nuance to this lesson: when the odometry is used as a prior, the maps and the localization should rely on consistent sources of odometry.
Mixing lidar-odometry-based maps with an \ac{og}-based prior leads to larger longitudinal errors than using the same odometry for both phases.

\subsection{The odometry prior is a double-edged sword}
Our results highlight a trade-off in the use of the odometry within the map registration.
In geometrically degenerate environments, such as the \texttt{tunnel} or the \texttt{farm} route, the odometry prior is critical to constrain the directions that the lidar data cannot observe.
However, under strong wheel slip, the same prior pulls the registration away from the correct solution and leads to localization failures, while the registration without prior remains accurate.
Keyframing, which trusts the odometry between registrations, is a milder version of the same trade-off: it reduces the computational load in nominal conditions, but leads to transient errors of up to about one metre during strong slip (about one centimetre in terms of \ac{rmse}), which are reduced by registering every scan.
These observations call for an adaptive use of the odometry: weighting the prior according to the localizability of the registration problem~\cite{tuna2024xicp} or to the consistency between odometry and registration~\cite{guadagnino2025kinematic}, and triggering more frequent registrations when slip is likely.
Slip detection from proprioceptive data~\cite{kilic2021slip,nourizadeh2023situ} would be a natural complement to \ac{og} odometry.
\Ac{oga} odometry is a first step in this direction: by fusing the accelerometer with the encoder through a robust loss, it down-weights the slipping wheel and reduces the odometry error on the \texttt{campus drift} sequences from \SI{1.18}{\percent} to \SI{0.41}{\percent}, while remaining as accurate as \ac{og} odometry updates in nominal conditions.
In 2Fast-2Lamaa, it removes most of the slip-induced localization errors, so that keyframing can be kept under strong slip.
It is worth noting that, in our data, normal driving on snow-covered roads did not generate enough slip to significantly degrade \ac{og} odometry: strong slip remains an edge case for road vehicles, but one that a safe autonomous system must handle.

\subsection{Limitations}
This study has several limitations.
First, the wheel encoder of the Boreas and Boreas RT platform is used in the generation of the ground-truth, which can slightly favour \ac{og} odometry.
The self-collected \texttt{campus} sequences, whose ground-truth is generated without the encoder, confirm the accuracy of \ac{og} odometry in nominal conditions, but over a much smaller amount of data.
Second, all the data was collected with standard vehicles with the encoder on a rear wheel; the conclusions might differ for other platforms (e.g., trucks or vehicles with heavier and more variable payloads).
Third, the induced slip was only generated on a campus route at relatively low speed; other slip-inducing conditions, such as black ice or aquaplaning at highway speeds, were not tested.
Fourth, the parameters of \ac{oga} odometry were tuned on the \texttt{campus} and \texttt{campus drift} sequences, which are also used for its evaluation, and its along-track loss scale was chosen after observing failures on two \texttt{farm} sequences of Boreas RT; an evaluation on independent data with slip remains to be done.
Finally, our analysis focuses on paved and gravel roads: off-road robots operating on deformable terrain experience much more frequent and severe slip, and they remain a domain where exteroceptive odometry is likely indispensable.

%% file: sections/conclusion.tex
In this field report, we have analyzed the performance of \ac{og} odometry, the direct SE(3) integration of a single wheel encoder and a three-axis gyroscope, for autonomous driving.
Using more than \SI{1000}{\km} of automotive data across diverse environments, seasons, and weather conditions, we have shown that, given a simple calibration, \ac{og} odometry reaches levels of accuracy close to \ac{sota} lidar-inertial odometry, is robust to geometrically degenerate environments, and tolerates low-cost gyroscopes as long as their biases are estimated when the vehicle stops.
Integrated in two lidar localization pipelines, \ac{og} odometry can replace lidar odometry without significant loss of accuracy, both for localization and for map building, thus limiting the processing of the lidar data to the map registration.
By purposely violating the no-slip assumption on snow-covered roads, we have also shown that strong slip significantly degrades the odometry, and that its impact on localization depends on how the odometry is used: as a prior, it can lead to localization failures, while frequent registrations without prior keep the localization accurate.
Fusing the encoder with the accelerometer in \ac{oga} odometry largely removes the impact of slip on the odometry and on the localization, at a small computational cost.

Wheel-based odometry is neither a thing of the past nor unreliable.
For autonomous driving, it provides a simple, efficient, and accurate source of ego-motion that is complementary to exteroceptive sensing.
Our future work includes the explicit detection of wheel slip from proprioceptive data, the adaptive use of \ac{og} in map registration, and the online calibration of the encoder-gyroscope extrinsics using sparse GNSS measurements.

%% file: appendix.tex
% Per-sequence tables are in one-column mode (longtables).
\onecolumn
\appendix
\section{Appendix}

This appendix provides the per-sequence localization results that are summarized per route type in Section~\ref{sec:loc_analysis}.
For each route, the mapping sequence and the localization sequences are identified by their recording date and time.
The bold rows correspond to the per-route averages over the successful runs.

\subsection{2Fast-2Lamaa with OG odometry}
\label{app:2f2l_seq}
Table~\ref{tab:se3_2f2l_full} reports the per-sequence localization errors of 2Fast-2Lamaa with \ac{og} odometry in maps built with its lidar-inertial odometry (LIO map / OG odometry configuration of Table~\ref{tab:se3_loc_comparison}).
All the runs are successful, and the lateral error remains below \SI{6}{\cm} for every sequence.
The variations within each route are mostly explained by changes in the environment between the mapping and the localization sequences.
On the \texttt{suburbs} route, the sequences collected in February 2025 display a larger vertical error (around \SI{0.2}{\m} vs.\ less than \SI{0.05}{\m}) due to the large snowbanks that were not present at the time of mapping (December 2024).
Similarly, the \texttt{farm} sequences collected in August 2025, about a month after the mapping sequence, display larger vertical and roll errors due to the growth of the vegetation in the fields.
In the tunnel, the longitudinal error varies significantly between sequences (from \SI{0.18}{\m} to \SI{0.85}{\m}), as the registration is weakly constrained along the driving direction (see Figure~\ref{fig:tunnel_errors}).

\input{tables/appendix/2F2L_seq_res}

\subsection{LTR with GT map and OG odometry}
\label{app:vtr_seq}
Table~\ref{tab:se3_ltr_gt_og_full} reports the per-sequence localization errors of \ac{ltr} with \ac{og} odometry (with odometry prior) in maps built from the ground-truth trajectory (GT map / OG odometry configuration of Tables~\ref{tab:se3_loc_map_ablation} and~\ref{tab:se3_loc_prior_ablation}).
This configuration isolates the impact of the odometry on the localization from the quality of the map.
Apart from the \texttt{skyway} route, where none of the runs succeeds, only one \texttt{suburbs} sequence fails.
As for 2Fast-2Lamaa, the \texttt{suburbs} sequences collected in February 2025 and the \texttt{farm} sequences collected in August 2025 display larger vertical and roll errors due to the changes in the environment (snowbanks and vegetation, respectively).

\input{tables/appendix/VTR_seq_res}

\twocolumn

%% file: tables/appendix/2F2L_seq_res.tex
% \onecolumn % moved to appendix.tex
\footnotesize
\makeatletter
\def\LT@makecaption#1#2#3{%
  \LT@mcol\LT@cols c{\hbox to\z@{\hss\parbox[t]\LTcapwidth{%
    \textcolor{tmlcncolor}{\tablecapnumfont#1{#2}.}\space{\tablecapfont#3}\par\vspace{\belowcaptionskip}%
  }\hss}}}
\makeatother
\setlength{\LTcapwidth}{\linewidth}
\begin{longtable}{@{}p{0.13\linewidth} p{0.13\linewidth} p{0.13\linewidth} *{6}{>{\centering\arraybackslash}p{0.065\linewidth}}@{}}
\caption{Per-sequence $SE(3)$ localization RMSE errors for 2Fast-2Lamaa with LIO map and OG odometry. Longitudinal, lateral, and vertical errors are in metres, roll, pitch, and yaw errors in degrees.}
\label{tab:se3_2f2l_full}\\
\toprule
\textbf{Route} & \textbf{Mapping ID} & \textbf{Loc. ID} & \textbf{Long.} & \textbf{Lat.} & \textbf{Vert.} & \textbf{Roll} & \textbf{Pitch} & \textbf{Yaw} \\
\midrule
\endfirsthead
\toprule
\textbf{Route} & \textbf{Mapping ID} & \textbf{Loc. ID} & \textbf{Long.} & \textbf{Lat.} & \textbf{Vert.} & \textbf{Roll} & \textbf{Pitch} & \textbf{Yaw} \\
\midrule
\endhead

% ---------------------- SUBURBS ----------------------
\texttt{suburbs} & \scriptsize{2024-12-03-12-54} & \scriptsize{2024-12-05-14-25} & 0.026 & 0.018 & 0.034 & 0.036 & 0.029 & 0.025 \\
& & \scriptsize{2025-01-08-10-59} & 0.025 & 0.023 & 0.047 & 0.037 & 0.026 & 0.027 \\
& & \scriptsize{2025-01-08-11-22} & 0.020 & 0.017 & 0.022 & 0.036 & 0.025 & 0.021 \\
& & \scriptsize{2025-01-08-12-28} & 0.022 & 0.022 & 0.035 & 0.040 & 0.026 & 0.023 \\
& & \scriptsize{2025-02-15-16-58} & 0.024 & 0.024 & 0.189 & 0.069 & 0.037 & 0.025 \\
& & \scriptsize{2025-02-15-17-19} & 0.030 & 0.028 & 0.193 & 0.069 & 0.040 & 0.030 \\
& & \scriptsize{2025-02-21-14-51} & 0.022 & 0.024 & 0.225 & 0.076 & 0.050 & 0.023 \\
& & \scriptsize{2025-02-22-11-32} & 0.026 & 0.026 & 0.231 & 0.080 & 0.047 & 0.025 \\
& & \scriptsize{2025-02-22-12-26} & 0.019 & 0.023 & 0.222 & 0.080 & 0.050 & 0.024 \\
\cmidrule(lr){4-9}
& & & \textbf{0.024} & \textbf{0.023} & \textbf{0.133} & \textbf{0.058} & \textbf{0.037} & \textbf{0.025} \\
\midrule

% ---------------------- HIGHWAY NORTH ----------------------
\leavevmode\texttt{regional north} & \scriptsize{2024-12-03-13-13} & \scriptsize{2024-12-10-12-07} & 0.026 & 0.021 & 0.023 & 0.031 & 0.021 & 0.028 \\
& & \scriptsize{2024-12-10-12-38} & 0.026 & 0.024 & 0.025 & 0.030 & 0.023 & 0.025 \\
\cmidrule(lr){4-9}
& & & \textbf{0.026} & \textbf{0.022} & \textbf{0.024} & \textbf{0.031} & \textbf{0.022} & \textbf{0.027} \\
\midrule

% ---------------------- HIGHWAY SOUTH ----------------------
\leavevmode\texttt{regional south} & \scriptsize{2024-12-03-13-34} & \scriptsize{2024-12-10-12-24} & 0.028 & 0.020 & 0.045 & 0.028 & 0.021 & 0.020 \\
& & \scriptsize{2024-12-10-12-56} & 0.029 & 0.029 & 0.027 & 0.027 & 0.022 & 0.026 \\
\cmidrule(lr){4-9}
& & & \textbf{0.029} & \textbf{0.024} & \textbf{0.036} & \textbf{0.028} & \textbf{0.021} & \textbf{0.023} \\
\midrule

% ---------------------- TUNNEL NORTH ----------------------
\texttt{tunnel north} & \scriptsize{2024-12-04-14-28} & \scriptsize{2024-12-04-14-38} & 0.181 & 0.021 & 0.046 & 0.088 & 0.020 & 0.022 \\
& & \scriptsize{2024-12-04-14-50} & 0.234 & 0.026 & 0.024 & 0.106 & 0.022 & 0.026 \\
& & \scriptsize{2024-12-04-15-04} & 0.369 & 0.025 & 0.051 & 0.095 & 0.023 & 0.027 \\
& & \scriptsize{2024-12-04-15-19} & 0.558 & 0.020 & 0.038 & 0.097 & 0.024 & 0.027 \\
\cmidrule(lr){4-9}
& & & \textbf{0.335} & \textbf{0.023} & \textbf{0.040} & \textbf{0.096} & \textbf{0.022} & \textbf{0.025} \\
\midrule

% ---------------------- TUNNEL SOUTH ----------------------
\texttt{tunnel south} & \scriptsize{2024-12-04-14-44} & \scriptsize{2024-12-04-14-34} & 0.845 & 0.034 & 0.029 & 0.106 & 0.025 & 0.025 \\
& & \scriptsize{2024-12-04-14-59} & 0.428 & 0.019 & 0.026 & 0.075 & 0.019 & 0.019 \\
& & \scriptsize{2024-12-04-15-10} & 0.495 & 0.033 & 0.068 & 0.081 & 0.038 & 0.033 \\
& & \scriptsize{2024-12-04-15-24} & 0.613 & 0.043 & 0.045 & 0.090 & 0.040 & 0.029 \\
\cmidrule(lr){4-9}
& & & \textbf{0.595} & \textbf{0.032} & \textbf{0.042} & \textbf{0.088} & \textbf{0.030} & \textbf{0.026} \\
\midrule

% ---------------------- SKYWAY ----------------------
\texttt{skyway} & \scriptsize{2024-12-04-11-45} & \scriptsize{2024-12-04-11-56} & 0.047 & 0.030 & 0.033 & 0.039 & 0.027 & 0.029 \\
& & \scriptsize{2024-12-04-12-08} & 0.050 & 0.023 & 0.037 & 0.044 & 0.028 & 0.027 \\
& & \scriptsize{2024-12-04-12-19} & 0.050 & 0.028 & 0.036 & 0.068 & 0.027 & 0.029 \\
& & \scriptsize{2024-12-04-12-34} & 0.061 & 0.027 & 0.040 & 0.046 & 0.027 & 0.029 \\
\cmidrule(lr){4-9}
& & & \textbf{0.052} & \textbf{0.027} & \textbf{0.037} & \textbf{0.049} & \textbf{0.027} & \textbf{0.028} \\
\midrule

% ---------------------- INDUSTRIAL ----------------------
\texttt{industrial} & \scriptsize{2024-12-05-14-12} & \scriptsize{2024-12-23-16-27} & 0.023 & 0.023 & 0.031 & 0.049 & 0.038 & 0.024 \\
& & \scriptsize{2024-12-23-16-44} & 0.021 & 0.020 & 0.030 & 0.054 & 0.038 & 0.026 \\
& & \scriptsize{2024-12-23-17-01} & 0.020 & 0.018 & 0.035 & 0.046 & 0.036 & 0.034 \\
& & \scriptsize{2024-12-23-17-18} & 0.022 & 0.018 & 0.029 & 0.046 & 0.038 & 0.031 \\
\cmidrule(lr){4-9}
& & & \textbf{0.022} & \textbf{0.020} & \textbf{0.031} & \textbf{0.049} & \textbf{0.037} & \textbf{0.029} \\
\midrule

% ---------------------- FARM ----------------------
\texttt{farm} & \scriptsize{2025-07-18-14-55} & \scriptsize{2025-07-18-15-12} & 0.047 & 0.034 & 0.058 & 0.052 & 0.038 & 0.029 \\
& & \scriptsize{2025-07-18-15-30} & 0.045 & 0.033 & 0.061 & 0.057 & 0.036 & 0.027 \\
& & \scriptsize{2025-07-18-15-48} & 0.047 & 0.036 & 0.069 & 0.053 & 0.048 & 0.032 \\
& & \scriptsize{2025-07-18-16-05} & 0.048 & 0.034 & 0.066 & 0.054 & 0.052 & 0.028 \\
& & \scriptsize{2025-08-13-09-01} & 0.072 & 0.055 & 0.159 & 0.181 & 0.070 & 0.063 \\
& & \scriptsize{2025-08-13-09-21} & 0.067 & 0.058 & 0.158 & 0.168 & 0.054 & 0.035 \\
& & \scriptsize{2025-08-13-09-46} & 0.079 & 0.056 & 0.169 & 0.173 & 0.055 & 0.036 \\
& & \scriptsize{2025-08-13-10-12} & 0.070 & 0.051 & 0.179 & 0.174 & 0.055 & 0.040 \\
& & \scriptsize{2025-08-13-10-36} & 0.059 & 0.050 & 0.177 & 0.173 & 0.054 & 0.054 \\
\cmidrule(lr){4-9}
& & & \textbf{0.059} & \textbf{0.045} & \textbf{0.122} & \textbf{0.121} & \textbf{0.050} & \textbf{0.038} \\
\midrule

% ---------------------- FREEWAY ----------------------
\texttt{freeway} & \scriptsize{2025-07-18-16-24} & \scriptsize{2025-08-13-11-52} & 0.064 & 0.030 & 0.065 & 0.052 & 0.026 & 0.032 \\
\cmidrule(lr){4-9}
& & & \textbf{0.064} & \textbf{0.030} & \textbf{0.065} & \textbf{0.052} & \textbf{0.026} & \textbf{0.032} \\
\bottomrule
\end{longtable}

%% file: tables/appendix/VTR_seq_res.tex
% \onecolumn % moved to appendix.tex
\footnotesize
\makeatletter
\def\LT@makecaption#1#2#3{%
  \LT@mcol\LT@cols c{\hbox to\z@{\hss\parbox[t]\LTcapwidth{%
    \textcolor{tmlcncolor}{\tablecapnumfont#1{#2}.}\space{\tablecapfont#3}\par\vspace{\belowcaptionskip}%
  }\hss}}}
\makeatother
\setlength{\LTcapwidth}{\linewidth}
\begin{longtable}{@{}p{0.13\linewidth} p{0.13\linewidth} p{0.13\linewidth} *{6}{>{\centering\arraybackslash}p{0.065\linewidth}}@{}}
\caption{Per-sequence $SE(3)$ localization RMSE errors for LTR with GT map and OG odometry in localization (with odometry prior). Longitudinal, lateral, and vertical errors are in metres, roll, pitch, and yaw errors in degrees. Sequences that fail to achieve longitudinal \& lateral accuracy below 3 $\si{\meter}$ are marked with an \xmark.}
\label{tab:se3_ltr_gt_og_full}\\
\toprule
\textbf{Route} & \textbf{Mapping ID} & \textbf{Loc. ID} & \textbf{Long.} & \textbf{Lat.} & \textbf{Vert.} & \textbf{Roll} & \textbf{Pitch} & \textbf{Yaw} \\
\midrule
\endfirsthead
\toprule
\textbf{Route} & \textbf{Mapping ID} & \textbf{Loc. ID} & \textbf{Long.} & \textbf{Lat.} & \textbf{Vert.} & \textbf{Roll} & \textbf{Pitch} & \textbf{Yaw} \\
\midrule
\endhead

% ---------------------- SUBURBS ----------------------
\texttt{suburbs} & \scriptsize{2024-12-03-12-54} & \scriptsize{2024-12-05-14-25} & 0.014 & 0.013 & 0.024 & 0.048 & 0.021 & 0.022 \\
& & \scriptsize{2025-01-08-10-59} & 0.020 & 0.020 & 0.047 & 0.024 & 0.020 & 0.028 \\
& & \scriptsize{2025-01-08-11-22} & 0.014 & 0.015 & 0.022 & 0.034 & 0.021 & 0.021 \\
& & \scriptsize{2025-01-08-12-28} & 0.042 & 0.085 & 0.031 & 0.029 & 0.022 & 0.062 \\
& & \scriptsize{2025-02-15-16-58} & 0.021 & 0.028 & 0.186 & 0.134 & 0.056 & 0.034 \\
& & \scriptsize{2025-02-15-17-19} & \xmark & \xmark & \xmark & \xmark & \xmark & \xmark \\
& & \scriptsize{2025-02-21-14-51} & 0.026 & 0.028 & 0.187 & 0.207 & 0.094 & 0.050 \\
& & \scriptsize{2025-02-22-11-32} & 0.031 & 0.038 & 0.205 & 0.257 & 0.140 & 0.062 \\
& & \scriptsize{2025-02-22-12-26} & 0.026 & 0.072 & 0.178 & 0.192 & 0.098 & 0.062 \\
\cmidrule(lr){4-9}
& & & \textbf{0.024} & \textbf{0.038} & \textbf{0.110} & \textbf{0.115} & \textbf{0.059} & \textbf{0.043} \\
\midrule

% ---------------------- REGIONAL NORTH ----------------------
\texttt{regional north} & \scriptsize{2024-12-03-13-13} & \scriptsize{2024-12-10-12-07} & 0.023 & 0.016 & 0.021 & 0.027 & 0.024 & 0.028 \\
& & \scriptsize{2024-12-10-12-38} & 0.024 & 0.021 & 0.020 & 0.024 & 0.025 & 0.028 \\
\cmidrule(lr){4-9}
& & & \textbf{0.024} & \textbf{0.018} & \textbf{0.021} & \textbf{0.025} & \textbf{0.024} & \textbf{0.028} \\
\midrule

% ---------------------- REGIONAL SOUTH ----------------------
\texttt{regional south} & \scriptsize{2024-12-03-13-34} & \scriptsize{2024-12-10-12-24} & 0.025 & 0.019 & 0.043 & 0.025 & 0.025 & 0.027 \\
& & \scriptsize{2024-12-10-12-56} & 0.025 & 0.026 & 0.028 & 0.026 & 0.023 & 0.030 \\
\cmidrule(lr){4-9}
& & & \textbf{0.025} & \textbf{0.023} & \textbf{0.035} & \textbf{0.026} & \textbf{0.024} & \textbf{0.029} \\
\midrule

% ---------------------- TUNNEL NORTH ----------------------
\texttt{tunnel north} & \scriptsize{2024-12-04-14-28} & \scriptsize{2024-12-04-14-38} & 0.061 & 0.021 & 0.052 & 0.031 & 0.038 & 0.046 \\
& & \scriptsize{2024-12-04-14-50} & 0.152 & 0.025 & 0.027 & 0.036 & 0.081 & 0.072 \\
& & \scriptsize{2024-12-04-15-04} & 0.114 & 0.029 & 0.047 & 0.032 & 0.052 & 0.088 \\
& & \scriptsize{2024-12-04-15-19} & 0.041 & 0.018 & 0.043 & 0.029 & 0.021 & 0.027 \\
\cmidrule(lr){4-9}
& & & \textbf{0.092} & \textbf{0.023} & \textbf{0.042} & \textbf{0.032} & \textbf{0.048} & \textbf{0.058} \\
\midrule

% ---------------------- TUNNEL SOUTH ----------------------
\texttt{tunnel south} & \scriptsize{2024-12-04-14-44} & \scriptsize{2024-12-04-14-34} & 0.050 & 0.016 & 0.029 & 0.039 & 0.082 & 0.061 \\
& & \scriptsize{2024-12-04-14-59} & 0.079 & 0.055 & 0.027 & 0.036 & 0.068 & 0.101 \\
& & \scriptsize{2024-12-04-15-10} & 0.075 & 0.043 & 0.071 & 0.038 & 0.042 & 0.048 \\
& & \scriptsize{2024-12-04-15-24} & 0.034 & 0.054 & 0.045 & 0.044 & 0.069 & 0.048 \\
\cmidrule(lr){4-9}
& & & \textbf{0.060} & \textbf{0.042} & \textbf{0.043} & \textbf{0.039} & \textbf{0.065} & \textbf{0.064} \\
\midrule

% ---------------------- SKYWAY ----------------------
\texttt{skyway} & \scriptsize{2024-12-04-11-45} & \scriptsize{2024-12-04-11-56} & \xmark & \xmark & \xmark & \xmark & \xmark & \xmark \\
& & \scriptsize{2024-12-04-12-08} & \xmark & \xmark & \xmark & \xmark & \xmark & \xmark \\
& & \scriptsize{2024-12-04-12-19} & \xmark & \xmark & \xmark & \xmark & \xmark & \xmark \\
& & \scriptsize{2024-12-04-12-34} & \xmark & \xmark & \xmark & \xmark & \xmark & \xmark \\
\cmidrule(lr){4-9}
& & & \xmark & \xmark & \xmark & \xmark & \xmark & \xmark \\
\midrule

% ---------------------- INDUSTRIAL ----------------------
\texttt{industrial} & \scriptsize{2024-12-05-14-12} & \scriptsize{2024-12-23-16-27} & 0.018 & 0.016 & 0.032 & 0.032 & 0.023 & 0.026 \\
& & \scriptsize{2024-12-23-16-44} & 0.022 & 0.022 & 0.030 & 0.049 & 0.028 & 0.025 \\
& & \scriptsize{2024-12-23-17-01} & 0.019 & 0.014 & 0.033 & 0.106 & 0.061 & 0.038 \\
& & \scriptsize{2024-12-23-17-18} & 0.021 & 0.017 & 0.028 & 0.068 & 0.027 & 0.033 \\
\cmidrule(lr){4-9}
& & & \textbf{0.020} & \textbf{0.017} & \textbf{0.031} & \textbf{0.064} & \textbf{0.035} & \textbf{0.030} \\
\midrule

% ---------------------- FARM ----------------------
\texttt{farm} & \scriptsize{2025-07-18-14-55} & \scriptsize{2025-07-18-15-12} & 0.048 & 0.026 & 0.060 & 0.024 & 0.027 & 0.045 \\
& & \scriptsize{2025-07-18-15-30} & 0.043 & 0.025 & 0.070 & 0.021 & 0.027 & 0.036 \\
& & \scriptsize{2025-07-18-15-48} & 0.061 & 0.028 & 0.077 & 0.022 & 0.029 & 0.040 \\
& & \scriptsize{2025-07-18-16-05} & 0.058 & 0.025 & 0.075 & 0.023 & 0.030 & 0.040 \\
& & \scriptsize{2025-08-13-09-01} & 0.089 & 0.045 & 0.048 & 0.102 & 0.042 & 0.077 \\
& & \scriptsize{2025-08-13-09-21} & 0.052 & 0.039 & 0.053 & 0.099 & 0.040 & 0.056 \\
& & \scriptsize{2025-08-13-09-46} & 0.064 & 0.044 & 0.080 & 0.100 & 0.041 & 0.060 \\
& & \scriptsize{2025-08-13-10-12} & 0.058 & 0.047 & 0.090 & 0.101 & 0.041 & 0.064 \\
& & \scriptsize{2025-08-13-10-36} & 0.047 & 0.041 & 0.089 & 0.099 & 0.041 & 0.069 \\
\cmidrule(lr){4-9}
& & & \textbf{0.058} & \textbf{0.035} & \textbf{0.071} & \textbf{0.066} & \textbf{0.035} & \textbf{0.054} \\
\midrule

% ---------------------- FREEWAY SOUTH ----------------------
\texttt{freeway south} & \scriptsize{2025-07-18-16-24} & \scriptsize{2025-08-13-11-52} & 0.081 & 0.029 & 0.058 & 0.074 & 0.037 & 0.047 \\
\cmidrule(lr){4-9}
& & & \textbf{0.081} & \textbf{0.029} & \textbf{0.058} & \textbf{0.074} & \textbf{0.037} & \textbf{0.047} \\
\bottomrule
\end{longtable}

%% file: root.bbl
\begin{thebibliography}{100}

\bibitem{borenstein1996measurement}
J.~Borenstein and L.~Feng, ``Measurement and correction of systematic odometry errors in mobile robots,'' {\em IEEE Transactions on Robotics and Automation}, vol.~12, no.~6, pp.~869--880, 1996.

\bibitem{cadena2016past}
C.~Cadena, L.~Carlone, H.~Carrillo, Y.~Latif, D.~Scaramuzza, J.~Neira, I.~Reid, and J.~Leonard, ``Past, present, and future of simultaneous localization and mapping: Towards the robust-perception age,'' {\em {IEEE Transactions on Robotics}}, vol.~32, no.~6, p.~1309–1332, 2016.

\bibitem{lee2024lidar}
D.~Lee, M.~Jung, W.~Yang, and A.~Kim, ``Lidar odometry survey: recent advancements and remaining challenges,'' {\em Intelligent Service Robotics}, pp.~1--24, 2024.

\bibitem{harlow2024newwave}
K.~Harlow, H.~Jang, T.~D. Barfoot, A.~Kim, and C.~Heckman, ``A new wave in robotics: Survey on recent mmwave radar applications in robotics,'' {\em IEEE Transactions on Robotics}, vol.~40, pp.~4544--4560, 2024.

\bibitem{geiger2012kitti}
A.~Geiger, P.~Lenz, and R.~Urtasun, ``Are we ready for autonomous driving? the kitti vision benchmark suite,'' in {\em Conference on Computer Vision and Pattern Recognition (CVPR)}, 2012.

\bibitem{legentil2025dowe}
C.~Le~Gentil, D.~Lisus, and T.~D. Barfoot, ``Do we still need to work on odometry for autonomous driving?,'' in {\em International Conference on Robotics and Automation 2025 Workshop on Field Robotics}, 2025.

\bibitem{burnett2023boreas}
K.~Burnett, D.~J. Yoon, Y.~Wu, A.~Z. Li, H.~Zhang, S.~Lu, J.~Qian, W.-K. Tseng, A.~Lambert, K.~Y. Leung, A.~P. Schoellig, and T.~D. Barfoot, ``Boreas: A multi-season autonomous driving dataset,'' {\em Int.~Journal~of Robotics Research}, vol.~42, no.~1-2, pp.~33--42, 2023.

\bibitem{burnett2022arewe}
K.~Burnett, Y.~Wu, D.~J. Yoon, A.~P. Schoellig, and T.~D. Barfoot, ``{Are We Ready for Radar to Replace Lidar in All-weather Mapping and Localization?},'' {\em IEEE Robotics and Automation Letters (RA-L)}, vol.~7, no.~4, pp.~10328--10335, 2022.

\bibitem{legentil20262fast}
C.~Le~Gentil, R.~Falque, D.~Lisus, and T.~D. Barfoot, ``{2Fast-2Lamaa}: Large-scale lidar-inertial localization and mapping with continuous distance fields,'' {\em The International Journal of Robotics Research}, 2026.

\bibitem{lisus2026boreasrt}
D.~Lisus, K.~M. Papais, C.~{Le Gentil}, E.~Preston-Krebs, A.~Lambert, K.~Y.~K. Leung, and T.~D. Barfoot, ``Boreas road trip: A multi-sensor autonomous driving dataset on challenging roads,'' {\em The International Journal of Robotics Research}, 2026.

\bibitem{censi2013simultaneous}
A.~Censi, A.~Franchi, L.~Marchionni, and G.~Oriolo, ``Simultaneous calibration of odometry and sensor parameters for mobile robots,'' {\em IEEE Transactions on Robotics}, vol.~29, no.~2, pp.~475--492, 2013.

\bibitem{groves2013principles}
P.~D. Groves, {\em Principles of {GNSS}, Inertial, and Multisensor Integrated Navigation Systems}.
\newblock Boston, MA, USA: Artech House, 2nd~ed., 2013.

\bibitem{dissanayake2001aiding}
G.~Dissanayake, S.~Sukkarieh, E.~Nebot, and H.~Durrant-Whyte, ``The aiding of a low-cost strapdown inertial measurement unit using vehicle model constraints for land vehicle applications,'' {\em IEEE Transactions on Robotics and Automation}, vol.~17, no.~5, pp.~731--747, 2001.

\bibitem{niu2007accurate}
X.~Niu, S.~Nassar, and N.~El-Sheimy, ``An accurate land-vehicle {MEMS} {IMU/GPS} navigation system using {3D} auxiliary velocity updates,'' {\em Navigation}, vol.~54, no.~3, pp.~177--188, 2007.

\bibitem{ouyang2021insodometer}
W.~Ouyang, Y.~Wu, and H.~Chen, ``{INS/Odometer} land navigation by accurate measurement modeling and multiple-model adaptive estimation,'' {\em IEEE Transactions on Aerospace and Electronic Systems}, vol.~57, no.~1, pp.~245--262, 2021.

\bibitem{wu2009selfcalibration}
Y.~Wu, M.~Wu, X.~Hu, and D.~Hu, ``Self-calibration for land navigation using inertial sensors and odometer: Observability analysis,'' in {\em AIAA Guidance, Navigation, and Control Conference}, 2009.

\bibitem{song2026online}
B.~Song, X.~Xia, P.~Yan, Y.~Zhong, W.~Wen, and L.-T. Hsu, ``Online {IMU}-odometer calibration using {GNSS} measurements for autonomous ground vehicle localization,'' {\em IEEE Transactions on Intelligent Transportation Systems}, pp.~1--14, 2026.
\newblock Early access.

\bibitem{niu2021wheel}
X.~Niu, Y.~Wu, and J.~Kuang, ``Wheel-ins: A wheel-mounted mems imu-based dead reckoning system,'' {\em IEEE Transactions on Vehicular Technology}, vol.~70, no.~10, pp.~9814--9825, 2021.

\bibitem{wu2023wheel}
Y.~Wu, J.~Kuang, X.~Niu, J.~Behley, L.~Klingbeil, and H.~Kuhlmann, ``Wheel-slam: Simultaneous localization and terrain mapping using one wheel-mounted imu,'' {\em IEEE Robotics and Automation Letters}, vol.~8, no.~1, pp.~280--287, 2023.

\bibitem{hartley2020contact}
R.~Hartley, M.~Ghaffari, R.~M. Eustice, and J.~W. Grizzle, ``Contact-aided invariant extended kalman filtering for robot state estimation,'' {\em The International Journal of Robotics Research}, vol.~39, no.~4, pp.~402--430, 2020.

\bibitem{yu2023fully}
X.~Yu, S.~Teng, T.~Chakhachiro, W.~Tong, T.~Li, T.-Y. Lin, S.~Koehler, M.~Ahumada, J.~M. Walls, and M.~Ghaffari, ``Fully proprioceptive slip-velocity-aware state estimation for mobile robots via invariant {Kalman} filtering and disturbance observer,'' in {\em 2023 IEEE/RSJ International Conference on Intelligent Robots and Systems (IROS)}, pp.~8096--8103, 2023.

\bibitem{zhang2021pose}
M.~Zhang, X.~Zuo, Y.~Chen, Y.~Liu, and M.~Li, ``Pose estimation for ground robots: On manifold representation, integration, reparameterization, and optimization,'' {\em IEEE Transactions on Robotics}, vol.~37, no.~4, pp.~1081--1099, 2021.

\bibitem{brossard2019learning}
M.~Brossard and S.~Bonnabel, ``Learning wheel odometry and {IMU} errors for localization,'' in {\em 2019 International Conference on Robotics and Automation (ICRA)}, pp.~291--297, 2019.

\bibitem{onyekpe2021whonet}
U.~Onyekpe, V.~Palade, A.~Herath, S.~Kanarachos, and M.~E. Fitzpatrick, ``{WhONet}: Wheel odometry neural network for vehicular localisation in {GNSS}-deprived environments,'' {\em Engineering Applications of Artificial Intelligence}, vol.~105, p.~104421, 2021.

\bibitem{jiang2025wing}
C.~Jiang, K.~Zhang, S.~Yang, S.~Shen, C.~Xu, and F.~Gao, ``{WING}: Wheel-inertial neural odometry with ground manifold constraints,'' {\em IEEE Transactions on Intelligent Vehicles}, vol.~10, no.~3, pp.~1510--1525, 2025.

\bibitem{li2026learning}
X.~Li, W.~Shen, P.~Gu, J.~Zou, X.~Lyu, F.~Meng, and Z.~Meng, ``Learning-based motion-aware dead reckoning using {IMU} and wheel encoders,'' {\em IEEE Transactions on Instrumentation and Measurement}, vol.~75, pp.~1--14, 2026.

\bibitem{brossard2019rinsw}
M.~Brossard, A.~Barrau, and S.~Bonnabel, ``{RINS-W}: Robust inertial navigation system on wheels,'' in {\em 2019 IEEE/RSJ International Conference on Intelligent Robots and Systems (IROS)}, pp.~2068--2075, 2019.

\bibitem{brossard2020aiimu}
M.~Brossard, A.~Barrau, and S.~Bonnabel, ``{AI-IMU} dead-reckoning,'' {\em IEEE Transactions on Intelligent Vehicles}, vol.~5, no.~4, pp.~585--595, 2020.

\bibitem{brossard2020denoising}
M.~Brossard, S.~Bonnabel, and A.~Barrau, ``Denoising {IMU} gyroscopes with deep learning for open-loop attitude estimation,'' {\em IEEE Robotics and Automation Letters}, vol.~5, no.~3, pp.~4796--4803, 2020.

\bibitem{guo2024modelbased}
F.~Guo, H.~Yang, X.~Wu, H.~Dong, Q.~Wu, and Z.~Li, ``Model-based deep learning for low-cost {IMU} dead reckoning of wheeled mobile robot,'' {\em IEEE Transactions on Industrial Electronics}, vol.~71, no.~7, pp.~7531--7541, 2024.

\bibitem{skog2010zerovelocity}
I.~Skog, P.~H{\"a}ndel, J.-O. Nilsson, and J.~Rantakokko, ``Zero-velocity detection---an algorithm evaluation,'' {\em IEEE Transactions on Biomedical Engineering}, vol.~57, no.~11, pp.~2657--2666, 2010.

\bibitem{wahlstrom2021fifteen}
J.~Wahlstr{\"o}m and I.~Skog, ``Fifteen years of progress at zero velocity: A review,'' {\em IEEE Sensors Journal}, vol.~21, no.~2, pp.~1139--1151, 2021.

\bibitem{li2024stationary}
M.~Li, W.~Nie, V.~Suvorkin, A.~Rovira-Garcia, W.~Zhang, T.~Xu, and G.~Xu, ``Stationary detection for zero velocity update of {IMU} based on the vibrational {FFT} feature of land vehicle,'' {\em Remote Sensing}, vol.~16, no.~5, p.~902, 2024.

\bibitem{kilic2019improved}
C.~Kilic, J.~N. Gross, N.~Ohi, R.~Watson, J.~Strader, T.~Swiger, S.~Harper, and Y.~Gu, ``Improved planetary rover inertial navigation and wheel odometry performance through periodic use of zero-type constraints,'' in {\em 2019 IEEE/RSJ International Conference on Intelligent Robots and Systems (IROS)}, pp.~552--559, 2019.

\bibitem{gonzalez2018slippage}
R.~Gonzalez and K.~Iagnemma, ``Slippage estimation and compensation for planetary exploration rovers. state of the art and future challenges,'' {\em Journal of Field Robotics}, vol.~35, no.~4, pp.~564--577, 2018.

\bibitem{ojeda2006current}
L.~Ojeda, D.~Cruz, G.~Reina, and J.~Borenstein, ``Current-based slippage detection and odometry correction for mobile robots and planetary rovers,'' {\em IEEE Transactions on Robotics}, vol.~22, no.~2, pp.~366--378, 2006.

\bibitem{helmick2006slip}
D.~M. Helmick, S.~I. Roumeliotis, Y.~Cheng, D.~S. Clouse, M.~Bajracharya, and L.~H. Matthies, ``Slip-compensated path following for planetary exploration rovers,'' {\em Advanced Robotics}, vol.~20, no.~11, pp.~1257--1280, 2006.

\bibitem{kilic2021slip}
C.~Kilic, N.~Ohi, Y.~Gu, and J.~N. Gross, ``Slip-based autonomous {ZUPT} through {G}aussian process to improve planetary rover localization,'' {\em IEEE Robotics and Automation Letters}, vol.~6, no.~3, pp.~4782--4789, 2021.

\bibitem{nourizadeh2023situ}
P.~Nourizadeh, F.~J. Stevens~McFadden, and W.~N. Browne, ``In situ slip estimation for mobile robots in outdoor environments,'' {\em Journal of Field Robotics}, vol.~40, no.~3, pp.~467--482, 2023.

\bibitem{nourizadeh2024situ}
P.~Nourizadeh, F.~J. Stevens~McFadden, and W.~N. Browne, ``In situ skid estimation for mobile robots in outdoor environments,'' {\em Journal of Field Robotics}, vol.~41, no.~1, pp.~179--194, 2024.

\bibitem{seegmiller2016high}
N.~Seegmiller and A.~Kelly, ``High-fidelity yet fast dynamic models of wheeled mobile robots,'' {\em IEEE Transactions on Robotics}, vol.~32, no.~3, pp.~614--625, 2016.

\bibitem{baril2020evaluation}
D.~Baril, V.~Grondin, S.-P. Desch{\^e}nes, J.~Laconte, M.~Vaidis, V.~Kubelka, A.~Gallant, P.~Gigu{\`e}re, and F.~Pomerleau, ``Evaluation of skid-steering kinematic models for subarctic environments,'' in {\em 2020 17th Conference on Computer and Robot Vision (CRV)}, pp.~198--205, 2020.

\bibitem{baril2024drive}
D.~Baril, S.-P. Desch{\^e}nes, L.~Coupal, C.~Goffin, J.~L{\'e}pine, P.~Gigu{\`e}re, and F.~Pomerleau, ``{DRIVE}: Data-driven robot input vector exploration,'' in {\em 2024 IEEE International Conference on Robotics and Automation (ICRA)}, pp.~5829--5836, 2024.

\bibitem{puscul2024literature}
D.~Puscul, C.~Lex, M.~Vignati, and L.~Shao, ``A literature survey on sideslip angle estimation using vehicle dynamics based methods,'' {\em IEEE Access}, vol.~12, pp.~70263--70277, 2024.

\bibitem{haudum2018vehicle}
M.~Haudum, J.~Edelmann, M.~Pl{\"o}chl, and M.~H{\"o}ll, ``Vehicle side-slip angle estimation on a banked and low-friction road,'' {\em Proceedings of the Institution of Mechanical Engineers, Part D: Journal of Automobile Engineering}, vol.~232, no.~12, pp.~1584--1596, 2018.

\bibitem{khaleghian2017technical}
S.~Khaleghian, A.~Emami, and S.~Taheri, ``A technical survey on tire-road friction estimation,'' {\em Friction}, vol.~5, no.~2, pp.~123--146, 2017.

\bibitem{zhang2023perception}
Y.~Zhang, A.~Carballo, H.~Yang, and K.~Takeda, ``Perception and sensing for autonomous vehicles under adverse weather conditions: A survey,'' {\em ISPRS Journal of Photogrammetry and Remote Sensing}, vol.~196, pp.~146--177, 2023.

\bibitem{pitropov2021canadian}
M.~Pitropov, D.~E. Garcia, J.~Rebello, M.~Smart, C.~Wang, K.~Czarnecki, and S.~Waslander, ``Canadian adverse driving conditions dataset,'' {\em The International Journal of Robotics Research}, vol.~40, no.~4-5, pp.~681--690, 2021.

\bibitem{baril2022kilometer}
D.~Baril, S.-P. Desch{\^e}nes, O.~Gamache, M.~Vaidis, D.~LaRocque, J.~Laconte, V.~Kubelka, P.~Gigu{\`e}re, and F.~Pomerleau, ``Kilometer-scale autonomous navigation in subarctic forests: Challenges and lessons learned,'' {\em Field Robotics}, vol.~2, pp.~1628--1660, 2022.

\bibitem{xu2022fastlio2}
W.~Xu, Y.~Cai, D.~He, J.~Lin, and F.~Zhang, ``Fast-lio2: Fast direct lidar-inertial odometry,'' {\em IEEE Trans.~on Robotics (TRO)}, vol.~38, no.~4, pp.~2053--2073, 2022.

\bibitem{chen2023dlio}
K.~Chen, R.~Nemiroff, and B.~T. Lopez, ``Direct lidar-inertial odometry: Lightweight lio with continuous-time motion correction,'' in {\em Proc.~of the IEEE Intl.~Conf.~on Robotics \& Automation (ICRA)}, pp.~3983--3989, 2023.

\bibitem{vizzo2023kiss}
I.~Vizzo, T.~Guadagnino, B.~Mersch, L.~Wiesmann, J.~Behley, and C.~Stachniss, ``{KISS-ICP: In Defense of Point-to-Point ICP -- Simple, Accurate, and Robust Registration If Done the Right Way},'' {\em IEEE Robotics and Automation Letters (RA-L)}, vol.~8, no.~2, pp.~1029--1036, 2023.

\bibitem{he2023pointlio}
D.~He, W.~Xu, N.~Chen, F.~Kong, C.~Yuan, and F.~Zhang, ``{Point-LIO}: Robust high-bandwidth light detection and ranging inertial odometry,'' {\em Advanced Intelligent Systems}, vol.~5, no.~7, p.~2200459, 2023.

\bibitem{chen2024iglio}
Z.~Chen, Y.~Xu, S.~Yuan, and L.~Xie, ``{iG-LIO}: An incremental {GICP}-based tightly-coupled {LiDAR}-inertial odometry,'' {\em IEEE Robotics and Automation Letters}, vol.~9, no.~2, pp.~1883--1890, 2024.

\bibitem{koide2024glim}
K.~Koide, M.~Yokozuka, S.~Oishi, and A.~Banno, ``{GLIM}: {3D} range-inertial localization and mapping with {GPU}-accelerated scan matching factors,'' {\em Robotics and Autonomous Systems}, vol.~179, p.~104750, 2024.

\bibitem{ferrari2024madicp}
S.~Ferrari, L.~Di~Giammarino, L.~Brizi, and G.~Grisetti, ``{MAD-ICP}: It is all about matching data -- robust and informed {LiDAR} odometry,'' {\em IEEE Robotics and Automation Letters}, vol.~9, no.~11, pp.~9175--9182, 2024.

\bibitem{adolfsson2023cfear}
D.~Adolfsson, M.~Magnusson, A.~Alhashimi, A.~J. Lilienthal, and H.~Andreasson, ``Lidar-level localization with radar? the cfear approach to accurate, fast, and robust large-scale radar odometry in diverse environments,'' {\em IEEE Transactions on Robotics}, vol.~39, no.~2, pp.~1476--1495, 2023.

\bibitem{burnett2024continuous}
K.~Burnett, A.~P. Schoellig, and T.~D. Barfoot, ``Continuous-time radar-inertial and lidar-inertial odometry using a gaussian process motion prior,'' {\em IEEE Trans.~on Robotics (TRO)}, vol.~41, pp.~1059--1076, 2025.

\bibitem{lisus2025doppler}
D.~Lisus, K.~Burnett, D.~J. Yoon, R.~Poulton, J.~Marshall, and T.~D. Barfoot, ``Are doppler velocity measurements useful for spinning radar odometry?,'' {\em IEEE Robotics and Automation Letters}, vol.~10, no.~1, pp.~224--231, 2025.

\bibitem{legentil2025dro}
C.~Le~Gentil, L.~Brizi, D.~Lisus, X.~Qiao, G.~Grisetti, and T.~Barfoot, ``{DRO}: Doppler-aware direct radar odometry with gyroscope,'' in {\em Robotics: Science and Systems XXI}, 2025.

\bibitem{zhang2016degeneracy}
J.~Zhang, M.~Kaess, and S.~Singh, ``On degeneracy of optimization-based state estimation problems,'' in {\em 2016 IEEE International Conference on Robotics and Automation (ICRA)}, pp.~809--816, 2016.

\bibitem{tuna2024xicp}
T.~Tuna, J.~Nubert, Y.~Nava, S.~Khattak, and M.~Hutter, ``{X-ICP}: Localizability-aware {LiDAR} registration for robust localization in extreme environments,'' {\em IEEE Transactions on Robotics}, vol.~40, pp.~452--471, 2024.

\bibitem{lee2025genzicp}
D.~Lee, H.~Lim, and S.~Han, ``{GenZ-ICP}: Generalizable and degeneracy-robust {LiDAR} odometry using an adaptive weighting,'' {\em IEEE Robotics and Automation Letters}, vol.~10, no.~1, pp.~152--159, 2025.

\bibitem{tuna2025informed}
T.~Tuna, J.~Nubert, P.~Pfreundschuh, C.~Cadena, S.~Khattak, and M.~Hutter, ``Informed, constrained, aligned: A field analysis on degeneracy-aware point cloud registration in the wild,'' {\em IEEE Transactions on Field Robotics}, vol.~2, pp.~485--515, 2025.

\bibitem{wu2017vins}
K.~J. Wu, C.~X. Guo, G.~Georgiou, and S.~I. Roumeliotis, ``{VINS} on wheels,'' in {\em 2017 IEEE International Conference on Robotics and Automation (ICRA)}, pp.~5155--5162, 2017.

\bibitem{liu2019visual}
J.~Liu, W.~Gao, and Z.~Hu, ``Visual-inertial odometry tightly coupled with wheel encoder adopting robust initialization and online extrinsic calibration,'' in {\em 2019 IEEE/RSJ International Conference on Intelligent Robots and Systems (IROS)}, pp.~5391--5397, 2019.

\bibitem{kang2019vins}
R.~Kang, L.~Xiong, M.~Xu, J.~Zhao, and P.~Zhang, ``{VINS-Vehicle}: A tightly-coupled vehicle dynamics extension to visual-inertial state estimator,'' in {\em 2019 IEEE Intelligent Transportation Systems Conference (ITSC)}, pp.~3593--3600, 2019.

\bibitem{lee2020visual}
W.~Lee, K.~Eckenhoff, Y.~Yang, P.~Geneva, and G.~Huang, ``Visual-inertial-wheel odometry with online calibration,'' in {\em 2020 IEEE/RSJ International Conference on Intelligent Robots and Systems (IROS)}, pp.~4559--4566, 2020.

\bibitem{hua2023piekf}
T.~Hua, T.~Li, and L.~Pei, ``{PIEKF-VIWO}: Visual-inertial-wheel odometry using partial invariant extended {K}alman filter,'' in {\em 2023 IEEE International Conference on Robotics and Automation (ICRA)}, pp.~2083--2090, 2023.

\bibitem{zhang2025plviwo}
Z.~Zhang, W.~Bai, L.~Zhao, and P.~Ladosz, ``{PL-VIWO}: A lightweight and robust point-line monocular visual inertial wheel odometry,'' in {\em 2025 IEEE/RSJ International Conference on Intelligent Robots and Systems (IROS)}, pp.~15205--15212, 2025.

\bibitem{lee2025mins}
W.~Lee, P.~Geneva, C.~Chen, and G.~Huang, ``{MINS}: Efficient and robust multisensor-aided inertial navigation system,'' {\em Journal of Field Robotics}, vol.~42, no.~7, pp.~3252--3284, 2025.

\bibitem{yin2024groundfusion}
J.~Yin, A.~Li, W.~Xi, W.~Yu, and D.~Zou, ``{Ground-Fusion}: A low-cost ground {SLAM} system robust to corner cases,'' in {\em 2024 IEEE International Conference on Robotics and Automation (ICRA)}, pp.~8603--8609, 2024.

\bibitem{su2021grloam}
Y.~Su, T.~Wang, S.~Shao, C.~Yao, and Z.~Wang, ``{GR-LOAM}: {LiDAR}-based sensor fusion {SLAM} for ground robots on complex terrain,'' {\em Robotics and Autonomous Systems}, vol.~140, p.~103759, 2021.

\bibitem{yuan2023liwo}
Z.~Yuan, F.~Lang, T.~Xu, and X.~Yang, ``{LIWO}: {LiDAR}-inertial-wheel odometry,'' in {\em 2023 IEEE/RSJ International Conference on Intelligent Robots and Systems (IROS)}, pp.~1481--1488, 2023.

\bibitem{okawara2024tightly}
T.~Okawara, K.~Koide, S.~Oishi, M.~Yokozuka, A.~Banno, K.~Uno, and K.~Yoshida, ``Tightly-coupled {LiDAR}-{IMU}-wheel odometry with online calibration of a kinematic model for skid-steering robots,'' {\em IEEE Access}, vol.~12, pp.~134728--134738, 2024.

\bibitem{okawara2025tightly}
T.~Okawara, K.~Koide, S.~Oishi, M.~Yokozuka, A.~Banno, K.~Uno, and K.~Yoshida, ``Tightly-coupled {LiDAR-IMU}-wheel odometry with an online neural kinematic model learning via factor graph optimization,'' {\em Robotics and Autonomous Systems}, vol.~187, p.~104929, 2025.

\bibitem{guadagnino2025kinematic}
T.~Guadagnino, B.~Mersch, I.~Vizzo, S.~Gupta, M.~V.~R. Malladi, L.~Lobefaro, G.~Doisy, and C.~Stachniss, ``{Kinematic-ICP}: Enhancing {LiDAR} odometry with kinematic constraints for wheeled mobile robots moving on planar surfaces,'' in {\em 2025 IEEE International Conference on Robotics and Automation (ICRA)}, pp.~11090--11096, 2025.

\bibitem{reid2019localization}
T.~G.~R. Reid, S.~E. Houts, R.~Cammarata, G.~Mills, S.~Agarwal, A.~Vora, and G.~Pandey, ``Localization requirements for autonomous vehicles,'' {\em SAE International Journal of Connected and Automated Vehicles}, vol.~2, no.~3, pp.~173--190, 2019.

\bibitem{levinson2007map}
J.~Levinson, M.~Montemerlo, and S.~Thrun, ``Map-based precision vehicle localization in urban environments,'' in {\em Robotics: Science and Systems III}, (Atlanta, GA, USA), 2007.

\bibitem{levinson2010robust}
J.~Levinson and S.~Thrun, ``Robust vehicle localization in urban environments using probabilistic maps,'' in {\em IEEE International Conference on Robotics and Automation (ICRA)}, (Anchorage, AK, USA), pp.~4372--4378, 2010.

\bibitem{wolcott2017robust}
R.~W. Wolcott and R.~M. Eustice, ``Robust {LIDAR} localization using multiresolution {Gaussian} mixture maps for autonomous driving,'' {\em The International Journal of Robotics Research}, vol.~36, no.~3, pp.~292--319, 2017.

\bibitem{akai2017robust}
N.~Akai, L.~Y. Morales, E.~Takeuchi, Y.~Yoshihara, and Y.~Ninomiya, ``Robust localization using {3D} {NDT} scan matching with experimentally determined uncertainty and road marker matching,'' in {\em IEEE Intelligent Vehicles Symposium (IV)}, pp.~1356--1363, 2017.

\bibitem{sun2020localising}
L.~Sun, D.~Adolfsson, M.~Magnusson, H.~Andreasson, I.~Posner, and T.~Duckett, ``Localising faster: Efficient and precise lidar-based robot localisation in large-scale environments,'' in {\em IEEE International Conference on Robotics and Automation (ICRA)}, pp.~4386--4392, 2020.

\bibitem{blanco2025mola}
J.~L. Blanco-Claraco, ``{A flexible framework for accurate LiDAR odometry, map manipulation, and localization},'' {\em Int.~Journal~of Robotics Research}, vol.~44, no.~9, pp.~1553--1599, 2025.

\bibitem{fang2025liloc}
Y.~Fang, Y.~Li, K.~Qian, F.~Tombari, Y.~Wang, and G.~H. Lee, ``{LiLoc}: Lifelong localization using adaptive submap joining and egocentric factor graph,'' in {\em IEEE International Conference on Robotics and Automation (ICRA)}, 2025.

\bibitem{elhousni2020survey}
M.~Elhousni and X.~Huang, ``A survey on {3D} {LiDAR} localization for autonomous vehicles,'' in {\em IEEE Intelligent Vehicles Symposium (IV)}, pp.~1879--1884, 2020.

\bibitem{yin2025general}
P.~Yin, J.~Jiao, S.~Zhao, L.~Xu, G.~Huang, H.~Choset, S.~Scherer, and J.~Han, ``General place recognition survey: Towards real-world autonomy,'' {\em IEEE Transactions on Robotics}, vol.~41, pp.~3019--3038, 2025.

\bibitem{brooks1987teachandrepeat}
R.~A. Brooks, {\em Visual map making for a mobile robot}, p.~438–443.
\newblock San Francisco, CA, USA: Morgan Kaufmann Publishers Inc., 1987.

\bibitem{baumgartner1994teachandrepeat}
E.~Baumgartner and S.~Skaar, ``An autonomous vision-based mobile robot,'' {\em IEEE Trans. on Automatic Control}, vol.~39, no.~3, pp.~493--502, 1994.

\bibitem{badino2011visual}
H.~Badino, D.~Huber, and T.~Kanade, ``Visual topometric localization,'' in {\em IEEE Intelligent Vehicles Symposium (IV)}, pp.~794--799, 2011.

\bibitem{furgale2010vtr}
P.~Furgale and T.~D. Barfoot, ``Visual teach and repeat for long-range rover autonomy,'' {\em Journal of Field Robotics (JFR)}, vol.~27, no.~5, pp.~534--560, 2010.

\bibitem{paton2016bridging}
M.~Paton, K.~MacTavish, M.~Warren, and T.~D. Barfoot, ``Bridging the appearance gap: Multi-experience localization for long-term visual teach and repeat,'' in {\em IEEE/RSJ International Conference on Intelligent Robots and Systems (IROS)}, pp.~1918--1925, 2016.

\bibitem{qiao2025radar}
X.~Qiao, A.~Krawciw, S.~Lilge, and T.~D. Barfoot, ``Radar teach and repeat: Architecture and initial field testing,'' in {\em IEEE International Conference on Robotics and Automation (ICRA)}, pp.~13021--13027, 2025.

\bibitem{sehn2023along}
J.~Sehn, Y.~Wu, and T.~D. Barfoot, ``Along similar lines: Local obstacle avoidance for long-term autonomous path following,'' in {\em 20th Conference on Robots and Vision (CRV)}, pp.~81--88, 2023.

\bibitem{krawciw2026local}
A.~Krawciw and T.~D. Barfoot, ``Local maps are all you need: A review of topometric teach and repeat navigation,'' {\em Annual Review of Control, Robotics, and Autonomous Systems}, vol.~9, pp.~301--324, 2026.

\bibitem{legentil2023latent}
C.~{Le Gentil} and T.~Vidal-Calleja, ``Continuous latent state preintegration for inertial-aided systems,'' {\em Int.~Journal~of Robotics Research}, vol.~42, no.~10, pp.~874--900, 2023.

\bibitem{legentil2024undistortion}
C.~Le~Gentil, R.~Falque, and T.~Vidal-Calleja, ``Real-time truly-coupled lidar-inertial motion correction and spatiotemporal dynamic object detection,'' in {\em Proc.~of the IEEE/RSJ Intl.~Conf.~on Intelligent Robots and Systems (IROS)}, pp.~12565--12572, IEEE, 2024.

\bibitem{legentil2024accurate}
C.~Le~Gentil, O.-L. Ouabi, L.~Wu, C.~Pradalier, and T.~Vidal-Calleja, ``Accurate gaussian-process-based distance fields with applications to echolocation and mapping,'' {\em IEEE Robotics and Automation Letters (RA-L)}, vol.~9, no.~2, pp.~1365--1372, 2024.

\bibitem{legentil20263dro}
C.~Le~Gentil, D.~Lisus, and T.~D. Barfoot, ``{3DRO}: Lidar-level {SE(3)} direct radar odometry using a {2D} imaging radar and a gyroscope,'' in {\em International Conference on Robotics and Automation 2026 Workshop on Radars in Robotics}, 2026.

\bibitem{marshall2008autonomous}
J.~Marshall, T.~Barfoot, and J.~Larsson, ``Autonomous underground tramming for center-articulated vehicles,'' {\em Journal of Field Robotics}, vol.~25, no.~6-7, pp.~400--421, 2008.

\end{thebibliography}
